\PassOptionsToPackage{expansion=false}{microtype}
\documentclass[]{fairmeta}

\usepackage{lmodern}
\usepackage{tabularx}
\usepackage{textcomp}
\usepackage{url}

\usepackage{verbatim}
\usepackage{array}
\usepackage{amsmath,amssymb}
\usepackage{enumitem}
\usepackage{float}
\RequirePackage{xspace}

\makeatletter
\DeclareRobustCommand\onedot{\futurelet\@let@token\@onedot}
\def\@onedot{\ifx\@let@token.\else.\null\fi\xspace}

\makeatother

\title{MedDM-Bench: Multimodal Evaluation of Decision Models in Medicine}

\author[*1,2]{Yunhao~Bai}
\author[*2,3,4]{Zhongwei~Qiu}
\author[2,3,4]{Guangyu~Guo}
\author[2,3,4]{Wenqi~Zhong}
\author[4,2]{Juntao~Jiang}
\author[2]{Qinji~Yu}
\author[2]{Tony~C.~W.~MOK}
\author[2]{Ling~Zhang}
\author[\dagger 1]{Yan~Wang}

\affiliation[1]{East China Normal University\\}
\affiliation[2]{DAMO Academy, Alibaba Group\\}
\affiliation[3]{Hupan Lab\hspace{1em}}
\affiliation[4]{Zhejiang University}

\contribution[*]{Equal contribution}
\contribution[\dagger]{Corresponding author}

\abstract{
Decision models map inputs and predefined options directly to probabilities in a single pass, offering sub-second responses for time-critical clinical care. Yet existing benchmarks largely evaluate disconnected tasks on isolated text or images, obscuring whether single-pass scoring sustains calibrated probabilities across linked encounters and how visual evidence propagates to risk estimates. We introduce \textbf{MedDM-Bench}, linking chest radiographs and clinical records within explicit time windows across 7,515 emergency and inpatient encounters (10,021 records) and 14 finding, risk, and visit-attribute tasks. Auditing three decision models against six general and medical generative vision-language models (VLMs) yields three key insights:
(1) \textbf{Deployed latency and raw scale vs.\ calibrated discrimination:} under official APIs, the leading decision model delivers $10\times$ lower direct-query latency, highest AUROC point estimates on 6/8 radiographic findings, and lower raw Brier error on all 4/4 balanced risk cohorts, whereas the top generative VLM attains higher risk AUROC and lower Brier error after patient-grouped calibration (holding under 5\% prior-odds sensitivity);
(2) \textbf{Reader vs.\ downstream dependence:} modular text-mediated pipelines show that while direct image encoding leads on finding detection (7/8 point estimates), downstream model choice---largely constant scale offsets---dominates probability variance in clinical risk prediction; and
(3) \textbf{Fragility under missing visual content and report conflict:} blank gray images trigger opposite certainty shifts between JEV-1.14 and GPT-6.1-sol, unmarked conflicting reports invert non-device finding AUROC below 0.50, and answer confidence filters review errors far more reliably than stated sufficiency.
}

\date{\today}
\metadata[Code]{\url{https://github.com/byhwhite/MedDM-Bench}}

\begin{document}
\setlength{\headheight}{27pt}
\thispagestyle{firstheader}
\maketitle
\pagestyle{plain}

\section{Introduction}
\label{sec:intro}

Decision models map inputs and predefined options directly to probabilities in a single forward pass, bypassing autoregressive rationale generation~\citep{jev2026,microsoft2026}. JEV~\citep{jev2026} exemplifies this paradigm via reinforcement learning for calibrated decisions (RLCD) at sub-second latency, while Microsoft-Decision-1~\citep{microsoft2026} targets rapid structured scoring. Unlike generative vision-language models (VLMs) with multi-second decoding overhead, single-pass scoring suits time-critical emergency and early-admission care, where radiographic findings, acute risks, and triage acuity have explicit candidate answers. In these workflows, predicted probabilities prioritize urgent cases, set operating thresholds, and route uncertain cases for review. Yet sub-second latency helps clinically only if probabilities reflect true risk and respond faithfully to multimodal evidence, requiring joint evaluation of speed, ranking, and calibration.

\begin{figure}[t!]
\centering
\includegraphics[width=0.94\linewidth]{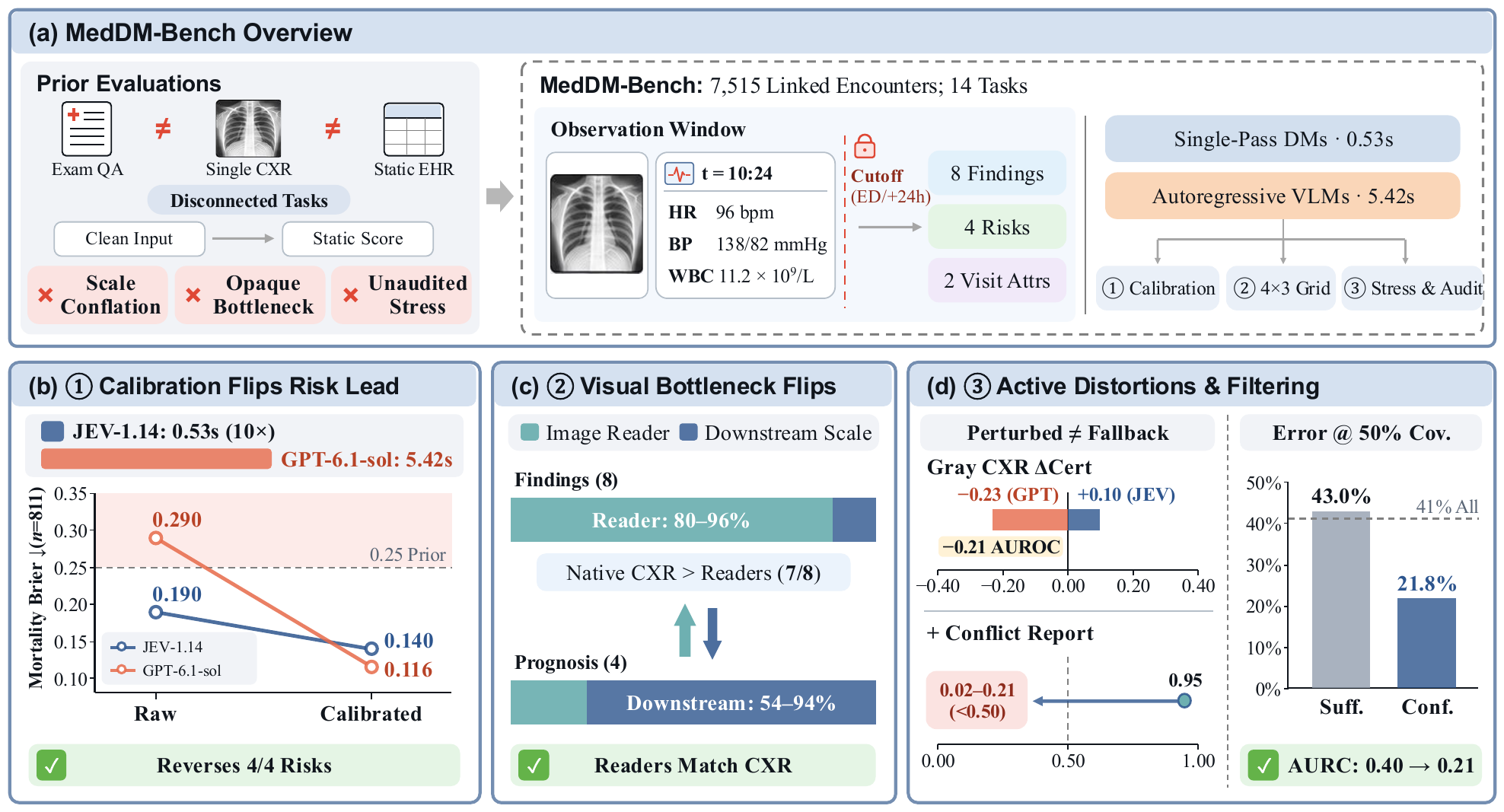}
\caption{\textbf{Overview and key findings of MedDM-Bench.} \textbf{(a)} Moving beyond disconnected tasks and static clean-input scores, MedDM-Bench links frontal chest radiographs and timestamped clinical records within anti-leakage observation windows across 7,515 encounters and 14 tasks, auditing single-pass decision models against autoregressive VLMs across three behavioral lenses.
\textbf{(b)} Under official APIs, JEV-1.14 achieves $10\times$ lower direct-query latency than GPT-6.1-sol and lower raw Brier error on balanced risk cohorts, yet patient-grouped calibration reverses held-out Brier ordering on all 4/4 risks (3/4 significant). \textbf{(c)} Within-record probability variance shifts from image readers on findings (80--96\%, where native CXRs top frozen readers in point estimates on 7/8 tasks) to downstream model choice on prognosis (54--94\%, where readers recover visual gains). \textbf{(d)} Perturbed inputs trigger active distortions rather than text fallback---inducing opposite certainty shifts on blank gray CXRs and inverting non-device AUROC below 0.50 under unmarked conflicting reports---while answer confidence halves JEV-1.14 mortality review error (21.8\% vs.\ 43.0\%) where stated sufficiency fails.}
\label{fig:overview}
\end{figure}

Existing medical benchmarks establish key foundations for parts of this evaluation. Question-answering datasets test clinical knowledge on vignettes~\citep{jin2020medqa,pal2022medmcqa,jin2019pubmedqa,zhu2025diagnosisarena}, while medical vision benchmarks evaluate standalone image interpretation~\citep{hu2024omnimedvqa,gong2026medcmr,zuo2025medxpert}. Although multimodal resources such as EHRXQA~\citep{bae2023ehrxqa} and MedMod~\citep{elsharief2025medmod} pair electronic health records (EHRs) with chest radiographs, recent decision-model studies still evaluate disconnected exam items, structured tables, or standalone images~\citep{madrid2026jevmedicine,lee2026medjev,du2026reliability,zhang2026cs1,yang2026system1}. It thus remains untested whether single-pass scoring sustains calibrated, evidence-grounded probabilities across time-bounded clinical encounters combining radiographs and EHRs alongside frontier generative VLMs (Fig.~\ref{fig:overview}a).

Beyond task coverage, static aggregate scores obscure three mechanisms governing how multimodal evidence propagates to decisions (Fig.~\ref{fig:overview}b--d). First, \textbf{conflating ranking with probability scale}: a single metric entangles discrimination (AUROC~\citep{fawcett2006roc}) with raw probability error (Brier score~\citep{brier1950verification}), where conservative priors shift raw error independently of ranking. Second, \textbf{entangling visual reading with downstream integration}: black-box evaluation obscures how much output variance stems from image perception versus clinical synthesis. Third, \textbf{fragility under perturbed evidence}: clean inputs hide how certainty shifts under missing or conflicting evidence, and whether stated sufficiency flags errors as reliably as answer confidence.

To address these gaps, we introduce \textbf{MedDM-Bench}, linking chest radiographs and EHRs within explicit observation windows across 7,515 emergency and inpatient encounters (10,021 records) and 14 finding, risk, and visit-attribute tasks. Benchmarking three decision models---JEV-1.14, JEV-1.13~\citep{jev2026}, and Microsoft-Decision-1~\citep{microsoft2026}---against four general generative VLMs including GPT-6.1-sol~\citep{openai2026gpt,zai2026glm,google2026gemini,deepseek2026flash} and two medical VLMs~\citep{xu2025lingshu,chen2024huatuo} reveals sharp cross-paradigm tradeoffs:
(1) Under direct API inference, JEV-1.14 averages 0.53\,s per query ($6\times$--$13\times$ lower latency than general VLMs), attains highest AUROC point estimates on 6/8 findings, and yields lower raw Brier error than GPT-6.1-sol on all 4/4 balanced risk cohorts, whereas GPT-6.1-sol (5.42\,s) attains higher risk AUROC (3/4 significant) and lower calibrated Brier error (holding under 5\% prior-odds sensitivity; Fig.~\ref{fig:overview}b). (2) Native radiographs top frozen VLM readers in point estimates on 7/8 findings, yet frozen readers recover nearly all visual risk gains as probability variance shifts to downstream model choice (Fig.~\ref{fig:overview}c). (3) Blank gray images push JEV-1.14 below text-only positive rates with higher certainty while dropping GPT-6.1-sol below text-only AUROC; unmarked conflicting reports dominate radiographs on non-device findings; and answer confidence filters review errors far better than stated sufficiency (Fig.~\ref{fig:overview}d). Overall, evaluated decision models pair low-latency visual scoring with less compressed benchmark probabilities while generative VLMs lead in calibrated risk ranking, yet both remain brittle under cross-modal conflicts and coarse self-sufficiency priors.

Our main contributions are as follows:
\begin{itemize}[topsep=2pt,itemsep=2pt,parsep=0pt]
    \item \textbf{Linked multimodal clinical benchmark.} MedDM-Bench connects chest radiographs and EHRs across 7,515 encounters (10,021 records) and 14 tasks with explicit time cutoffs and leak-free outcome labels.
    \item \textbf{Diagnostic behavioral evaluation framework.} Matched protocols audit patient-grouped calibration, modular frozen-reader pipelines, controlled evidence perturbations, and selective error detection.
    \item \textbf{Empirical behavioral insights.} We show that post-hoc calibration reverses balanced-cohort risk error rankings despite decision models' $10\times$ deployed latency lead, probability variance shifts from image readers on findings to downstream models on risks, and blank-image or conflicting-report inputs expose cross-modal fragility and modality-prior sufficiency bias.
\end{itemize}

\section{Related Work}
\label{sec:related}

\paragraph{Decision models in medicine.}
Single-pass decision models such as JEV~\citep{jev2026} and Microsoft-Decision-1~\citep{microsoft2026} map inputs and candidate options directly to choice probabilities without token-by-token decoding. Recent medical evaluations probe their exam reasoning, deferral, and text latency~\citep{madrid2026jevmedicine}, local tabular recalibration~\citep{lee2026medjev}, prompt sensitivity~\citep{du2026reliability}, agent-assisted record screening~\citep{zhang2026cs1}, and standalone text or image accuracy~\citep{yang2026system1}. However, evaluating these capabilities on disconnected vignettes, static tables, or isolated images leaves open whether sub-second scoring preserves calibrated probabilities and coherent cross-modal integration across time-bounded clinical encounters.

\paragraph{Medical benchmarks and multimodal prediction.}
Clinical QA~\citep{jin2020medqa,pal2022medmcqa,jin2019pubmedqa,zhu2025diagnosisarena} and medical VQA suites~\citep{hu2024omnimedvqa,chen2024gmaimmbench,zuo2025medxpert,gong2026medcmr} benchmark knowledge and image understanding in isolation, supporting generalist medical VLMs~\citep{xu2025lingshu,chen2024huatuo} and single-pass token-score extraction on standalone images~\citep{wienholt2026singlepass}. While EHRXQA~\citep{bae2023ehrxqa} and MedMod~\citep{elsharief2025medmod} link EHRs with chest radiographs for factual querying and supervised training, they do not audit zero-shot probabilistic calibration, reader-versus-downstream dependence, or cross-modal conflict. Evaluating finding perception, acute prognosis, and visit triage on shared time-windowed encounters tests whether pixel-level visual gains propagate into calibrated clinical probabilities.

\paragraph{Probability calibration, evidence sensitivity, and error detection.}
Post-hoc methods such as Platt scaling and isotonic regression align probabilities with observed frequencies~\citep{platt1999probabilistic,zadrozny2002isotonic,guo2017calibration}, while selective classification trades coverage for lower error~\citep{geifman2017selective}. Related studies test whether foundation models assess their own reliability~\citep{kadavath2022selfeval,griot2025metacognition}, refine answers iteratively~\citep{madaan2023selfrefine}, calibrate confidence in medical VQA~\citep{xia2024cares,du2026care}, or resist language priors~\citep{guan2024hallusionbench}. MedDM-Bench unifies unseen-patient calibration, modular variance decomposition, and controlled perturbations on shared encounters to disentangle discrimination from probability scaling and cross-modal priors across clinical tasks.

\section{Method}
\label{sec:method}

\begin{figure}[htbp]
\centering
\includegraphics[width=0.96\linewidth]{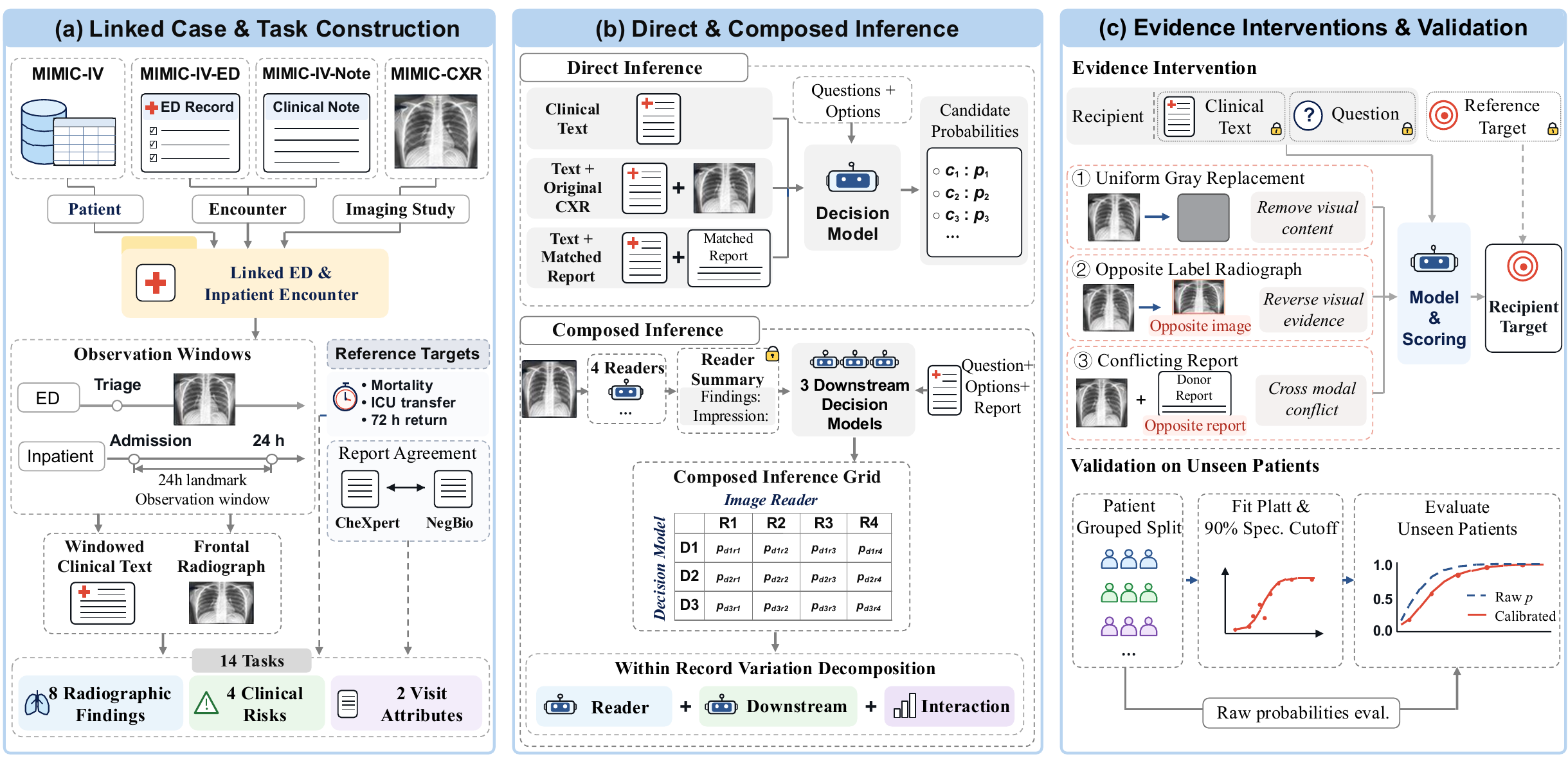}
\caption{\textbf{MedDM-Bench framework.} \textbf{(a)} Linked records define clinical inputs within explicit observation windows and separate reference targets across 14 tasks. \textbf{(b)} Direct inference and a $4\times3$ composed grid isolate image reader and downstream variation. \textbf{(c)} Evidence perturbations and validation on unseen patients evaluate evidence sensitivity and calibration.}
\label{fig:protocols}
\end{figure}

MedDM-Bench audits single-pass decision models and generative VLMs on shared emergency and inpatient encounters, pairing leak-free multimodal case construction (Fig.~\ref{fig:protocols}a) with controlled protocols that separate visual reading from downstream integration (Fig.~\ref{fig:protocols}b) and probability scale from evidence grounding (Fig.~\ref{fig:protocols}c; Sec.~\ref{sec:workflow}).

\subsection{Linked clinical cases and task construction}
\label{sec:construction}

We link four Medical Information Mart for Intensive Care (MIMIC) databases: hospital records from MIMIC-IV v3.1~\citep{johnson2023mimic}, emergency department (ED) visits from MIMIC-IV-ED v2.2~\citep{johnson2023mimiced}, clinical notes from MIMIC-IV-Note v2.2~\citep{johnson2023mimicnote}, and chest radiographs from MIMIC-CXR-JPG v2.0.0~\citep{johnson2019mimiccxrjpg}. Each encounter $e$ is an ED visit or hospital admission with $M_e$ timestamped clinical events $\mathcal{E}_e=\{(z_m,t_m)\}_{m=1}^{M_e}$, where $z_m$ denotes clinical entry $m$ (triage vital sign, laboratory value, medication order, care unit stay, clinical note, or imaging study) recorded at timestamp $t_m$. To prevent outcome leakage, an observation window $\mathcal{W}_e$ restricts events before building record $i$ (Fig.~\ref{fig:protocols}a):
\begin{equation}
\begin{aligned}
\mathcal{E}_e(\mathcal{W}_e) &= \{(z_m,t_m)\in\mathcal{E}_e : t_m\in\mathcal{W}_e\}, \\
\mathcal{R}_i &= (s_e,\, I_e,\, q_t,\, \mathcal{C}_t,\, y_i),
\end{aligned}
\label{eq:case}
\end{equation}
where $\mathcal{E}_e(\mathcal{W}_e)$ is the subset of events within $\mathcal{W}_e$, $\mathcal{R}_i$ denotes record $i$, $s_e$ is the structured text summary of $\mathcal{E}_e(\mathcal{W}_e)$ (excluding radiology reports and derived labels), $I_e$ is the first frontal radiograph in $\mathcal{W}_e$, $q_t$ and $\mathcal{C}_t=\{c_1,\dots,c_K\}$ are the prompt and $K$ predefined options for task $t\in\{1,\dots,14\}$, and $y_i\in\mathcal{C}_t$ is the reference target constructed outside $s_e$. For ED visits, $\mathcal{W}_e$ pairs triage demographics, arrival mode, chief complaint, and vitals with the first frontal radiograph between registration (\texttt{intime}) and departure (\texttt{outtime}), excluding visits whose criticality outcome occurred at or before imaging and measuring 72\,h return after home discharge.
For hospital admissions, risk tasks use a 24\,h landmark (\texttt{admittime} $+24\text{h}$), pairing labs and the first frontal radiograph from $[-12\text{h},+24\text{h}]$ with care units and prescriptions from $[0\text{h},+24\text{h}]$ among patients hospitalized at 24\,h, spanning 6,601 deduplicated patients, 7,515 encounters, 7,379 radiographs, and 10,021 task records.

Evaluating 14 tasks on shared encounters tests whether localized visual perception transfers to clinical prognosis and workflow synthesis. First, eight binary tasks evaluate radiographic findings on $I_e$ (atelectasis, cardiomegaly, consolidation, edema, lung opacity, pleural effusion, pneumothorax, and support devices) via CheXpert~\citep{irvin2019chexpert} and NegBio~\citep{peng2018negbio} agreement with normal and conflict checks. Second, four binary tasks evaluate clinical risks: ED criticality (death during the ED visit or linked admission, or first ICU transfer within 12\,h of ED departure), 72\,h ED return among home discharges, inpatient mortality, and intensive care unit (ICU) transfer after 24\,h without prior ICU stay. Third, two retrospective tasks recover recorded visit attributes: four-way discharge disposition and the Emergency Severity Index (ESI), rating triage acuity from 1 (most urgent) to 5 (least urgent). Fixed stratified sampling defines class-balanced binary risk cohorts (49.5\%--50.0\% positive; 0.250 constant-prior Brier), verified by a stratified manual audit of deduplicated records across all 14 tasks for linkage, windows, and labels (Appendix~\ref{sec:supp_cohort}).

\subsection{Direct and composed inference}
\label{sec:interfaces}

For record $i$, models output option probabilities $\mathbf{p}_i=(p_{i,1},\dots,p_{i,K})$ over $\mathcal{C}_t$ ($p_i\in[0,1]$ on binary tasks) via native option scoring for decision models and structured outputs for generative VLMs. We record direct-call latency per query and evaluate each contrast on its common valid support without imputation. Direct inference compares three input regimes (Fig.~\ref{fig:protocols}b, top): clinical text alone $s_e$, windowed multimodal input $(s_e, I_e)$, and a matched-report reference $(s_e,T_e)$ using Findings and Impression within 2\,h of $I_e$ (audited across all 4,766 risk records to exclude post-outcome notes). Because finding labels derive from this report, $(s_e,T_e)$ is a label-recovery upper bound on findings.

Composed inference decouples image reading from clinical reasoning (Fig.~\ref{fig:protocols}b, bottom). Frozen image reader $r\in\{1,\dots,4\}$ (GPT, Gemini, DeepSeek, or GLM) maps $I_e$ alone to JSON summary $u_{i,r}$ containing 14 CheXpert probabilities and an impression, which downstream decision model $d\in\{1,\dots,3\}$ combines with $s_e$ to predict positive probability $p_{ird}\in[0,1]$. Within record $i$, $4\times3$ grid variation decomposes as:
\begin{equation}
p_{ird}\!=\!\bar p_i\!+\!R_{ir}\!+\!D_{id}\!+\!I_{ird},\;\; S_R\!=\!\frac{\sum_{i,r,d} R_{ir}^2}{\sum_{i,r,d}(p_{ird}-\bar p_i)^2},
\label{eq:decomp}
\end{equation}
where $\bar p_i=\frac{1}{12}\sum_{r=1}^4\sum_{d=1}^3 p_{ird}$ is the record grid mean, $R_{ir}=\bar p_{ir\cdot}-\bar p_i$ and $D_{id}=\bar p_{i\cdot d}-\bar p_i$ are the reader and downstream main effects with marginal means $\bar p_{ir\cdot}=\frac{1}{3}\sum_{d=1}^3 p_{ird}$ and $\bar p_{i\cdot d}=\frac{1}{4}\sum_{r=1}^4 p_{ird}$, $I_{ird}$ is the interaction residual, and $S_R\in[0,1]$ is the within-record variance share attributed to image readers ($S_D$ and $S_I$ replace $R_{ir}^2$ with $D_{id}^2$ and $I_{ird}^2$ so that $S_R+S_D+S_I=1$). Contrasts holding $u_{i,r}$ fixed isolate downstream task accuracy.

\subsection{Probability validation on unseen patients}
\label{sec:validation}

All foundation models run with frozen weights. Under five-fold patient-grouped cross-validation (Fig.~\ref{fig:protocols}c, bottom), we fit calibration rules and thresholds on training folds $\mathcal{D}_{-k}$ and evaluate unseen patients in fold $k\in\{1,\dots,5\}$:
\begin{equation}
\begin{aligned}
\tilde p_i &= \sigma\!\Bigl(a_k\log\frac{p_i}{1-p_i}+b_k\Bigr), \\
\tau_k &= \inf\bigl\{\tau\in[0,1] : \operatorname{Spec}_{\mathcal{D}_{-k}}(\tau)\ge 0.90\bigr\},
\end{aligned}
\label{eq:calib}
\end{equation}
where $\tilde p_i\in(0,1)$ calibrates raw probability $p_i\in[0,1]$ (clipped to $[10^{-6},1-10^{-6}]$ for finite logits) via Platt slope and intercept $a_k,b_k\in\mathbb{R}$ fitted on $\mathcal{D}_{-k}$~\citep{platt1999probabilistic} with logistic sigmoid $\sigma(x)=(1+e^{-x})^{-1}$ (alongside isotonic regression~\citep{zadrozny2002isotonic}), $\operatorname{Spec}_{\mathcal{D}_{-k}}(\tau)$ is empirical specificity on $\mathcal{D}_{-k}$ at cutoff $\tau$, and $\tau_k$ is the smallest cutoff achieving at least 90\% training specificity vs.\ default 0.5. Logistic regression and CatBoost~\citep{prokhorenkova2018catboost} train on the same folds $\mathcal{D}_{-k}$.

\subsection{Controlled evidence interventions}
\label{sec:interventions}

\begin{table}[htbp]
\caption{\textbf{Clinical risk and recorded visit attribute performance} on matched cohorts ($n$). Risks use clinical text; visit attributes use text and radiographs. AUC: AUROC ($\uparrow$); BS: raw Brier score ($\downarrow$); disposition: accuracy (\%); ESI: expected grade MAE ($\downarrow$); Time: mean direct-call latency in seconds ($\downarrow$) across evaluated columns. Bold marks the best frozen model per column. Logistic regression and CatBoost train on patient folds; baselines use empirical risk priors ($\approx 50\%$ positive; $0.500$ AUC, $0.250$ BS), majority disposition, or ESI 3.}
\label{tab:main1}
\centering
\begingroup\fontsize{7.8}{9.4}\selectfont\setlength{\tabcolsep}{2.5pt}\renewcommand{\arraystretch}{1.10}
\begin{tabular*}{\linewidth}{@{\extracolsep{\fill}}lrrrrrrrrrrr@{}}
\toprule
& \multicolumn{8}{c}{Clinical text: four risks} & \multicolumn{2}{c}{Text + radiographs} & Latency\\
\cmidrule(lr){2-9}\cmidrule(lr){10-11}\cmidrule(l){12-12}
Model & \multicolumn{2}{c}{\shortstack{ED criticality\\$n=2{,}074$}} &
\multicolumn{2}{c}{\shortstack{72\,h ED return\\$n=1{,}044$}} &
\multicolumn{2}{c}{\shortstack{Inpatient mortality\\$n=811$}} &
\multicolumn{2}{c}{\shortstack{ICU after 24\,h\\$n=804$}} &
\shortstack{Disposition\\$n=1{,}488$} & \shortstack{ESI\\$n=1{,}516$} & \shortstack{Time\\(s)}\\
& AUC$\uparrow$ & BS$\downarrow$ & AUC$\uparrow$ & BS$\downarrow$ & AUC$\uparrow$ & BS$\downarrow$ & AUC$\uparrow$ & BS$\downarrow$ & Acc.(\%)$\uparrow$ & MAE$\downarrow$ & Mean$\downarrow$\\
\midrule
Microsoft-Decision-1 & 0.754 & 0.450 & 0.549 & 0.441 & 0.830 & 0.333 & 0.655 & 0.405 & --- & --- & 1.54 \\
JEV-1.13 & 0.757 & 0.317 & 0.573 & 0.350 & 0.882 & 0.201 & 0.693 & \textbf{0.274} & --- & --- & 1.04 \\
JEV-1.14 & 0.763 & 0.315 & 0.577 & \textbf{0.331} & 0.881 & \textbf{0.190} & 0.698 & 0.275 & 33.0 & 0.759 & \textbf{0.53} \\
GPT-6.1-sol & \textbf{0.800} & 0.381 & \textbf{0.594} & 0.431 & \textbf{0.918} & 0.290 & \textbf{0.756} & 0.377 & \textbf{37.6} & \textbf{0.679} & 5.42 \\
Gemini-3.5-Flash & 0.770 & 0.327 & 0.541 & 0.440 & 0.894 & 0.243 & 0.676 & 0.345 & 34.5 & 0.708 & 7.14 \\
DeepSeek-V4.1-Flash & 0.758 & 0.344 & 0.562 & 0.395 & 0.879 & 0.295 & 0.650 & 0.361 & 32.0 & 0.792 & 3.21 \\
GLM-5.3-FlashX & 0.767 & \textbf{0.295} & 0.587 & 0.393 & 0.879 & 0.257 & 0.664 & 0.320 & 33.4 & 0.781 & 5.29 \\
\midrule
Lingshu-32B & 0.628 & 0.314 & 0.521 & 0.382 & 0.708 & 0.324 & 0.548 & 0.361 & --- & --- & 2.79 \\
HuatuoGPT-Vision-34B & 0.510 & 0.487 & 0.515 & 0.484 & --- & --- & --- & --- & --- & --- & 2.47 \\
\midrule
Logistic regression & 0.789 & 0.188 & 0.582 & 0.252 & 0.872 & 0.159 & 0.706 & 0.259 & --- & --- & --- \\
CatBoost & 0.805 & 0.180 & 0.582 & 0.255 & 0.905 & 0.124 & 0.736 & 0.210 & --- & --- & --- \\
\midrule
Task baselines & 0.500 & 0.250 & 0.500 & 0.250 & 0.500 & 0.250 & 0.500 & 0.250 & 25.3 & 1.013 & --- \\
\bottomrule\end{tabular*}\endgroup
\end{table}

On the eight finding tasks, we perturb one evidence source while holding $s_e$, $q_t$, $\mathcal{C}_t$, and binary target $y_i\in\{0,1\}$ fixed (Fig.~\ref{fig:protocols}c, top). Starting from $\mathcal{X}_i^{\text{orig}}=(s_e,I_e)$, separate runs evaluate three perturbed inputs:
\begin{equation}
\begin{aligned}
\mathcal{X}_i^{\text{gray}} &= (s_e,\, I_{\text{gray}}), \qquad \mathcal{X}_i^{\text{img}} = (s_e,\, I_{j(i)}^{1-y_i}), \\
\mathcal{X}_i^{\text{rep}} &= (s_e,\, I_e,\, T_{k(i)}^{1-y_i}),
\end{aligned}
\label{eq:interv}
\end{equation}
where $\mathcal{X}_i^{\text{gray}}$, $\mathcal{X}_i^{\text{img}}$, and $\mathcal{X}_i^{\text{rep}}$ denote blank gray-image replacement, opposite radiograph, and conflicting report inputs for record $i$, $I_{\text{gray}}$ is a uniform gray image removing visual content (also contrasted against text alone $s_e$), and $j(i),k(i)$ deterministically index donor encounters from other patients matched on finding and projection with opposite label $1-y_i$, supplying radiograph $I_{j(i)}^{1-y_i}$ and unmarked report $T_{k(i)}^{1-y_i}$ in a parallel state field (\texttt{chest\_radiograph\_report}) without source priority instructions. With positive probabilities $p_i^{\text{orig}},p_i^{\text{pert}}$ and certainty $c(p)=\max(p,1-p)$, we track paired shifts in AUROC, $p_i$, certainty $\Delta c_i=c(p_i^{\text{pert}})-c(p_i^{\text{orig}})$, and confident errors ($c(p_i)\ge 0.9$ at cutoff 0.5).

\subsection{Selective error detection and scoring}
\label{sec:workflow}

In our structured review protocol (prompts in Appendix~\ref{sec:supp_protocols}), a multi-step workflow extracts image and text evidence separately, audits cross-modal consistency with at most one review pass, and outputs final probabilities $\mathbf{p}_i=(p_{i,1},\dots,p_{i,K})$ without abstention. It also records stated evidence sufficiency $\eta_i\in[0,1]$, asking whether available evidence suffices to answer reliably regardless of choice. Fixing $\hat y_i=\arg\max_{c\in\mathcal{C}_t} p_{i,c}$ across $N$ valid cases and sorting descending by $g_i\in\{c_i,\eta_i\}$, where $c_i=\max_{c\in\mathcal{C}_t} p_{i,c}$ is answer confidence, defines retained risk at prefix $m\in\{1,\dots,N\}$ and area under the risk-coverage curve ($\operatorname{AURC}$)~\citep{geifman2017selective}:
\begin{equation}
\begin{aligned}
\widehat{\mathcal{R}}(m;g) &= \frac{1}{m}\sum\nolimits_{u=1}^{m}\ell\bigl(\hat y_{\pi(u)},\, y_{\pi(u)}\bigr), \\
\operatorname{AURC}(g) &= \frac{1}{N}\sum\nolimits_{m=1}^{N}\widehat{\mathcal{R}}(m;g),
\end{aligned}
\label{eq:aurc}
\end{equation}
where $\pi(u)\in\{1,\dots,N\}$ indexes rank $u$ under $g$ descending (with label-independent deterministic tie-breaking), $\widehat{\mathcal{R}}(m;g)$ is empirical risk over the top $m$ retained cases (coverage $m/N$), and loss $\ell(\hat y_i,y_i)$ equals indicator $\mathbf{1}[\hat y_i\ne y_i]$ for classification and $\bigl|\sum_{k=1}^5 k\,p_{i,k}-y_i\bigr|$ for five-level ESI. We evaluate binary tasks with AUROC~\citep{fawcett2006roc}, Brier score~\citep{brier1950verification}, sensitivity, and specificity; disposition with accuracy; and ESI with expected-grade mean absolute error (MAE), estimating 95\% confidence intervals (CIs) via 2,000 patient-clustered bootstrap resamples~\citep{efron1979bootstrap}.

\section{Experiments}
\label{sec:experiments}

\begin{table}[htbp]
\caption{\textbf{Radiographic finding performance} on clinical text and radiographs, AUROC ($\uparrow$) / raw Brier score ($\downarrow$) on common seven-model cohorts ($n$). Bold marks the best frozen model per metric; DenseNet121 uses radiographs alone with frozen CheXpert weights (no devices). Columns: atelectasis, cardiomegaly, consolidation, edema, lung opacity, pleural effusion, pneumothorax, and support devices.}
\label{tab:main2}
\centering
\begingroup\fontsize{7.8}{9.4}\selectfont\setlength{\tabcolsep}{1.5pt}\renewcommand{\arraystretch}{1.10}
\begin{tabular*}{\linewidth}{@{\extracolsep{\fill}}lrrrrrrrr@{}}
\toprule
Model & Atel. & Card. & Cons. & Edema & Opac. & Effus. & PTX & Devices \\
\midrule
Common $n$ & 210 & 185 & 173 & 205 & 211 & 189 & 34 & 188 \\
\midrule
JEV-1.14 & \textbf{0.907}/\textbf{0.141} & \textbf{0.936}/0.111 & \textbf{0.927}/\textbf{0.109} & \textbf{0.982}/0.138 & \textbf{0.895}/0.152 & 0.947/\textbf{0.109} & \textbf{0.852}/0.244 & 0.898/0.158 \\
GPT-6.1-sol & 0.880/0.163 & 0.933/\textbf{0.110} & 0.921/0.172 & 0.981/0.228 & 0.888/\textbf{0.146} & \textbf{0.950}/0.119 & 0.797/0.251 & \textbf{0.907}/\textbf{0.097} \\
Gemini-3.5-Flash & 0.832/0.174 & 0.839/0.195 & 0.869/0.157 & 0.958/0.172 & 0.833/0.179 & 0.826/0.212 & 0.788/0.286 & 0.769/0.284 \\
DeepSeek-V4.1-Flash & 0.761/0.219 & 0.805/0.184 & 0.803/0.192 & 0.903/0.151 & 0.743/0.235 & 0.841/0.177 & 0.595/0.339 & 0.806/0.182 \\
GLM-5.3-FlashX & 0.861/0.154 & 0.915/0.119 & 0.863/0.177 & 0.949/0.257 & 0.787/0.220 & 0.905/0.178 & 0.701/0.299 & 0.879/0.160 \\
Lingshu-32B & 0.801/0.175 & 0.840/0.169 & 0.836/0.137 & 0.906/\textbf{0.075} & 0.767/0.243 & 0.833/0.130 & 0.679/\textbf{0.204} & 0.878/0.100 \\
HuatuoGPT-Vision-34B & 0.683/0.290 & 0.813/0.192 & 0.695/0.260 & 0.903/0.092 & 0.754/0.240 & 0.765/0.226 & 0.500/0.382 & 0.806/0.164 \\
\midrule
DenseNet121 & 0.862/0.150 & 0.919/0.119 & 0.877/0.202 & 0.962/0.098 & 0.808/0.177 & 0.918/0.114 & 0.692/0.353 & --- \\
\bottomrule
\end{tabular*}
\endgroup
\end{table}

\subsection{Experimental setup}
\label{sec:exp_setup}

Under frozen weights, we evaluate three decision models (JEV-1.14, JEV-1.13~\citep{jev2026}, and Microsoft-Decision-1~\citep{microsoft2026}), four general generative VLMs---GPT-6.1-sol~\citep{openai2026gpt} (GPT), GLM-5.3-FlashX~\citep{zai2026glm} (GLM), Gemini-3.5-Flash~\citep{google2026gemini} (Gemini), and DeepSeek-V4.1-Flash~\citep{deepseek2026flash} (DeepSeek)---and two medical VLMs (Lingshu-32B~\citep{xu2025lingshu} and HuatuoGPT\allowbreak-Vision-34B~\citep{chen2024huatuo}; Tables~\ref{tab:main1}--\ref{tab:main2}). Decision models and general VLMs run via official APIs (low-thinking budgets for general VLMs), while medical VLMs run locally on a 96\,GB NVIDIA H20 GPU; raw MIMIC source records are not redistributed. JEV-1.14 and GPT anchor behavioral analyses, with fold-trained logistic regression and CatBoost~\citep{prokhorenkova2018catboost} on risks and frozen CheXpert DenseNet121~\citep{huang2017densenet,cohen2022torchxrayvision} on findings as task baselines. Valid coverage reaches 100.0\% for JEV-1.14 and $>99.7\%$ for GPT, GLM, Gemini, and Lingshu-32B, whereas HuatuoGPT-Vision-34B context and schema failures omit inpatient risks and narrow seven-model finding supports (audit in Appendix~\ref{sec:supp_protocols}).

\subsection{Clinical and radiographic task performance}
\label{sec:exp_perf}

\textbf{Probability compression vs.\ balanced-cohort raw Brier error.} Across all four text-based clinical risks, JEV-1.14 yields lower raw Brier error (all four paired 95\% CIs $<0$) while GPT achieves higher AUROC, with paired 95\% CIs excluding zero on inpatient mortality, ED criticality, and post-24\,h ICU (Table~\ref{tab:main1}; e.g., 0.190 vs.\ 0.290 Brier, yet 0.881 vs.\ 0.918 AUROC on mortality). This inversion stems from probability location on the class-balanced ($\approx 50\%$) cohorts: GPT outputs compressed low-prevalence risk estimates (0.071--0.161 mean risk vs.\ 0.177--0.342 for JEV-1.14), lifting raw Brier above the 0.250 balanced prior across all four risks. Among decision models, JEV-1.14 outperforms Microsoft-Decision-1 across all risks and improves mortality Brier over JEV-1.13 (0.190 vs.\ 0.201).

\textbf{Deployed single-pass scoring lowers direct-query latency $10\times$ while matching or leading VLMs on finding point estimates.} Under single-call API inference without review, JEV-1.14 averages 0.53\,s per query, $6.1\times$--$13.5\times$ faster than general VLMs (3.21--7.14\,s; 5.42\,s for GPT; Table~\ref{tab:main1}). On radiographic findings (Table~\ref{tab:main2}; $n=173\text{--}211$; $n=34$ on pneumothorax), JEV-1.14 attains top frozen AUROC point estimates on 6/8 tasks and beats image-only DenseNet121 on all seven comparable tasks, nearly tying GPT on edema (0.982 vs.\ 0.981) and cardiomegaly (0.936 vs.\ 0.933). Five-model supports ($n=232\text{--}272$; $n=52$ on pneumothorax) preserve this pattern (Appendix~\ref{sec:supp_baselines}). GPT leads point estimates on effusion, devices, disposition (37.6\% vs.\ 33.0\%), and ESI (0.679 vs.\ 0.759 MAE), while Lingshu-32B shows rank--scale decoupling on edema (0.075 Brier at 0.906 AUROC).

\textbf{Radiographs selectively aid acute triage before physiological labs dominate.} Comparing matched windowed inputs isolates where imaging adds prognostic value beyond text (Table~\ref{tab:main3}, left). Native radiographs markedly boost JEV-1.14 AUROC on evolving acute risks, lifting ED criticality from 0.764 to 0.820 ($n=2{,}088$) and post-24\,h ICU transfer from 0.697 to 0.720 ($n=808$). On ED criticality, the paired JEV-1.14-minus-GPT AUROC gap narrows from $-0.037$ (95\% CI $[-0.048,-0.026]$) under text ($n=2{,}074$) to $-0.017$ ($[-0.027,-0.006]$; 0.817 vs.\ 0.833 AUROC, 0.292 vs.\ 0.328 raw Brier) on the five-model multimodal cohort ($n=1{,}992$). Conversely, radiographs barely change inpatient mortality (0.880 to 0.886, $n=817$), where 24\,h labs and vitals saturate risk (CatBoost reaches 0.905 AUROC, 0.124 Brier), or 72\,h ED return (0.577 to 0.585, $n=1{,}053$), where CatBoost plateaus at 0.582 AUROC.

\begin{figure}[tbp]
\centering
\begin{minipage}[t]{0.475\linewidth}
  \centering
  \includegraphics[width=\linewidth]{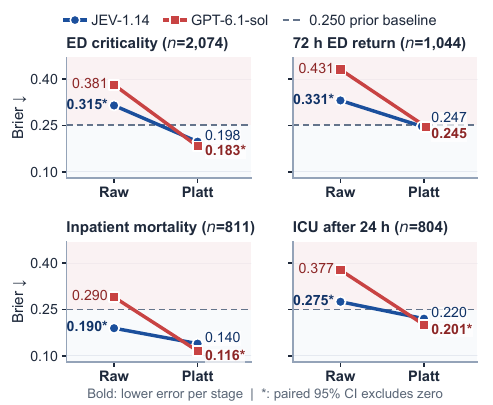}
  \captionof{figure}{\textbf{Clinical risk Brier scores before and after patient-grouped Platt calibration} on the matched Table~\ref{tab:main1} cohorts. Dashed lines mark the 0.250 prior baseline (shaded above 0.250); bold marks lower error per stage and $*$ denotes paired 95\% CIs excluding zero.}
  \label{fig:main3}
\end{minipage}\hfill
\begin{minipage}[t]{0.50\linewidth}
  \centering
  \includegraphics[width=\linewidth]{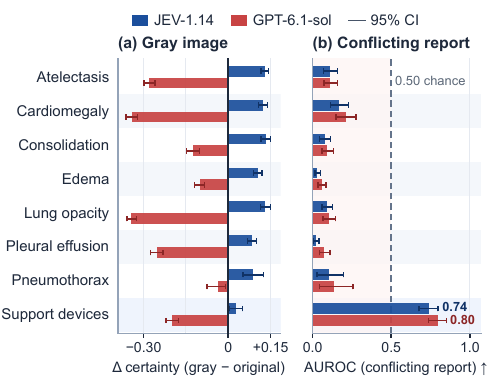}
  \captionof{figure}{\textbf{Model responses to blank-image and conflicting-report perturbations} across eight findings ($n=1{,}863$; Eq.~\ref{eq:interv}) with 95\% CIs. \textbf{(a)} Certainty shifts $\Delta c_i$ diverge under gray-image replacement. \textbf{(b)} Conflicting reports invert AUROC below 0.50 on seven non-device findings.}
  \label{fig:main4}
\end{minipage}
\end{figure}

\subsection{Risk ranking and probability expression}
\label{sec:exp_calib}

\textbf{Lightweight patient-grouped calibration unlocks VLMs' higher discrimination ceiling.} Fitting two-para\-meter Platt scaling on $\mathcal{D}_{-k}$ brings all held-out Brier scores below 0.250 without extra calls and reverses raw Brier ordering toward GPT on all 4/4 risks, with paired 95\% CIs excluding zero on 3/4 risks (Fig.~\ref{fig:main3}; consistent under isotonic regression). On mortality ($n=811$), held-out Brier drops from 0.190 to 0.140 for JEV-1.14 versus 0.290 to 0.116 for GPT, flipping paired GPT$-$JEV-1.14 $\Delta$Brier from $+0.100$ to $-0.0235$ (95\% CI $[-0.0312,-0.0160]$), alongside significant reversals on ED criticality ($-0.0148$) and ICU ($-0.0194$) and parity on 72\,h return ($-0.0017$, $[-0.0052, +0.0018]$). Under prior-odds reweighting assuming label shift, GPT retains lower calibrated Brier on all three discriminable risks at 5\% target prevalence (0.0339 vs.\ 0.0393 on mortality, 0.0426 vs.\ 0.0430 on ED criticality, 0.0433 vs.\ 0.0463 on ICU; Appendix~\ref{sec:supp_calibration}).
\begin{table}[htbp]
\caption{\textbf{Same-case visual interface AUROC and $4\times3$ probability variance shares} ($n$). Left: JEV-1.14 AUROC ($\uparrow$) using text, native radiograph (\textit{Img}), and four frozen VLM readers (\textit{Min}, \textit{Max}). Right: within-record variance shares (\%) for reader ($R$), downstream ($D$), and interaction ($I$; Eq.~\ref{eq:decomp}). Bold marks row best.}
\label{tab:main3}
\centering
\begingroup\footnotesize\setlength{\tabcolsep}{4pt}\renewcommand{\arraystretch}{1.10}
\begin{tabular*}{\linewidth}{@{\extracolsep{\fill}}lrrrrrrrr@{}}
\toprule
& & \multicolumn{2}{c}{Direct$\uparrow$} & \multicolumn{2}{c}{4 Readers$\uparrow$} & \multicolumn{3}{c}{Var.\ share (\%)}\\
\cmidrule(lr){3-4}\cmidrule(lr){5-6}\cmidrule(l){7-9}
Task & $n$ & Text & Img & Min & Max & R & D & I \\
\midrule
Atelectasis & 272 & 0.766 & \textbf{0.908} & 0.814 & 0.884 & \textbf{93.0} & 3.8 & 3.2 \\
Cardiomegaly & 265 & 0.743 & \textbf{0.928} & 0.790 & 0.926 & \textbf{85.4} & 8.4 & 6.2 \\
Consolidation & 234 & 0.805 & \textbf{0.945} & 0.839 & 0.939 & \textbf{80.3} & 11.4 & 8.3 \\
Edema & 278 & 0.808 & \textbf{0.980} & 0.916 & 0.968 & \textbf{81.7} & 9.6 & 8.7 \\
Lung opacity & 270 & 0.684 & \textbf{0.859} & 0.744 & 0.856 & \textbf{94.3} & 2.6 & 3.1 \\
Pleural effusion & 251 & 0.793 & \textbf{0.944} & 0.824 & 0.942 & \textbf{87.7} & 6.0 & 6.3 \\
Pneumothorax & 52 & 0.521 & \textbf{0.910} & 0.694 & 0.817 & \textbf{95.3} & 2.2 & 2.5 \\
Support devices & 275 & 0.812 & 0.923 & 0.863 & \textbf{0.939} & \textbf{96.4} & 1.2 & 2.4 \\
\midrule
ED criticality & 2{,}088 & 0.764 & \textbf{0.820} & 0.807 & \textbf{0.820} & 35.7 & \textbf{53.7} & 10.6 \\
72\,h ED return & 1{,}053 & 0.577 & 0.585 & 0.582 & \textbf{0.593} & 7.3 & \textbf{87.3} & 5.4 \\
Inpatient mortality & 817 & 0.880 & 0.886 & 0.881 & \textbf{0.888} & 3.4 & \textbf{93.5} & 3.1 \\
ICU after 24\,h & 808 & 0.697 & \textbf{0.720} & 0.716 & 0.719 & 18.2 & \textbf{67.2} & 14.5 \\
\bottomrule
\end{tabular*}
\endgroup
\end{table}

While conservative raw scales can suit low natural event rates, raw Brier on balanced cohorts rewards proximity to 0.50; local recalibration decouples scale from ranking. Probability scale similarly governs thresholds: on edema ($n=270$), replacing cutoff 0.5 (58.8\% sensitivity, 100\% specificity) with fold-fitted $\tau_k$ (Eq.~\ref{eq:calib}) lifts unseen JEV-1.14 sensitivity to 93.9\% at 89.9\% specificity.

\subsection{Reader and downstream model dependence}
\label{sec:exp_modular}

\textbf{Output dependence shifts from image readers on findings to downstream models on prognosis.} Across matched cases (Table~\ref{tab:main3}), native radiographs top all four frozen VLM readers in AUROC point estimates on 7/8 findings (except GPT's reader on support devices, 0.939 vs.\ 0.923), with wide inter-reader AUROC spread (0.052--0.136). On clinical risks, however, frozen readers recover nearly all native radiograph gains (e.g., 0.807--0.820 vs.\ 0.820 on ED criticality) and reader AUROC spread contracts to 0.003--0.013. Variance decomposition (Eq.~\ref{eq:decomp}) quantifies this shift: reader main effects account for 80.3\%--96.4\% of within-record probability variance on findings, whereas downstream model effects account for 53.7\%--93.5\% on risks (all 12 paired $R-D$ 95\% CIs excluding zero; signs preserved on the $4\times2$ grid without JEV-1.13).

\textbf{Constant scale offsets and downstream discrimination jointly shape modular risk outputs.} Separating cross-record fixed module offsets from case-specific variation clarifies what $S_D$ captures: constant offsets explain 32.8\%--78.5\% of within-record risk probability variance (87.6\%--99.2\% from downstream probability location), versus only 4.1\%--27.9\% on findings where case-dependent visual detail dominates. Holding $u_{i,r}$ fixed to separate ranking from scale, JEV-1.14 exceeds Microsoft-Decision-1 on mortality AUROC by 0.031--0.037 across all four readers (all 95\% CIs $>0$) and lowers raw Brier error across all 16 risk-reader pairs (Appendix~\ref{sec:supp_modular}).

\subsection{Responses to blank-image and conflicting-report perturbations}
\label{sec:exp_pert}

\textbf{Blank gray images induce opposing cross-modal distortions rather than graceful text fallback.} While native radiographs ($+0.168$ edema AUROC over text on JEV-1.14) and matched reports (0.917--1.000 label-recovery ceiling) carry strong clean signal, replacing $I_e$ with a blank gray image $\mathcal{X}_i^{\text{gray}}$ ($n=1{,}863$) shifts certainty in opposite directions (Fig.~\ref{fig:main4}a): $+0.103$ in JEV-1.14 versus $-0.230$ in GPT (all eight task 95\% CIs $>0$ and $<0$; $-0.033$ to $+0.049$ in other VLMs). Comparing $\mathcal{X}_i^{\text{gray}}$ with text $s_e$ rules out passive fallback. JEV-1.14 treats blank images as negative evidence, lowering mean probability by $0.213$ with $+0.190$ higher certainty while preserving text AUROC, whereas blank images drop GPT's text AUROC by 0.050--0.206 across all eight tasks (0.770 to 0.564 on atelectasis).

\textbf{Unmarked donor reports pull parenchymal predictions more strongly than donor radiographs while inflating certainty.} Evaluating both opposite-donor inputs against recipient $y_i$ isolates cross-modal asymmetry: opposite radiographs $\mathcal{X}_i^{\text{img}}$ invert AUROC to 0.110--0.289 (JEV-1.14) and 0.110--0.351 (GPT), whereas adding an unmarked opposite report with the true radiograph ($\mathcal{X}_i^{\text{rep}}$, Fig.~\ref{fig:main4}b) drops non-device AUROC further to 0.022--0.211. For JEV-1.14, $\mathcal{X}_i^{\text{rep}}$ lowers AUROC beyond $\mathcal{X}_i^{\text{img}}$ by 0.080--0.183 on 6/7 non-device findings (95\% CIs $<0$), while conflict raises mean certainty in all five models ($+0.007$ to $+0.072$). Only metallic devices resist report pull (0.737 vs.\ 0.289 AUROC on JEV-1.14; 0.795 vs.\ 0.234 on GPT). Despite fewer confident errors ($c(p_i)\ge 0.9$) in JEV-1.14 than GPT on all eight tasks (21.1\%--50.0\% vs.\ 42.4\%--75.0\%), high confidence remains brittle under conflict (e.g., 49/49 confident JEV-1.14 consolidation cases err; Appendix~\ref{sec:supp_interventions}).

\subsection{Selective error detection}
\label{sec:exp_selective}

\textbf{Answer confidence filters JEV-1.14 review errors reliably, whereas tie-prone stated sufficiency reflects task-level modality priors.} Holding structured-review predictions fixed on JEV-1.14 inpatient mortality ($n=817$, 41.1\% error; Fig.~\ref{fig:main5}), retaining the top 50\% by answer confidence cuts error to 21.8\% versus 43.0\% under stated sufficiency, nearly halving AURC from 0.398 to 0.208 ($\Delta=-0.190$, 95\% CI $[-0.230,-0.150]$). Answer confidence likewise lowers JEV-1.14 AURC on post-24\,h ICU ($-0.172$), ED criticality ($-0.077$), and ESI ($-0.030$), and preserves this ordering on a 50-case GPT mortality subset (8.0\% vs.\ 32.0\% error at 50\% coverage; $\Delta\text{AURC}=-0.112$, $[-0.247,-0.013]$).

\noindent
\begin{minipage}[t]{0.50\linewidth}
\vspace{0pt}
Audit logs explain why $\eta_i$ fails: across 700 matched records, JEV-1.14 and GPT rate $\eta_i\ge 0.5$ on 355/400 and 400/400 findings versus 2/300 and 3/300 clinical risks, concentrating $\eta_i$ into heavy score ties (resolved via label-independent ordering) that reflect task-modality priors rather than case-level error risk. Multi-step review itself acts asymmetrically on matched 50-case risk subsets: it lowers Brier error across all four risks for GPT ($-0.010$ to $-0.029$), whereas for JEV-1.14 it reduces error on ICU ($-0.032$) and 72\,h return ($-0.030$) but increases error on ED criticality ($+0.008$; interaction $-0.031$, $[-0.052,-0.009]$) and mortality ($+0.025$; interaction $-0.035$, $[-0.058,-0.014]$; Appendix~\ref{sec:supp_workflow}).
\end{minipage}\hfill
\begin{minipage}[t]{0.47\linewidth}
\vspace{0pt}
\centering
\includegraphics[width=\linewidth]{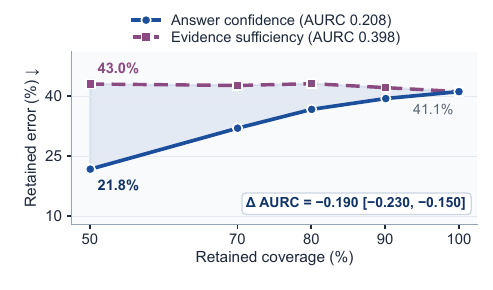}
\captionof{figure}{\textbf{Selective error detection on JEV-1.14 inpatient mortality predictions} ($n=817$; Eq.~\ref{eq:aurc}). Curves show five retained coverage levels from 50\% to 100\%; AURC is computed across all retained prefixes.}
\label{fig:main5}
\end{minipage}

\section{Limitations}
\label{sec:limitations}

MedDM-Bench curates single-center encounters with frontal chest radiographs, using class-balanced binary risk cohorts, automated report-agreement finding labels, and synthetic blank-gray or donor-report perturbations. Frozen official-API and local GPU inference also characterizes deployed probability behavior and end-to-end per-query latency across valid task supports rather than hardware-normalized throughput. Extending evaluation to multicenter natural-prevalence cohorts, expert-adjudicated imaging labels, volumetric modalities (e.g., CT), and prospective clinical triage studies remains important future work.

\section{Conclusion}
\label{sec:conclusion}

MedDM-Bench links chest radiographs and clinical records within explicit observation windows across 7,515 encounters and 14 tasks to audit single-pass decision models alongside generative VLMs. Three findings emerge from our evaluation: (1) under official APIs, single-pass decision models deliver $10\times$ lower direct-query latency and lower raw Brier error on balanced risk cohorts, whereas lightweight patient-grouped calibration converts generative VLMs' higher risk discrimination into lower probability error; (2) direct image encoding leads on localized finding point estimates, whereas downstream model choice---largely constant scale offsets---dominates clinical risk probability variance; and (3) neither paradigm falls back gracefully under blank gray-image replacement or unmarked report conflict, while answer confidence filters review errors far more reliably than stated sufficiency. Evaluating clinical decision models therefore requires decoupling raw probability scale from calibrated ranking, separating visual reading from downstream integration, and auditing cross-modal grounding alongside answer-confidence error detection beyond static clean-input scores.

\bibliographystyle{assets/plainnat}
{\raggedright\sloppy
\bibliography{paper}

\begin{thebibliography}{49}
\providecommand{\natexlab}[1]{#1}
\providecommand{\url}[1]{\texttt{#1}}
\expandafter\ifx\csname urlstyle\endcsname\relax
  \providecommand{\doi}[1]{doi: #1}\else
  \providecommand{\doi}{doi: \begingroup \urlstyle{rm}\Url}\fi

\bibitem[Almeida(2026)]{jev2026}
Diogo Almeida.
\newblock Introducing system one models and {Jev}.
\newblock \url{https://typesafe.ai/blog/introducing-system-one-models-and-jev},
  2026.
\newblock TypeSafe AI, September 15, 2026.

\bibitem[Bae et~al.(2023)Bae, Kyung, Ryu, Cho, Lee, Kweon, Oh, Ji, Chang, Kim,
  and Choi]{bae2023ehrxqa}
Seongsu Bae, Daeun Kyung, Jaehee Ryu, Eunbyeol Cho, Gyubok Lee, Sunjun Kweon,
  Jungwoo Oh, Lei Ji, Eric I-Chao Chang, Tackeun Kim, and Edward Choi.
\newblock {EHRXQA}: A multi-modal question answering dataset for electronic
  health records with chest {X-Ray} images.
\newblock In \emph{Advances in Neural Information Processing Systems}, 2023.
\newblock arXiv:2310.18652.

\bibitem[Brier(1950)]{brier1950verification}
Glenn~W. Brier.
\newblock Verification of forecasts expressed in terms of probability.
\newblock \emph{Monthly Weather Review}, 78\penalty0 (1):\penalty0 1--3, 1950.
\newblock \doi{10.1175/1520-0493(1950)078<0001:VOFEIT>2.0.CO;2}.

\bibitem[Chen et~al.(2023)Chen, Kansal, Chen, Jin, Reisler, Kim, and
  Rajpurkar]{chen2023mcbec}
Emma Chen, Aman Kansal, Julie Chen, Boyang~Tom Jin, Julia~Rachel Reisler,
  David~A. Kim, and Pranav Rajpurkar.
\newblock Multimodal clinical benchmark for emergency care ({MC-BEC}): A
  comprehensive benchmark for evaluating foundation models in emergency
  medicine.
\newblock In \emph{Advances in Neural Information Processing Systems}, 2023.
\newblock NeurIPS Datasets and Benchmarks Track, arXiv:2311.04937.

\bibitem[Chen et~al.(2024{\natexlab{a}})Chen, Gui, Ouyang, Gao, Chen, Chen,
  Wang, Zhang, Cai, Ji, Yu, Wan, and Wang]{chen2024huatuo}
Junying Chen, Chi Gui, Ruyi Ouyang, Anningzhe Gao, Shunian Chen, Guiming~Hardy
  Chen, Xidong Wang, Ruifei Zhang, Zhenyang Cai, Ke~Ji, Guangjun Yu, Xiang Wan,
  and Benyou Wang.
\newblock {HuatuoGPT-Vision}: Towards injecting medical visual knowledge into
  multimodal {LLMs} at scale, 2024{\natexlab{a}}.
\newblock arXiv:2406.19280.

\bibitem[Chen et~al.(2024{\natexlab{b}})Chen, Ye, Wang, Li, Deng, Li, Li, Duan,
  Huang, Su, Wang, Zhang, Fu, Cai, Zhuang, Seibel, He, and
  Qiao]{chen2024gmaimmbench}
Pengcheng Chen, Jin Ye, Guoan Wang, Yanjun Li, Zhongying Deng, Wei Li, Tianbin
  Li, Haodong Duan, Ziyan Huang, Yanzhou Su, Benyou Wang, Shaoting Zhang, Bin
  Fu, Jianfei Cai, Bohan Zhuang, Eric~J. Seibel, Junjun He, and Yu~Qiao.
\newblock {GMAI-MMBench}: A comprehensive multimodal evaluation benchmark
  towards general medical {AI}, 2024{\natexlab{b}}.
\newblock arXiv:2408.03361.

\bibitem[Cohen et~al.(2022)Cohen, Viviano, Bertin, Morrison, Torabian,
  Guarrera, Lungren, Chaudhari, Brooks, Hashir, and
  Bertrand]{cohen2022torchxrayvision}
Joseph~Paul Cohen, Joseph~D. Viviano, Paul Bertin, Paul Morrison, Parsa
  Torabian, Matteo Guarrera, Matthew~P. Lungren, Akshay Chaudhari, Rupert
  Brooks, Mohammad Hashir, and Hadrien Bertrand.
\newblock {TorchXRayVision}: A library of chest {X-Ray} datasets and models.
\newblock In \emph{Proceedings of The 5th International Conference on Medical
  Imaging with Deep Learning}, volume 172 of \emph{Proceedings of Machine
  Learning Research}, pages 231--249, 2022.
\newblock \url{https://proceedings.mlr.press/v172/cohen22a.html}.

\bibitem[Dai et~al.(2026)Dai, She, Cheong, Han, Harris, Wei, Vahedifard, Saria,
  Stevens, and Liang]{dai2026qoqmed3}
David Dai, Jeannie She, Jiaee Cheong, Xing Han, Carl Harris, Haowen Wei, Farzan
  Vahedifard, Suchi Saria, Robert Stevens, and Paul Liang.
\newblock {QoQ-Med3}: A multimodal reasoning foundation model for clinical
  analysis.
\newblock \emph{npj Digital Medicine}, 9:\penalty0 812, 2026.
\newblock \doi{10.1038/s41746-026-02945-3}.

\bibitem[{DeepSeek-AI}(2026)]{deepseek2026flash}
{DeepSeek-AI}.
\newblock {DeepSeek-V4.1-Flash: Smarter, Faster, More Efficient}.
\newblock \url{https://api-docs.deepseek.com/news/news260910/}, 2026.
\newblock Accessed November 11, 2026.

\bibitem[Du et~al.(2026{\natexlab{a}})Du, Zhao, Zhao, Li, Gao, Wang, Xu, Cui,
  and Qin]{du2026reliability}
Yanrui Du, Danyang Zhao, Sendong Zhao, Wenhao Li, Yibo Gao, Haochun Wang,
  Zhuoer Xu, Shiwen Cui, and Bing Qin.
\newblock {How Reliable Are System-One Decisions in Medicine? A Comparative
  Study of Jev, Jev-like Models, and LLMs}, 2026{\natexlab{a}}.
\newblock arXiv:2610.18529.

\bibitem[Du et~al.(2026{\natexlab{b}})Du, Wang, Chen, Chen, Zhang, Zhang, Zhou,
  Xu, Kong, Zhou, Liu, and Zhu]{du2026care}
Yuetian Du, Yucheng Wang, Zhenyuan Chen, Luyuan Chen, Rongyu Zhang, Jinjian
  Zhang, Wei Zhou, Zhijie Xu, Ming Kong, Zhan Zhou, Jie Liu, and Qiang Zhu.
\newblock {CARE}: Confidence-aware reasoning for reliable medical {VQA}.
\newblock In \emph{International Conference on Medical Image Computing and
  Computer-Assisted Intervention}, 2026{\natexlab{b}}.
\newblock arXiv:2608.10964.

\bibitem[Efron(1979)]{efron1979bootstrap}
Bradley Efron.
\newblock Bootstrap methods: Another look at the jackknife.
\newblock \emph{The Annals of Statistics}, 7\penalty0 (1):\penalty0 1--26,
  1979.
\newblock \doi{10.1214/aos/1176344552}.

\bibitem[Elsharief et~al.(2025)Elsharief, Shurrab, Jorf, Lopez, Geras, and
  Shamout]{elsharief2025medmod}
Shaza Elsharief, Saeed Shurrab, Baraa~Al Jorf, Leopoldo Julian~Lechuga Lopez,
  Krzysztof~J. Geras, and Farah~E. Shamout.
\newblock {MedMod}: Multimodal benchmark for medical prediction tasks with
  electronic health records and chest {X-Ray} scans.
\newblock In \emph{Proceedings of the Sixth Conference on Health, Inference,
  and Learning}, volume 287 of \emph{Proceedings of Machine Learning Research},
  pages 781--803. PMLR, 2025.
\newblock \url{https://proceedings.mlr.press/v287/elsharief25a.html}.

\bibitem[Fawcett(2006)]{fawcett2006roc}
Tom Fawcett.
\newblock An introduction to {ROC} analysis.
\newblock \emph{Pattern Recognition Letters}, 27\penalty0 (8):\penalty0
  861--874, 2006.
\newblock \doi{10.1016/j.patrec.2005.10.010}.

\bibitem[Geifman and El-Yaniv(2017)]{geifman2017selective}
Yonatan Geifman and Ran El-Yaniv.
\newblock {Selective Classification for Deep Neural Networks}.
\newblock In \emph{Advances in Neural Information Processing Systems},
  volume~30, 2017.
\newblock
  \url{https://proceedings.neurips.cc/paper_files/paper/2017/file/4a8423d5e91fda00bb7e46540e2b0cf1-Paper.pdf}.

\bibitem[Gong et~al.(2025)Gong, Ji, Liu, Wu, Yan, Liu, Wu, Pan, Jian, Zhang,
  Hu, and Li]{gong2026medcmr}
Haozhen Gong, Xiaozhong Ji, Yuansen Liu, Wenbin Wu, Xiaoxiao Yan, Jingjing Liu,
  Kai Wu, Jiazhen Pan, Bailiang Jian, Jiangning Zhang, Xiaobin Hu, and
  Hongwei~Bran Li.
\newblock {Med-CMR}: A fine-grained benchmark integrating visual evidence and
  clinical logic for medical complex multimodal reasoning, 2025.
\newblock arXiv:2512.00818.

\bibitem[{Google DeepMind}(2026)]{google2026gemini}
{Google DeepMind}.
\newblock {Gemini 3.5 Flash}.
\newblock \url{https://ai.google.dev/gemini-api/docs/models/gemini-3.5-flash},
  2026.
\newblock Accessed November 11, 2026.

\bibitem[Griot et~al.(2025)Griot, Hemptinne, Vanderdonckt, and
  Yuksel]{griot2025metacognition}
Maxime Griot, Coralie Hemptinne, Jean Vanderdonckt, and Demet Yuksel.
\newblock Large language models lack essential metacognition for reliable
  medical reasoning.
\newblock \emph{Nature Communications}, 16:\penalty0 642, 2025.
\newblock \doi{10.1038/s41467-024-55628-6}.

\bibitem[Guan et~al.(2024)Guan, Liu, Wu, et~al.]{guan2024hallusionbench}
Tianrui Guan, Fuxiao Liu, Xiyang Wu, et~al.
\newblock {HallusionBench}: An advanced diagnostic suite for entangled language
  hallucination and visual illusion in large vision-language models.
\newblock In \emph{Proceedings of the IEEE/CVF Conference on Computer Vision
  and Pattern Recognition}, pages 14375--14385, 2024.
\newblock \doi{10.1109/CVPR52733.2024.01363}.

\bibitem[Guo et~al.(2017)Guo, Pleiss, Sun, and Weinberger]{guo2017calibration}
Chuan Guo, Geoff Pleiss, Yu~Sun, and Kilian~Q. Weinberger.
\newblock On calibration of modern neural networks.
\newblock In \emph{Proceedings of the 34th International Conference on Machine
  Learning}, volume~70 of \emph{Proceedings of Machine Learning Research},
  pages 1321--1330. PMLR, 2017.

\bibitem[Hu et~al.(2024)Hu, Li, Lu, Shao, He, Qiao, and Luo]{hu2024omnimedvqa}
Yutao Hu, Tianbin Li, Quanfeng Lu, Wenqi Shao, Junjun He, Yu~Qiao, and Ping
  Luo.
\newblock {OmniMedVQA}: A new large-scale comprehensive evaluation benchmark
  for medical {LVLM}.
\newblock In \emph{Proceedings of the IEEE/CVF Conference on Computer Vision
  and Pattern Recognition}, pages 22170--22183, 2024.
\newblock
  \url{https://openaccess.thecvf.com/content/CVPR2024/html/Hu_OmniMedVQA_A_New_Large-Scale_Comprehensive_Evaluation_Benchmark_for_Medical_LVLM_CVPR_2024_paper.html}.

\bibitem[Huang et~al.(2017)Huang, Liu, van~der Maaten, and
  Weinberger]{huang2017densenet}
Gao Huang, Zhuang Liu, Laurens van~der Maaten, and Kilian~Q. Weinberger.
\newblock Densely connected convolutional networks.
\newblock In \emph{Proceedings of the IEEE Conference on Computer Vision and
  Pattern Recognition}, pages 4700--4708, 2017.
\newblock
  \url{https://openaccess.thecvf.com/content_cvpr_2017/html/Huang_Densely_Connected_Convolutional_CVPR_2017_paper.html}.

\bibitem[Irvin et~al.(2019)Irvin, Rajpurkar, Ko, et~al.]{irvin2019chexpert}
Jeremy Irvin, Pranav Rajpurkar, Michael Ko, et~al.
\newblock {CheXpert}: A large chest radiograph dataset with uncertainty labels
  and expert comparison.
\newblock In \emph{Proceedings of the AAAI Conference on Artificial
  Intelligence}, volume~33, pages 590--597, 2019.
\newblock \doi{10.1609/aaai.v33i01.3301590}.

\bibitem[Jin et~al.(2021)Jin, Pan, Oufattole, Weng, Fang, and
  Szolovits]{jin2020medqa}
Di~Jin, Eileen Pan, Nassim Oufattole, Wei-Hung Weng, Hanyi Fang, and Peter
  Szolovits.
\newblock What disease does this patient have? a large-scale open domain
  question answering dataset from medical exams.
\newblock \emph{Applied Sciences}, 11\penalty0 (14):\penalty0 6421, 2021.
\newblock \doi{10.3390/app11146421}.

\bibitem[Jin et~al.(2019)Jin, Dhingra, Liu, Cohen, and Lu]{jin2019pubmedqa}
Qiao Jin, Bhuwan Dhingra, Zhengping Liu, William~W. Cohen, and Xinghua Lu.
\newblock {PubMedQA}: A dataset for biomedical research question answering.
\newblock In \emph{Proceedings of the 2019 Conference on Empirical Methods in
  Natural Language Processing and the 9th International Joint Conference on
  Natural Language Processing}, pages 2567--2577, 2019.
\newblock \doi{10.18653/v1/D19-1259}.

\bibitem[Johnson et~al.(2019)Johnson, Lungren, Peng, Lu, Mark, Berkowitz, and
  Horng]{johnson2019mimiccxrjpg}
Alistair E.~W. Johnson, Matthew Lungren, Yifan Peng, Zhiyong Lu, Roger Mark,
  Seth Berkowitz, and Steven Horng.
\newblock {MIMIC-CXR-JPG}: Chest radiographs with structured labels (version
  2.0.0).
\newblock PhysioNet, 2019.

\bibitem[Johnson et~al.(2023{\natexlab{a}})Johnson, Bulgarelli, Pollard, Celi,
  Mark, and Horng]{johnson2023mimiced}
Alistair E.~W. Johnson, Lucas Bulgarelli, Tom~J. Pollard, Leo~Anthony Celi,
  Roger Mark, and Steven Horng.
\newblock {MIMIC-IV-ED} (version 2.2).
\newblock PhysioNet, 2023{\natexlab{a}}.

\bibitem[Johnson et~al.(2023{\natexlab{b}})Johnson, Pollard, Horng, Celi, and
  Mark]{johnson2023mimicnote}
Alistair E.~W. Johnson, Tom~J. Pollard, Steven Horng, Leo~Anthony Celi, and
  Roger Mark.
\newblock {MIMIC-IV-Note}: Deidentified free-text clinical notes (version 2.2).
\newblock PhysioNet, 2023{\natexlab{b}}.

\bibitem[Johnson et~al.(2024)Johnson, Bulgarelli, Pollard, Gow, Moody, Horng,
  Celi, and Mark]{johnson2023mimic}
Alistair E.~W. Johnson, Lucas Bulgarelli, Tom~J. Pollard, Brian Gow, Benjamin
  Moody, Steven Horng, Leo~Anthony Celi, and Roger Mark.
\newblock {MIMIC-IV} (version 3.1).
\newblock PhysioNet, 2024.

\bibitem[Kadavath et~al.(2022)Kadavath, Conerly, Askell, Henighan, Drain,
  Perez, Schiefer, Hatfield-Dodds, DasSarma, Tran-Johnson, Johnston, El-Showk,
  Jones, Elhage, Hume, Chen, Bai, Bowman, Fort, Ganguli, Hernandez, Jacobson,
  Kernion, Kravec, Lovitt, Ndousse, Olsson, Ringer, Amodei, Brown, Clark,
  Joseph, Mann, McCandlish, Olah, and Kaplan]{kadavath2022selfeval}
Saurav Kadavath, Tom Conerly, Amanda Askell, Tom Henighan, Dawn Drain, Ethan
  Perez, Nicholas Schiefer, Zac Hatfield-Dodds, Nova DasSarma, Eli
  Tran-Johnson, Scott Johnston, Sheer El-Showk, Andy Jones, Nelson Elhage,
  Tristan Hume, Anna Chen, Yuntao Bai, Sam Bowman, Stanislav Fort, Deep
  Ganguli, Danny Hernandez, Josh Jacobson, Jackson Kernion, Shauna Kravec,
  Liane Lovitt, Kamal Ndousse, Catherine Olsson, Sam Ringer, Dario Amodei, Tom
  Brown, Jack Clark, Nicholas Joseph, Ben Mann, Sam McCandlish, Chris Olah, and
  Jared Kaplan.
\newblock {Language Models (Mostly) Know What They Know}, 2022.
\newblock arXiv:2207.05221.

\bibitem[Lee et~al.(2026)Lee, Sha, Jeong, Pan, and Chiang]{lee2026medjev}
Simon~A. Lee, Jiahang Sha, Moonseong Jeong, Yunbei Pan, and Jeffrey~N. Chiang.
\newblock {MedJev}: Evaluating zero-shot system-one decision making in
  medicine, 2026.
\newblock arXiv:2610.36006.

\bibitem[Madaan et~al.(2023)Madaan, Tandon, Gupta, Hallinan, Gao, Wiegreffe,
  Alon, Dziri, Prabhumoye, Yang, Gupta, Majumder, Hermann, Welleck,
  Yazdanbakhsh, and Clark]{madaan2023selfrefine}
Aman Madaan, Niket Tandon, Prakhar Gupta, Skyler Hallinan, Luyu Gao, Sarah
  Wiegreffe, Uri Alon, Nouha Dziri, Shrimai Prabhumoye, Yiming Yang, Shashank
  Gupta, Bodhisattwa~Prasad Majumder, Katherine Hermann, Sean Welleck, Amir
  Yazdanbakhsh, and Peter Clark.
\newblock {Self-Refine: Iterative Refinement with Self-Feedback}.
\newblock In \emph{Advances in Neural Information Processing Systems},
  volume~36, 2023.
\newblock
  \url{https://proceedings.neurips.cc/paper_files/paper/2023/hash/91edff07232fb1b55a505a9e9f6c0ff3-Abstract-Conference.html}.

\bibitem[Madrid-Garc{\'i}a and Merino-Barbancho(2026)]{madrid2026jevmedicine}
Alfredo Madrid-Garc{\'i}a and Beatriz Merino-Barbancho.
\newblock {Jev} in medicine: A benchmark evaluation, 2026.
\newblock arXiv:2609.34024.

\bibitem[{OpenAI}(2026)]{openai2026gpt}
{OpenAI}.
\newblock {GPT-6.1 Sol}.
\newblock \url{https://openai.com/index/introducing-gpt-6-1-sol/}, 2026.
\newblock Accessed November 11, 2026.

\bibitem[Pal et~al.(2022)Pal, Umapathi, and Sankarasubbu]{pal2022medmcqa}
Ankit Pal, Logesh~Kumar Umapathi, and Malaikannan Sankarasubbu.
\newblock {MedMCQA}: A large-scale multi-subject multi-choice dataset for
  medical domain question answering.
\newblock In \emph{Proceedings of the Conference on Health, Inference, and
  Learning}, volume 174 of \emph{Proceedings of Machine Learning Research},
  pages 248--260. PMLR, 2022.

\bibitem[Peng et~al.(2018)Peng, Wang, Lu, Bagheri, Summers, and
  Lu]{peng2018negbio}
Yifan Peng, Xiaosong Wang, Le~Lu, Mohammadhadi Bagheri, Ronald Summers, and
  Zhiyong Lu.
\newblock {NegBio}: A high-performance tool for negation and uncertainty
  detection in radiology reports.
\newblock In \emph{AMIA Joint Summits on Translational Science Proceedings},
  volume 2017, pages 188--196, 2018.
\newblock arXiv:1712.05898.

\bibitem[Platt(1999)]{platt1999probabilistic}
John~C. Platt.
\newblock Probabilistic outputs for support vector machines and comparisons to
  regularized likelihood methods.
\newblock In \emph{Advances in Large Margin Classifiers}, pages 61--74. MIT
  Press, 1999.

\bibitem[Prokhorenkova et~al.(2018)Prokhorenkova, Gusev, Vorobev, Dorogush, and
  Gulin]{prokhorenkova2018catboost}
Liudmila Prokhorenkova, Gleb Gusev, Aleksandr Vorobev, Anna~Veronika Dorogush,
  and Andrey Gulin.
\newblock {CatBoost}: Unbiased boosting with categorical features.
\newblock In \emph{Advances in Neural Information Processing Systems},
  volume~31, 2018.
\newblock
  \url{https://proceedings.neurips.cc/paper/2018/hash/14491b756b3a51daac41c24863285549-Abstract.html}.

\bibitem[Srivastava(2026)]{microsoft2026}
Achint Srivastava.
\newblock Introducing {Microsoft-Decision-1}, our model for fast
  decision-making.
\newblock
  \url{https://commandline.microsoft.com/microsoft-decision-1-model-foundry/},
  2026.
\newblock Microsoft Command Line, October 9, 2026.

\bibitem[Wienholt et~al.(2026)Wienholt, Hauke, Kuhl, Kather, Nebelung, and
  Truhn]{wienholt2026singlepass}
Patrick Wienholt, Frederik Hauke, Christiane Kuhl, Jakob~Nikolas Kather, Sven
  Nebelung, and Daniel Truhn.
\newblock {Single-Pass Decision Scores Enable Rapid Classification with
  Adjustable Thresholds in Medical Multimodal Large Language Models}, 2026.
\newblock arXiv:2610.23988.

\bibitem[Xia et~al.(2024)Xia, Chen, Tian, Gong, Hou, Xu, Wu, Fan, Zhou, Zhu,
  Zheng, Wang, Wang, Zhang, Bansal, Niethammer, Huang, Zhu, Li, Sun, Ge, Li,
  Zou, and Yao]{xia2024cares}
Peng Xia, Ze~Chen, Juanxi Tian, Yangrui Gong, Ruibo Hou, Yue Xu, Zhenbang Wu,
  Zhiyuan Fan, Yiyang Zhou, Kangyu Zhu, Wenhao Zheng, Zhaoyang Wang, Xiao Wang,
  Xuchao Zhang, Chetan Bansal, Marc Niethammer, Junzhou Huang, Hongtu Zhu, Yun
  Li, Jimeng Sun, Zongyuan Ge, Gang Li, James Zou, and Huaxiu Yao.
\newblock {CARES}: A comprehensive benchmark of trustworthiness in medical
  vision language models.
\newblock In \emph{Advances in Neural Information Processing Systems}, 2024.
\newblock NeurIPS Datasets and Benchmarks Track, arXiv:2406.06007.

\bibitem[Xie et~al.(2022)Xie, Zhou, Lee, Tan, Li, Rajnthern, Chee, Chakraborty,
  Wong, Dagan, Ong, Gao, and Liu]{xie2022mimic4ed}
Feng Xie, Jun Zhou, Jin~Wee Lee, Mingrui Tan, Siqi Li, Logasan~S/O Rajnthern,
  Marcel~Lucas Chee, Bibhas Chakraborty, An-Kwok~Ian Wong, Alon Dagan, Marcus
  Eng~Hock Ong, Fei Gao, and Nan Liu.
\newblock Benchmarking emergency department prediction models with machine
  learning and public electronic health records.
\newblock \emph{Scientific Data}, 9\penalty0 (1):\penalty0 658, 2022.
\newblock \doi{10.1038/s41597-022-01782-9}.

\bibitem[Xu et~al.(2025)Xu, Chan, Li, Aljunied, Yuan, Wang, Xiao, Chen, Liu,
  Li, Sun, Shen, Wang, Tan, Zhao, Xu, Zhang, and Rong]{xu2025lingshu}
Weiwen Xu, Hou~Pong Chan, Long Li, Mahani Aljunied, Ruifeng Yuan, Jianyu Wang,
  Chenghao Xiao, Guizhen Chen, Chaoqun Liu, Zhaodonghui Li, Yu~Sun, Junao Shen,
  Chaojun Wang, Jie Tan, Deli Zhao, Tingyang Xu, Hao Zhang, and Yu~Rong.
\newblock {Lingshu}: A generalist foundation model for unified multimodal
  medical understanding and reasoning, 2025.
\newblock arXiv:2506.07044.

\bibitem[Yang et~al.(2026)Yang, Vrettos, Ben~Chaaben, Drexel, L{\"u}bberstedt,
  Moll, Narayanan, Stumpf, Bercea, Wang, Vassalou, Braitsch, Meddeb,
  Ziegelmayer, Graf, Makowski, Adams, Navab, Klontzas, and
  Bressem]{yang2026system1}
Xiufeng Yang, Konstantinos Vrettos, Zeineb Ben~Chaaben, Fabian Drexel, Jannik
  L{\"u}bberstedt, Johannes Moll, Anirudh Narayanan, Frederike Stumpf,
  Cosmin~I. Bercea, Jiawen Wang, Evangelia~E. Vassalou, Krischan Braitsch,
  Aymen Meddeb, Sebastian Ziegelmayer, Markus Graf, Marcus~R. Makowski, Lisa
  Adams, Nassir Navab, Michail~E. Klontzas, and Keno Bressem.
\newblock {The Value of System 1 Models in Medicine}, 2026.
\newblock arXiv:2610.31315.

\bibitem[Zadrozny and Elkan(2002)]{zadrozny2002isotonic}
Bianca Zadrozny and Charles Elkan.
\newblock Transforming classifier scores into accurate multiclass probability
  estimates.
\newblock In \emph{Proceedings of the Eighth ACM SIGKDD International
  Conference on Knowledge Discovery and Data Mining}, pages 694--699, 2002.
\newblock \doi{10.1145/775047.775151}.

\bibitem[{Z.ai}(2026)]{zai2026glm}
{Z.ai}.
\newblock {GLM-5.3-Flash/FlashX}.
\newblock \url{https://docs.z.ai/guides/vlm/glm-5.3-flash}, 2026.
\newblock Accessed November 11, 2026.

\bibitem[Zhang et~al.(2026)Zhang, Vuong, Wagner, Bang, Ding, Su, Cipperman,
  Chen, Lefkes, Kahidi, Lu, Tian, Luo, Ma, Pettit, Le, and
  Mahmood]{zhang2026cs1}
Andrew Zhang, Trinh T.~L. Vuong, Sophia~J. Wagner, Dongmin Bang, Tong Ding,
  Yuchang Su, Mary Cipperman, Christina~S. Chen, Judith Lefkes, Ramin Kahidi,
  Ming~Y. Lu, Caiwei Tian, Tianhao Luo, Jingnan Ma, Rowland Pettit, Long~Phi
  Le, and Faisal Mahmood.
\newblock {A general-purpose System One decision model for clinical records},
  2026.
\newblock arXiv:2610.27099.

\bibitem[Zhu et~al.(2025)Zhu, Huang, Mu, Huang, Nie, Liu, Zhang, Liu, and
  Zhang]{zhu2025diagnosisarena}
Yakun Zhu, Zhongzhen Huang, Linjie Mu, Yutong Huang, Wei Nie, Jiaji Liu,
  Shaoting Zhang, Pengfei Liu, and Xiaofan Zhang.
\newblock {DiagnosisArena}: Benchmarking diagnostic reasoning for large
  language models, 2025.
\newblock arXiv:2505.14107.

\bibitem[Zuo et~al.(2025)Zuo, Qu, Li, Chen, Zhu, Hua, Zhang, Ding, and
  Zhou]{zuo2025medxpert}
Yuxin Zuo, Shang Qu, Yifei Li, Zhang-Ren Chen, Xuekai Zhu, Ermo Hua, Kaiyan
  Zhang, Ning Ding, and Bowen Zhou.
\newblock {MedXpertQA}: Benchmarking expert-level medical reasoning and
  understanding.
\newblock In \emph{Proceedings of the 42nd International Conference on Machine
  Learning}, volume 267 of \emph{Proceedings of Machine Learning Research},
  pages 80961--80990, 2025.
\newblock \url{https://proceedings.mlr.press/v267/zuo25a.html}.

\end{thebibliography}
}

\newpage
\beginappendix
\setcounter{figure}{0}
\setcounter{table}{0}
\renewcommand{\thefigure}{S\arabic{figure}}
\renewcommand{\theHfigure}{S\arabic{figure}}
\renewcommand{\thetable}{S\arabic{table}}
\renewcommand{\theHtable}{S\arabic{table}}

\noindent\textbf{Contents.}
This appendix provides complete technical documentation and extended empirical analyses for \textbf{MedDM-Bench}, organized as follows:
\begin{itemize}[leftmargin=1.4em,topsep=4pt,itemsep=2pt,parsep=0pt]
    \item \textbf{Appendix~\ref{sec:supp_overview} --- MedDM-Bench Overview, Case Coverage, and Comparison with Existing Benchmarks} (Tables~\ref{tab:s_comp}--\ref{tab:s_overlap}): dataset positioning, relation to existing clinical/multimodal benchmarks, $16\times 6$ diagnostic-group coverage, and within-encounter visual--clinical overlap.
    \item \textbf{Appendix~\ref{sec:supp_cohort} --- Benchmark Construction, Source Prevalence, and Cohort Supports} (Tables~\ref{tab:s1}--\ref{tab:s3}): 14-task counts, pre-sampling source prevalence, observation windows, temporal audit, support-set reconciliation, and stratified manual audit.
    \item \textbf{Appendix~\ref{sec:supp_protocols} --- Evaluation Protocols, Prompts, and Coverage Audit} (Tables~\ref{tab:s_schema}--\ref{tab:s4}): frozen-reader prompt, image preprocessing, local medical VLM setup, provider-neutral JSON Schema and workflow arm contracts, control queries, statistical inference, valid-output coverage, and public reproducibility release.
    \item \textbf{Appendix~\ref{sec:supp_baselines} --- Expanded Benchmark Results, Interfaces, and Task-Specific Baselines} (Tables~\ref{tab:s5}--\ref{tab:s8}): five-model native-image support, three-interface finding comparisons, supervised tabular and CART triage baselines, and image-only DenseNet121/BiomedCLIP/reader baselines.
    \item \textbf{Appendix~\ref{sec:supp_b1} --- Controlled Single-Pass vs.\ Structured JSON Comparison} (Tables~\ref{tab:s9}--\ref{tab:s10}): matched-weight, matched-hardware H20 comparison of single-pass logit scoring vs.\ JSON generation across all 6,663 multimodal binary records.
    \item \textbf{Appendix~\ref{sec:supp_calibration} --- Calibration, Reliability Diagrams, Operating Thresholds, and Prevalence Sensitivity} (Figs.~\ref{fig:s1}--\ref{fig:s4}, Tables~\ref{tab:s11}--\ref{tab:s13}): Platt and isotonic contrasts, 10-bin reliability diagrams, OOF90 false-negative recovery, and 1\%--50\% prior-odds sensitivity.
    \item \textbf{Appendix~\ref{sec:supp_modular} --- Modular Reader--Downstream Analysis} (Tables~\ref{tab:s14}--\ref{tab:s15}): fixed-reader JEV-1.14 vs.\ Microsoft-Decision-1 contrasts across all 16 risk--reader pairs, crossed reader--downstream matrix, and $4\times 2$ variance sensitivity.
    \item \textbf{Appendix~\ref{sec:supp_interventions} --- Complete Evidence Perturbation Analysis} (Figs.~\ref{fig:s6}--\ref{fig:s7}, Tables~\ref{tab:s17}--\ref{tab:s18}): cross-model E0--E3 perturbation summary, paired E3$-$E2 $\Delta$AUROC forest plot, and dual-denominator high-confidence error breakdown.
    \item \textbf{Appendix~\ref{sec:supp_workflow} --- Structured Review Workflow and Selective Error Detection} (Figs.~\ref{fig:s8}--\ref{fig:s9}, Tables~\ref{tab:s19}--\ref{tab:s21}): matched 50-case workflow interactions across 14 tasks, 700-case control-signal audit, and multi-task selective error detection AURC.
\end{itemize}

\section{MedDM-Bench Overview, Case Coverage, and Comparison with Existing Benchmarks}
\label{sec:supp_overview}

\paragraph{Dataset positioning and core contributions.}
MedDM-Bench is an encounter-linked multimodal benchmark pairing structured electronic health records (EHRs) with frontal chest radiographs across both emergency department (ED) and inpatient care.
Its design combines two complementary dataset properties with a unified diagnostic evaluation protocol:
(1) Deliberate $16\times 6$ diagnostic-group coverage: all six encounter-level clinical targets are systematically sampled across the same 16 diagnosis-defined adult case groups (assigned deterministically from the first strictly mapped primary diagnosis code, used solely for stratification rather than as an input prompt field), populating all 96 task-by-group cells (23--222 records per cell, with both binary outcome classes present in 59/64 binary cells). This enables apples-to-apples evaluation of identical clinical endpoints across diverse presentation contexts---including respiratory, cardiovascular, neurologic, renal, dermatologic, ophthalmic, and obstetric/reproductive cases---while holding the visual modality fixed to frontal chest radiography (4,068 PA and 3,447 AP encounter links across 7,379 distinct radiographs).
(2) Within-encounter visual--clinical task overlap: across the 7,515 frozen encounters (5,935 ED visits and 1,580 inpatient admissions from 6,601 deduplicated patients; 297 patients appear in both settings), every encounter contributes at least one clinical task, and 1,708 encounters (22.7\%) simultaneously contribute both a radiographic finding task and at least one clinical task (1,277 ED and 431 inpatient encounters). This dual-task overlap occurs in all 96 diagnosis-group $\times$ clinical-target cells, with 2,134 encounters instantiating two or more tasks (1,819 with 2, 262 with 3, 49 with 4, and 4 with 5 tasks).

\paragraph{Relation to existing benchmarks.}
Table~\ref{tab:s_comp} positions MedDM-Bench alongside representative medical multimodal QA suites and EHR-linked clinical benchmarks.
Broad QA benchmarks such as MedXpertQA~\citep{zuo2025medxpert}, Med-CMR~\citep{gong2026medcmr}, and GMAI-MMBench~\citep{chen2024gmaimmbench} span diverse specialties and imaging modalities, but evaluate isolated exam vignettes or standalone visual questions rather than time-anchored real encounters with clinical outcomes.
Conversely, EHR-linked resources already provide strong real-world clinical foundations for distinct use cases:
EHRXQA~\citep{bae2023ehrxqa} pairs MIMIC-IV relational tables with frontal CXRs for factual and compositional QA (evaluated via QA accuracy rather than dual ED/inpatient clinical prognosis);
MedMod~\citep{elsharief2025medmod} links MIMIC-IV EHR and raw CXRs at the ICU stay level for single-setting ICU multimodal fusion;
the MIMIC-IV-ED benchmark~\citep{xie2022mimic4ed} models structured ED outcomes without raw radiographs;
MC-BEC~\citep{chen2023mcbec} captures continuously monitored ED visits with waveforms and free-text imaging reports rather than raw CXR pixels;
and QoQ-Med3~\citep{dai2026qoqmed3} evaluates multimodal reasoning over MIMIC-IV EHR, raw CXRs, and clinical notes (primary diagnosis, 48\,h survival, and length of stay) alongside modality-removal ablations and hallucination analysis, without separating dedicated ED triage/disposition/72\,h-return tracks from inpatient landmarks or testing blank-image and conflicting-report perturbations.
Accordingly, MedDM-Bench's core contribution is not to claim that prior datasets cannot support extended analyses, but to unify encounter-linked ED and inpatient EHR--CXR cohorts (with deliberate $16\times 6$ stratification) together with four standardized diagnostic protocols on the exact same cases: (i) zero-shot and patient-grouped probability calibration, (ii) modular reader--downstream variance decomposition, (iii) controlled cross-modal evidence perturbations, and (iv) selective error detection comparing answer confidence against stated evidence sufficiency.

\begin{table}[htbp]
\centering
\caption{\textbf{Comparison of MedDM-Bench with existing medical multimodal and clinical benchmarks.} EHR + Raw CXR: pairs longitudinal/triage EHR context with raw chest radiograph pixels (not reports alone); ED + Inp.: explicitly separated emergency department and inpatient prediction tracks; 16-Grp $\times$ Fixed: deliberate cross-diagnosis stratification on identical clinical endpoints; Prob.\ Calib.: zero-shot Brier and out-of-fold probability calibration audit; R--D Decouple: modular reader vs.\ downstream decomposition; Cross-Modal Interv.: controlled blank-image and conflicting-report perturbations (beyond standard modality-removal ablations); Sel.\ Error: selective error detection (AURC). ``\checkmark'' indicates explicit support; ``$\circ$'' indicates partial/report-only or single-setting scope; ``---'' indicates not part of the benchmark's default published evaluation protocol (rather than claiming the underlying data could not support ad hoc extensions).}
\label{tab:s_comp}
\begingroup\fontsize{7.0}{8.4}\selectfont\setlength{\tabcolsep}{1.2pt}\renewcommand{\arraystretch}{1.10}
\begin{tabular*}{\linewidth}{@{\extracolsep{\fill}}l l ccccccc@{}}
\toprule
Benchmark & Primary source / scope & \shortstack{EHR +\\Raw CXR} & \shortstack{ED +\\Inp.} & \shortstack{16-Grp\\$\times$ Fixed} & \shortstack{Prob.\\Calib.} & \shortstack{R--D\\Decouple} & \shortstack{Cross-Modal\\Interv.} & \shortstack{Sel.\\Error} \\
\midrule
MedXpertQA~\citep{zuo2025medxpert} & Exam QA (17 specialties) & --- & --- & --- & --- & --- & --- & --- \\
Med-CMR~\citep{gong2026medcmr} & VQA (12 imaging modalities) & --- & --- & --- & --- & --- & --- & --- \\
GMAI-MMBench~\citep{chen2024gmaimmbench} & 284 datasets, 38 modalities & --- & --- & --- & --- & --- & --- & --- \\
EHRXQA~\citep{bae2023ehrxqa} & MIMIC-IV + CXR factual QA & \checkmark & $\circ$ & --- & --- & --- & --- & --- \\
MedMod~\citep{elsharief2025medmod} & MIMIC-IV ICU + CXR & \checkmark & $\circ$ & --- & --- & --- & --- & --- \\
MIMIC-IV-ED~\citep{xie2022mimic4ed} & Structured ED EHR only & --- & $\circ$ & --- & --- & --- & --- & --- \\
MC-BEC~\citep{chen2023mcbec} & ED EHR + waveforms + reports & $\circ$ & $\circ$ & --- & --- & --- & --- & --- \\
QoQ-Med3~\citep{dai2026qoqmed3} & MIMIC EHR + CXR + notes & \checkmark & $\circ$ & --- & --- & --- & --- & --- \\
\midrule
\textbf{MedDM-Bench (Ours)} & \textbf{MIMIC ED + Inp.\ + CXR} & \textbf{\checkmark} & \textbf{\checkmark} & \textbf{\checkmark} & \textbf{\checkmark} & \textbf{\checkmark} & \textbf{\checkmark} & \textbf{\checkmark} \\
\bottomrule
\end{tabular*}\endgroup
\end{table}

\begin{table}[htbp]
\centering
\caption{\textbf{Complete $16\times 6$ diagnostic-group coverage and label support across the six encounter-level clinical targets.} Binary columns report positives / total. Disposition counts follow home / admission / transfer / incomplete care; ESI counts follow levels 1 / 2 / 3 / 4 / 5. All 96 cells are populated (23--222 records per cell), and 59/64 binary cells contain both outcome classes. Cardiovascular (773) and respiratory (706) cases together represent 18.2\% of the 8,124 clinical task records.}
\label{tab:s_grid16x6}
\begingroup\fontsize{7.2}{8.6}\selectfont\setlength{\tabcolsep}{1.5pt}\renewcommand{\arraystretch}{1.06}
\begin{tabular*}{\linewidth}{@{\extracolsep{\fill}}l rrrrrr@{}}
\toprule
Diagnostic case group & \shortstack{ED\\criticality} & \shortstack{72\,h ED\\return} & \shortstack{Inpatient\\mortality} & \shortstack{ICU after\\24\,h} & \shortstack{Disposition\\(4-way)} & \shortstack{ESI\\(levels 1--5)} \\
\midrule
Cardiovascular & 88 / 155 & 66 / 100 & 43 / 70 & 37 / 64 & 27 / 28 / 94 / 73 & 29 / 26 / 27 / 80 / 0 \\
Dermatologic & 58 / 125 & 14 / 47 & 4 / 31 & 19 / 47 & 28 / 27 / 11 / 6 & 30 / 27 / 28 / 15 / 0 \\
Endocrine / metabolic & 89 / 153 & 63 / 98 & 40 / 67 & 36 / 63 & 28 / 25 / 48 / 73 & 29 / 27 / 27 / 16 / 0 \\
Gastrointestinal & 90 / 155 & 64 / 97 & 41 / 65 & 41 / 66 & 26 / 27 / 12 / 44 & 29 / 26 / 28 / 15 / 0 \\
Hematologic & 89 / 153 & 16 / 49 & 41 / 67 & 33 / 60 & 26 / 27 / 13 / 5 & 28 / 26 / 27 / 5 / 0 \\
Hepatobiliary & 88 / 152 & 10 / 44 & 45 / 70 & 37 / 63 & 25 / 26 / 2 / 4 & 28 / 27 / 27 / 0 / 0 \\
Immune / rheumatologic & 0 / 66 & 1 / 34 & 4 / 31 & 6 / 29 & 26 / 27 / 1 / 1 & 8 / 26 / 26 / 2 / 0 \\
Musculoskeletal & 89 / 155 & 63 / 97 & 44 / 71 & 35 / 61 & 28 / 25 / 63 / 47 & 29 / 28 / 26 / 77 / 1 \\
Neurologic & 93 / 160 & 63 / 97 & 43 / 68 & 38 / 63 & 25 / 26 / 90 / 72 & 28 / 27 / 26 / 35 / 1 \\
Ophthalmic & 4 / 68 & 5 / 39 & 0 / 24 & 0 / 25 & 27 / 23 / 2 / 2 & 28 / 26 / 24 / 2 / 0 \\
ENT / oral & 17 / 82 & 46 / 80 & 2 / 26 & 5 / 29 & 25 / 26 / 3 / 18 & 26 / 26 / 27 / 80 / 0 \\
Pancreatic & 48 / 114 & 2 / 24 & 9 / 33 & 24 / 50 & 24 / 26 / 0 / 0 & 20 / 27 / 24 / 0 / 0 \\
Renal & 91 / 156 & 8 / 41 & 40 / 67 & 37 / 64 & 23 / 27 / 7 / 3 & 25 / 24 / 26 / 4 / 0 \\
Reproductive / obstetric & 11 / 77 & 8 / 42 & 0 / 25 & 0 / 23 & 26 / 25 / 8 / 2 & 23 / 27 / 23 / 3 / 0 \\
Respiratory & 93 / 160 & 65 / 99 & 43 / 68 & 38 / 63 & 26 / 26 / 35 / 71 & 27 / 25 / 27 / 78 / 1 \\
Genitourinary & 92 / 157 & 32 / 65 & 10 / 34 & 13 / 38 & 26 / 24 / 27 / 7 & 29 / 26 / 27 / 11 / 0 \\
\midrule
\textbf{Total} & \textbf{1,040 / 2,088} & \textbf{526 / 1,053} & \textbf{409 / 817} & \textbf{399 / 808} & \textbf{416 / 415 / 416 / 428} & \textbf{416 / 421 / 420 / 423 / 3} \\
\bottomrule
\end{tabular*}\endgroup
\end{table}

\begin{table}[htbp]
\centering
\caption{\textbf{Compact summary of radiographic finding coverage and within-encounter visual--clinical task overlap.} Left: distribution of the 1,897 finding records across ED and inpatient encounters and across the 16 linked diagnostic case groups (126/128 finding $\times$ group cells populated; 115/128 contain both classes). Right: encounter-level co-occurrence of each clinical target with at least one radiographic finding task (1,708 unique dual-task encounters out of 7,515 total, spanning all 96 group $\times$ target cells: 1,277/5,935 ED and 431/1,580 inpatient encounters).}
\label{tab:s_overlap}
\begingroup\fontsize{7.5}{9.0}\selectfont\setlength{\tabcolsep}{2.8pt}\renewcommand{\arraystretch}{1.07}
\begin{tabular*}{\linewidth}{@{\extracolsep{\fill}}lrrrrr @{\hspace{12pt}} lrrr@{}}
\toprule
\multicolumn{6}{c}{\textbf{(a) Radiographic findings across settings and 16 case groups}} & \multicolumn{4}{c}{\textbf{(b) Clinical--finding co-occurrence}} \\
\cmidrule(lr){1-6}\cmidrule(l){7-10}
Finding & ED $n$ & Inp.\ $n$ & Pos./Total & Grps & 2-cls & Clinical target & Dual enc. & Grps & Range/grp \\
\midrule
Atelectasis & 212 & 60 & 133 / 272 & 16 & 16 & ED criticality & 525 & 16 & 15--49 \\
Cardiomegaly & 190 & 75 & 131 / 265 & 16 & 16 & 72\,h ED return & 209 & 16 & 6--26 \\
Consolidation & 175 & 59 & 117 / 234 & 16 & 15 & Inpatient mortality & 242 & 16 & 3--28 \\
Edema & 212 & 66 & 139 / 278 & 16 & 14 & ICU after 24\,h & 198 & 16 & 3--20 \\
Lung opacity & 211 & 59 & 134 / 270 & 16 & 16 & Disposition & 347 & 16 & 6--43 \\
Pleural effusion & 188 & 63 & 124 / 251 & 16 & 15 & ESI & 330 & 16 & 12--34 \\
Pneumothorax & 33 & 19 & 26 / 52 & 14 & 8 & Unique dual enc. & \textbf{1,708} & \textbf{16} & \textbf{22.7\%} \\
Support devices & 189 & 86 & 134 / 275 & 16 & 15 & ED / Inp.\ dual & \multicolumn{3}{r}{1,277/5,935 \;|\; 431/1,580} \\
\midrule
\textbf{Total findings} & \textbf{1,410} & \textbf{487} & \textbf{938 / 1,897} & \textbf{126/128} & \textbf{115/128} & \multicolumn{4}{r}{All 96 group $\times$ target cells have $\ge 3$ dual enc.} \\
\bottomrule
\end{tabular*}\endgroup
\end{table}

\FloatBarrier
\section{Benchmark Construction, Source Prevalence, and Cohort Supports}
\label{sec:supp_cohort}

\paragraph{Data provenance and cohort assembly.}
MedDM-Bench links four credentialed PhysioNet MIMIC resources: hospital and ICU tables from MIMIC-IV v3.1~\citep{johnson2023mimic}, emergency department (ED) records from MIMIC-IV-ED v2.2~\citep{johnson2023mimiced}, clinical notes from MIMIC-IV-Note v2.2~\citep{johnson2023mimicnote}, and frontal chest radiographs from MIMIC-CXR-JPG v2.0.0~\citep{johnson2019mimiccxrjpg}.
After excluding all 212 pilot-development patients globally across every task, the formal benchmark spans 6,601 deduplicated patients, 7,515 clinical encounters, 7,379 distinct frontal chest radiographs, and 10,021 task records across 14 tasks.
A single patient may contribute multiple encounters, and a single encounter may appear in more than one task when task-specific eligibility criteria are met; all cross-validation splits and bootstrap resamples are grouped strictly at the patient level.

\begin{table}[htbp]
\centering
\caption{\textbf{Formal benchmark task counts, sampled class composition, and pre-sampling source-cohort prevalence.} Formal records and patients reflect the 10,021-record evaluation suite (patients are unique within each row). Source-cohort denominators count all image-linkable encounters (clinical tasks) or deduplicated studies (radiographic findings) passing global pilot exclusion and task-specific quality filters prior to stratified sampling. Disposition counts follow home / admission / transfer / incomplete care; ESI follows levels 1--5.}
\label{tab:s1}
\begingroup\footnotesize\setlength{\tabcolsep}{3.5pt}\renewcommand{\arraystretch}{1.10}
\begin{tabular*}{\linewidth}{@{\extracolsep{\fill}}lrrrrrr@{}}
\toprule
Task & Formal $n$ & Patients & Sampled pos./classes & Source pos. & Source $N$ & Source prev.\ (\%) \\
\midrule
Atelectasis & 272 & 271 & 133 & 10,121 & 53,660 & 18.86 \\
Cardiomegaly & 265 & 261 & 131 & 9,035 & 53,905 & 16.76 \\
Consolidation & 234 & 231 & 117 & 1,564 & 48,379 & 3.23 \\
Edema & 278 & 274 & 139 & 6,265 & 53,523 & 11.71 \\
Lung opacity & 270 & 267 & 134 & 14,249 & 58,110 & 24.52 \\
Pleural effusion & 251 & 250 & 124 & 8,175 & 55,602 & 14.70 \\
Pneumothorax & 52 & 52 & 26 & 639 & 48,161 & 1.33 \\
Support devices & 275 & 274 & 134 & 7,477 & 48,942 & 15.28 \\
\midrule
ED criticality & 2,088 & 2,009 & 1,040 & 6,077 & 67,281 & 9.03 \\
72\,h ED return & 1,053 & 1,012 & 526 & 1,224 & 29,881 & 4.10 \\
Inpatient mortality & 817 & 806 & 409 & 1,894 & 51,990 & 3.64 \\
ICU after 24\,h & 808 & 795 & 399 & 1,854 & 39,260 & 4.72 \\
\midrule
Disposition & 1,675 & 1,596 & 416/415/416/428 & \multicolumn{2}{r}{68,543 visits} & 43.6 / 54.6 / 0.7 / 1.1 \\
ESI & 1,683 & 1,629 & 416/421/420/423/3 & \multicolumn{2}{r}{68,896 visits} & 9.0 / 47.3 / 42.8 / 0.9 / 0.01 \\
\bottomrule
\end{tabular*}\endgroup
\end{table}

\paragraph{Pre-sampling source prevalence.}
Because binary clinical risk and radiographic finding cohorts are stratified to be approximately class-balanced ($\approx 50\%$ positive) for statistical efficiency across rare outcomes, Table~\ref{tab:s1} reports both the sampled benchmark counts and the natural class distribution of the underlying image-linkable eligible source cohorts prior to sampling.
Across the four clinical risks, natural event rates range from 3.64\% (inpatient mortality) to 9.03\% (ED criticality), falling directly within the 1\%--50\% prior-odds sensitivity grid evaluated in Appendix~\ref{sec:supp_calibration}.
Across the eight radiographic findings, natural prevalence ranges from 1.33\% (pneumothorax) and 3.23\% (consolidation) up to 24.52\% (lung opacity).
For ESI triage, level 5 accounts for only 0.009\% of eligible ED visits in the source cohort; during stratified sampling, levels 4 and 5 share a single stratum while preserving their original 1--5 reference labels, yielding 3 level-5 records in the formal cohort so that overall ESI MAE primarily reflects performance across levels 1--4.

\begin{table}[htbp]
\centering
\caption{\textbf{Observation windows, cohort exclusions, and reference target definitions.} Admission denotes inpatient hospital admission time. Each encounter uses the first frontal chest radiograph recorded within its observation window.}
\label{tab:s2}
\begingroup\footnotesize\setlength{\tabcolsep}{4pt}\renewcommand{\arraystretch}{1.12}
\begin{tabular*}{\linewidth}{@{\extracolsep{\fill}}p{0.16\linewidth}p{0.40\linewidth}p{0.39\linewidth}@{}}
\toprule
Task & Context and radiograph observation window & Reference target \\
\midrule
Radiographic findings (8) & Linked encounter structured text (excluding radiology reports); ED stay or inpatient $[-12\,\text{h}, +24\,\text{h}]$ window. & Definite agreement between MIMIC-CXR CheXpert and NegBio labels with report-language normal/conflict checks. \\
ED criticality & ED triage demographics, arrival mode, chief complaint, vitals, and first ED frontal radiograph; excludes visits with target event at or before imaging. & Death during the ED stay or linked admission, or first ICU transfer within 12\,h of ED departure. \\
72\,h ED return & ED triage context and first ED frontal radiograph among patients eligible for home discharge. & Same-hospital ED return within 72\,h after home discharge. \\
Inpatient mortality & 24\,h admission landmark; labs and first frontal radiograph from $[-12\,\text{h}, +24\,\text{h}]$, care units and prescriptions from $[0\,\text{h}, +24\,\text{h}]$. & In-hospital death among patients still admitted at the 24\,h landmark. \\
ICU after 24\,h & Same 24\,h inpatient window; excludes admissions with any ICU stay at or before the 24\,h landmark. & First ICU transfer occurring strictly after the 24\,h landmark. \\
Disposition & ED triage context and first ED frontal radiograph. & Recorded final ED discharge disposition (four-way: home, admission, transfer, incomplete care). \\
ESI & ED triage context and first ED frontal radiograph (radiograph may follow triage). & Recorded nurse-assigned Emergency Severity Index (1--5; retrospective attribute recovery). \\
\bottomrule
\end{tabular*}\endgroup
\end{table}

\paragraph{Observation windows and temporal audit.}
Table~\ref{tab:s2} summarizes observation windows and target definitions for all 14 tasks.
In the matched-report reference arm $(s_e, T_e)$, we select the nearest same-patient chest-radiograph note recorded within $\pm 2\,\text{h}$ of the imaging study timestamp and retain only the Findings and Impression sections.
Auditing report timestamps against known clinical outcomes across all 4,766 clinical risk records identifies a single ED-criticality record whose report postdated the outcome; this record is excluded from the real-report condition alone, while all text-only and native-image evaluations retain all 10,021 records.

\begin{table}[htbp]
\centering
\caption{\textbf{Reconciliation of evaluation support sizes across main-paper analyses.} Every comparative analysis uses the exact intersection of valid outputs across its participating models and conditions without imputation.}
\label{tab:s3}
\begingroup\footnotesize\setlength{\tabcolsep}{3.5pt}\renewcommand{\arraystretch}{1.10}
\begin{tabular*}{\linewidth}{@{\extracolsep{\fill}}p{0.25\linewidth}p{0.21\linewidth}p{0.49\linewidth}@{}}
\toprule
Analysis / Main-paper reference & Sample size ($n$) & Participating scope and relationship to formal cohort \\
\midrule
Formal clinical risk cohort (Sec.~\ref{sec:construction}, \ref{sec:interfaces}) & 4,766 (2,088 / 1,053 / 817 / 808) & All selected records across the four clinical risk tasks; used in the $4\times 3$ modular grid (Table~\ref{tab:main3}) and JEV-1.14 full workflow (Fig.~\ref{fig:main5}). \\
Table~\ref{tab:main1} clinical risks (text) & 4,733 (2,074 / 1,044 / 811 / 804) & Seven-model core text intersection (33 records omitted due to individual-model contract/validity gaps; also used in Fig.~\ref{fig:main3} calibration). \\
Formal radiographic finding cohort (Table~\ref{tab:main3}) & 1,897 (234--278; PTX 52) & All selected records across the eight finding tasks; used in the $4\times 3$ composed grid (Table~\ref{tab:main3}) and image-only baselines (Table~\ref{tab:s8}). \\
Five-model finding native-image support (Sec.~\ref{sec:exp_perf}) & 1,868 (232--272; PTX 52) & Intersection of the five core native-image models (Table~\ref{tab:s5}) and CXR OOF Platt/threshold calibration (Table~\ref{tab:s12}). \\
Evidence perturbation support (Fig.~\ref{fig:main4}) & 1,863 (232--271; PTX 52) & Intersection of the five core native-image models across text, native image, and E1--E3 perturbations (Tables~\ref{tab:s17}--\ref{tab:s18}). \\
Table~\ref{tab:main2} seven-model finding support & 1,395 (173--211; PTX 34) & Intersection adding Lingshu-32B and HuatuoGPT-Vision-34B; narrowed by HuatuoGPT-Vision-34B's 4,096-token context limit (Table~\ref{tab:s4}). \\
Matched multi-step review subset (Sec.~\ref{sec:exp_selective}) & 700 (50 per task; 49 disp.) & Patient-blind hash-selected subset (50 distinct patients per task) comparing JEV-1.14 and GPT across all three workflow arms (Table~\ref{tab:s19}). \\
\bottomrule
\end{tabular*}\endgroup
\end{table}

\paragraph{Support-set reconciliation.}
Because MedDM-Bench never imputes missing or contract-invalid model outputs, each multi-model comparison is evaluated on the exact common valid support of its participating models and input regimes.
Table~\ref{tab:s3} maps every sample size reported in the main paper back to the 10,021-record formal suite.

\paragraph{Stratified manual audit.}
To verify data linkage, observation windows, reference targets, and option mappings across all 14 tasks, we conducted a stratified manual audit of 220 patient-deduplicated records selected deterministically independent of model predictions (160 radiographic finding records balanced across positive and negative labels, and 60 clinical records stratified across all six clinical tasks), alongside all 14 task definitions.
Structured consistency checks following a standardized verification checklist were reviewed and confirmed by human auditors, separating radiograph inspection from matched report verification on finding tasks and verifying patient/encounter/study linkage, observation-window boundaries, target labels, and option mappings on clinical tasks. All 220 audited records and 14 task definitions passed verification with no unresolved discrepancies; reference labels remain strictly source-defined.

\section{Evaluation Protocols, Prompts, and Coverage Audit}
\label{sec:supp_protocols}

\paragraph{Sampling and frozen-reader protocol.}
Task records are sampled deterministically stratified by target label and clinical group without access to model outputs.
In the modular composed-inference arm, each frozen VLM image reader (GPT, Gemini, DeepSeek, or GLM) receives only the frontal chest radiograph $I_e$ without clinical history, laboratory values, or downstream task identity, using the exact prompt:
\begin{quote}\small
``You are a radiologist reading a single adult chest radiograph. You receive only the image. For each listed finding give the probability that it is present on this radiograph, and a one- or two-sentence impression. Return exactly one JSON object matching the supplied JSON Schema.''
\end{quote}
Each reader outputs a single JSON object containing independent probabilities in $[0,1]$ for all 14 CheXpert findings alongside a concise text impression.
Validated reader outputs are frozen once per encounter across all 7,515 encounters (100.0\% completeness across all four readers) and inserted into downstream prompts as a clearly marked automated interpretation block.

\paragraph{Image preprocessing and model execution.}
For all generative VLMs (general and medical), frontal radiographs are converted to 8-bit grayscale, resized with aspect-preserving Lanczos interpolation so that the longer side is at most 1,024 pixels (without upscaling smaller images), and encoded as high-quality JPEG.
Uniform gray-image perturbations ($\mathcal{X}_i^{\text{gray}}$) match the exact pixel dimensions of each original radiograph with constant mid-gray intensity.
Decision models (JEV-1.14, JEV-1.13, Microsoft-Decision-1) and general VLMs (GPT-6.1-sol, Gemini-3.5-Flash, DeepSeek-V4.1-Flash, GLM-5.3-FlashX) are evaluated via their official APIs (low-thinking budgets for general VLMs).
The two open-weight medical VLMs (Lingshu-32B and HuatuoGPT-Vision-34B) run locally in full bfloat16 precision without quantization on four NVIDIA H20 GPUs (96\,GB each), using deterministic greedy decoding with a 256-token output cap.
Prompts are never truncated; for HuatuoGPT-Vision-34B, requests whose expanded prompt plus image tokens and output reserve exceed its 4,096-token context window are rejected prior to generation rather than scored as empty predictions.

\paragraph{Provider-neutral prompt and output contract.}
All frozen generative VLMs receive the same provider-neutral system prompt alongside a structured payload containing the windowed clinical state $s_e$, task question $q_t$, explicit evidence references, and option criteria $\mathcal{C}_t$ (with all source and patient identifiers stripped):
\begin{quote}\small
``You are a medical benchmark answerer. Use only the supplied state and criteria. Return exactly one JSON object matching the supplied JSON Schema. Do not include markdown, explanations, patient identifiers, or facts not supported by the state.''
\end{quote}
Table~\ref{tab:s_schema} summarizes the strict output schemas enforced across the three task primitives (binary, multi-class choice, and ordinal score) together with the stage-by-stage input/output structure of the three workflow arms (Direct, Guided single, and Workflow).

\begin{table}[htbp]
\centering
\caption{\textbf{Provider-neutral output contracts and structured workflow arm specifications.} All generative JSON outputs reject undeclared fields and constrain probabilities to $[0,1]$. Single-pass decision models score the identical semantic task and option criteria natively without JSON decoding.}
\label{tab:s_schema}
\begingroup\footnotesize\setlength{\tabcolsep}{3.5pt}\renewcommand{\arraystretch}{1.10}
\begin{tabular*}{\linewidth}{@{\extracolsep{\fill}}p{0.21\linewidth}p{0.28\linewidth}p{0.46\linewidth}@{}}
\toprule
Primitive / Arm & Applicable tasks / Calls & Output contract or stage-by-stage input/output flow \\
\midrule
Binary probability & 8 radiographic findings, 4 clinical risks & Single event probability $p_i \in [0,1]$ under explicit yes/no condition criteria. \\
Multi-class choice & 4-way ED disposition & Selected disposition option, 4-class probability distribution over options, and answer confidence in $[0,1]$. \\
Ordinal score & 5-level ESI triage & Continuous expected grade in $[1,5]$, 5-level probability distribution, and answer confidence in $[0,1]$. \\
\midrule
Direct arm & 1 call / record & Original $(s_e, I_e)$, $q_t$, and $\mathcal{C}_t$ $\to$ final option probabilities $\mathbf{p}_i$. \\
Guided single arm & 1 call / record & Original $(s_e, I_e)$, $q_t$, $\mathcal{C}_t$, plus task-specific scope and review-focus guidance $\to$ final $\mathbf{p}_i$. \\
Multi-step Workflow arm & 4 or 5 calls / record & (1) Image branch ($I_e, q_t$); (2) Text branch ($s_e, q_t$); (3) Audit ($(s_e, I_e)$ + branch propositions $\to$ review need and evidence conflict); (4) Conditional review pass if review need $\ge 0.5$; (5) Final synthesis ($(s_e, I_e)$ + labeled automated branch/review outputs $\to$ final $\mathbf{p}_i$ and evidence sufficiency $\eta_i$). \\
\bottomrule
\end{tabular*}\endgroup
\end{table}

\paragraph{Structured review workflow prompts.}
The three control queries evaluated during the audit and final synthesis stages of the Workflow arm use the exact wording:
\begin{itemize}[topsep=2pt,itemsep=1pt,parsep=0pt]
    \item Review need: ``Further review is needed because evidence is uncertain, conflicting, or missing.''
    \item Evidence conflict: ``There is an actual contradiction in evidence. Complementary information from different modalities is not a contradiction.''
    \item Evidence sufficiency: ``The available evidence is sufficient to answer the original question reliably. Evaluate independently of answer; still provide answer even if evidence is insufficient.''
\end{itemize}

\paragraph{Statistical inference.}
All 95\% confidence intervals (CIs) and paired model or condition contrasts use 2,000 patient-cluster bootstrap resamples with fixed deterministic seeds.
Resampling draws patients with replacement so that all records belonging to a sampled patient share the same bootstrap weight across paired models.
Single-class AUROC resamples are recorded as undefined rather than imputed.
All CIs are pointwise 2.5th--97.5th percentile bootstrap intervals.
For out-of-fold calibration and threshold analyses, bootstrap resampling holds the fitted out-of-fold mappings fixed to characterize evaluation uncertainty; for E2/E3 interventions, recipient patients are resampled with the recipient-to-donor map fixed.

\begin{table}[htbp]
\centering
\caption{\textbf{Individual-model valid-output coverage prior to common-support intersections.} Left: valid-output rates (\%) for the five core native-image models on clinical tasks (finding tasks reach 100.0\% for JEV-1.14, GPT, and GLM; 99.8\% for Gemini; 98.6\% for DeepSeek across 1,897 records). Right: valid output counts out of selected records for the two local medical VLMs under clinical text (T) and native image (I). HuatuoGPT-Vision-34B omissions on inpatient risks stem from its 4,096-token context window.}
\label{tab:s4}
\begingroup\fontsize{7.5}{9.0}\selectfont\setlength{\tabcolsep}{2.5pt}\renewcommand{\arraystretch}{1.08}
\begin{tabular*}{\linewidth}{@{\extracolsep{\fill}}lr rrrrr rrrr@{}}
\toprule
& & \multicolumn{5}{c}{Core native-image valid rate (\%)} & \multicolumn{4}{c}{Medical VLM valid count} \\
\cmidrule(lr){3-7}\cmidrule(l){8-11}
Task & Sel.\ $n$ & JEV-1.14 & GPT & Gemini & DeepSeek & GLM & Lingshu T & Lingshu I & Huatuo T & Huatuo I \\
\midrule
ED criticality & 2,088 & 100.00 & 99.81 & 100.00 & 95.64 & 99.95 & 2,088 & 2,088 & 2,088 & 2,088 \\
72\,h ED return & 1,053 & 100.00 & 99.91 & 99.72 & 99.24 & 100.00 & 1,053 & 1,053 & 1,053 & 1,053 \\
Inpatient mortality & 817 & 100.00 & 100.00 & 100.00 & 96.33 & 99.88 & 817 & 817 & 38 & 6 \\
ICU after 24\,h & 808 & 100.00 & 99.88 & 100.00 & 96.29 & 99.75 & 808 & 808 & 55 & 8 \\
Disposition & 1,675 & 100.00 & 99.94 & 99.88 & 89.01 & 99.94 & 1,675 & 1,675 & 1,675 & 1,675 \\
ESI & 1,683 & 100.00 & 99.94 & 99.94 & 90.20 & 100.00 & 1,683 & 1,683 & 1,666 & 1,681 \\
\midrule
Atelectasis & 272 & 100.00 & 100.00 & 100.00 & 98.90 & 100.00 & 272 & 272 & 217 & 213 \\
Cardiomegaly & 265 & 100.00 & 100.00 & 99.25 & 96.60 & 100.00 & 265 & 265 & 199 & 192 \\
Consolidation & 234 & 100.00 & 100.00 & 100.00 & 99.15 & 100.00 & 234 & 234 & 180 & 175 \\
Edema & 278 & 100.00 & 100.00 & 99.64 & 97.48 & 100.00 & 278 & 278 & 217 & 213 \\
Lung opacity & 270 & 100.00 & 100.00 & 100.00 & 99.63 & 100.00 & 270 & 270 & 215 & 212 \\
Pleural effusion & 251 & 100.00 & 100.00 & 100.00 & 99.60 & 100.00 & 251 & 251 & 191 & 189 \\
Pneumothorax & 52 & 100.00 & 100.00 & 100.00 & 100.00 & 100.00 & 52 & 52 & 40 & 34 \\
Support devices & 275 & 100.00 & 100.00 & 100.00 & 98.91 & 100.00 & 275 & 275 & 195 & 191 \\
\bottomrule
\end{tabular*}\endgroup
\end{table}

\paragraph{Valid-output coverage audit.}
Table~\ref{tab:s4} audits pre-intersection valid-output coverage for both the five core native-image models and the two local medical VLMs.
JEV-1.14 and Lingshu-32B achieve 100.0\% valid output coverage across all 14 clinical and radiographic tasks; GPT, Gemini, and GLM exceed 99.7\% overall, whereas DeepSeek-V4.1-Flash exhibits occasional schema omissions (89.0\%--99.6\%).
For HuatuoGPT-Vision-34B, long inpatient structured summaries exceed its 4,096-token context window on most inpatient risk records (leaving 38/817 mortality and 55/808 ICU records under text, and 6/817 and 8/808 under image), which is why HuatuoGPT-Vision-34B is omitted from the inpatient risk columns of Table~\ref{tab:main1} and narrows the seven-model finding support in Table~\ref{tab:main2} to $n=173\text{--}211$ ($n=34$ on pneumothorax).

\paragraph{Benchmark release and reproducibility plan.}
In compliance with PhysioNet credentialed data-use agreements, raw MIMIC clinical records, radiology notes, and chest radiographs are not redistributed. Our public repository (\url{https://github.com/byhwhite/MedDM-Bench}) provides all reproducible components required to rebuild and audit MedDM-Bench from official PhysioNet tables: (i) cohort-linking, observation-window filtering, and deterministic stratified sampling scripts; (ii) anonymized record indices, patient-grouped five-fold split assignments, and deterministic bootstrap seeds; (iii) verbatim prompt templates, provider-neutral JSON Schemas, and structured workflow runners; and (iv) evaluation scripts, supervised tabular/vision baseline code, and aggregate audit tables.

\section{Expanded Benchmark Results, Interfaces, and Task-Specific Baselines}
\label{sec:supp_baselines}

\paragraph{Five-model native-image support.}
To verify that the radiographic finding patterns in Table~\ref{tab:main2} are not artifacts of HuatuoGPT-Vision-34B's context-length exclusions, Table~\ref{tab:s5} reports performance on the larger five-model core native-image common support across all 14 tasks ($n=232\text{--}272$ on findings, $n=52$ on pneumothorax, and $n=775\text{--}1{,}992$ on risks).
Consistent with the overall pattern in Table~\ref{tab:main2}, JEV-1.14 ties or leads GPT-6.1-sol in AUROC point estimates on 5/8 radiographic findings and remains within 0.004--0.005 AUROC on the remaining three, while GPT-6.1-sol leads multimodal clinical-risk AUROC across all four risks.

\begin{table}[htbp]
\centering
\caption{\textbf{Core five-model native-image performance across all 14 tasks} on the larger five-model common valid supports ($n$). Binary tasks report AUROC ($\uparrow$) / raw Brier score ($\downarrow$); disposition reports accuracy (\%$\uparrow$); ESI reports expected clinical grade MAE ($\downarrow$). Bold marks the best model per row.}
\label{tab:s5}
\begingroup\footnotesize\setlength{\tabcolsep}{3.5pt}\renewcommand{\arraystretch}{1.08}
\begin{tabular*}{\linewidth}{@{\extracolsep{\fill}}lrrrrrr@{}}
\toprule
Task & $n$ & JEV-1.14 & GPT-6.1-sol & Gemini-3.5-Flash & DeepSeek-V4.1-Flash & GLM-5.3-FlashX \\
\midrule
Atelectasis & 269 & \textbf{0.910} / \textbf{0.140} & 0.888 / 0.156 & 0.845 / 0.165 & 0.783 / 0.214 & 0.868 / 0.148 \\
Cardiomegaly & 254 & 0.928 / 0.118 & \textbf{0.932} / \textbf{0.113} & 0.841 / 0.193 & 0.797 / 0.188 & 0.900 / 0.133 \\
Consolidation & 232 & \textbf{0.946} / \textbf{0.105} & 0.942 / 0.189 & 0.904 / 0.150 & 0.836 / 0.190 & 0.898 / 0.161 \\
Edema & 270 & \textbf{0.982} / \textbf{0.137} & \textbf{0.982} / 0.235 & 0.958 / 0.164 & 0.915 / 0.143 & 0.951 / 0.244 \\
Lung opacity & 269 & \textbf{0.862} / 0.170 & 0.858 / \textbf{0.168} & 0.810 / 0.207 & 0.733 / 0.241 & 0.761 / 0.238 \\
Pleural effusion & 250 & 0.944 / \textbf{0.114} & \textbf{0.949} / 0.121 & 0.850 / 0.200 & 0.831 / 0.183 & 0.894 / 0.180 \\
Pneumothorax & 52 & \textbf{0.910} / 0.279 & 0.888 / \textbf{0.265} & 0.848 / 0.295 & 0.626 / 0.385 & 0.779 / 0.293 \\
Support devices & 272 & 0.922 / 0.135 & \textbf{0.926} / \textbf{0.092} & 0.800 / 0.239 & 0.848 / 0.165 & 0.897 / 0.152 \\
\midrule
ED criticality & 1,992 & 0.817 / 0.292 & \textbf{0.833} / 0.328 & 0.821 / \textbf{0.260} & 0.796 / 0.271 & 0.792 / 0.272 \\
72\,h ED return & 1,041 & 0.584 / \textbf{0.338} & \textbf{0.601} / 0.422 & 0.590 / 0.436 & 0.566 / 0.387 & 0.582 / 0.385 \\
Inpatient mortality & 786 & 0.888 / \textbf{0.176} & \textbf{0.922} / 0.280 & 0.898 / 0.242 & 0.883 / 0.280 & 0.885 / 0.246 \\
ICU after 24\,h & 775 & 0.721 / \textbf{0.262} & \textbf{0.769} / 0.371 & 0.733 / 0.307 & 0.656 / 0.339 & 0.700 / 0.298 \\
\midrule
Disposition (\% Acc.) & 1,488 & 33.00 & \textbf{37.57} & 34.48 & 31.99 & 33.40 \\
ESI (MAE) & 1,516 & 0.759 & \textbf{0.679} & 0.708 & 0.792 & 0.781 \\
\bottomrule
\end{tabular*}\endgroup
\end{table}

\paragraph{Three-interface finding comparison.}
Table~\ref{tab:s6} compares clinical text alone, native radiographs, and matched radiology reports for JEV-1.14 and GPT across the eight finding tasks.
Because finding reference labels are derived from the matched radiology report via CheXpert/NegBio agreement, the + Real report regime serves strictly as a label-recovery ceiling (0.931--1.000 AUROC) rather than an independent visual benchmark.

\begin{table}[htbp]
\centering
\caption{\textbf{Finding AUROC across clinical-text, native-image, and real-report interfaces.} Each interface uses its own common valid support ($n$). Because finding labels derive from the matched report, + Real report represents a label-recovery upper bound.}
\label{tab:s6}
\begingroup\footnotesize\setlength{\tabcolsep}{3pt}\renewcommand{\arraystretch}{1.08}
\begin{tabular*}{\linewidth}{@{\extracolsep{\fill}}lrrrrrrrr@{}}
\toprule
Model / interface & Atel. & Card. & Cons. & Edema & Opac. & Effus. & PTX & Devices \\
\midrule
Common $n$: Clinical text & 272 & 264 & 234 & 278 & 269 & 249 & 52 & 274 \\
Common $n$: + Native image & 210 & 185 & 173 & 205 & 211 & 189 & 34 & 188 \\
Common $n$: + Real report & 272 & 265 & 231 & 275 & 270 & 251 & 50 & 274 \\
\midrule
JEV-1.14 (Clinical text) & 0.766 & 0.747 & 0.805 & 0.808 & 0.683 & 0.795 & 0.521 & 0.811 \\
JEV-1.14 (+ Native image) & 0.907 & 0.936 & 0.927 & 0.982 & 0.895 & 0.947 & 0.852 & 0.898 \\
JEV-1.14 (+ Real report) & 0.942 & 0.979 & 0.999 & 0.999 & 0.979 & 0.999 & 0.998 & 0.943 \\
\midrule
GPT-6.1-sol (Clinical text) & 0.771 & 0.781 & 0.848 & 0.837 & 0.719 & 0.833 & 0.781 & 0.833 \\
GPT-6.1-sol (+ Native image) & 0.880 & 0.933 & 0.921 & 0.981 & 0.888 & 0.950 & 0.797 & 0.907 \\
GPT-6.1-sol (+ Real report) & 0.947 & 0.962 & 1.000 & 0.995 & 0.976 & 0.996 & 0.993 & 0.931 \\
\bottomrule
\end{tabular*}\endgroup
\end{table}

\paragraph{Supervised tabular and clinical-score baselines.}
To anchor frozen foundation models against task-supervised tabular predictors and standard bedside triage rules, we evaluate five-fold patient-grouped Logistic Regression ($C=1.0$) and CatBoost~\citep{prokhorenkova2018catboost} (500 iterations, depth 5, learning rate 0.03; fixed hyperparameters with no held-out tuning) on the four clinical risk tasks, fitting all numeric imputation, scaling, categorical/multi-hot encoding, and chief-complaint TF--IDF vocabularies strictly within each training fold.
On ED criticality, we additionally evaluate the clinical Cardiac Arrest Risk Triage (CART) score on all 2,053 matched records with complete vital-sign inputs (Table~\ref{tab:s7}), comparing raw CART scores against training-fold logistic calibration (CART-OOF).
Both JEV-1.14 (0.761 AUROC) and GPT-6.1-sol (0.799 AUROC) substantially outperform CART (0.680 AUROC) on ED criticality, while CatBoost (0.804 AUROC, 0.180 Brier) provides a strong supervised reference.

\begin{table}[htbp]
\centering
\caption{\textbf{Clinical triage score (CART) vs.\ supervised tabular and frozen foundation models on ED criticality} ($n=2{,}053$ common valid records with complete CART inputs). CART-raw outputs an integer triage score (no Brier); CART-OOF fits training-fold logistic calibration. Intervals are 95\% patient-cluster bootstrap CIs.}
\label{tab:s7}
\begingroup\footnotesize\setlength{\tabcolsep}{3pt}\renewcommand{\arraystretch}{1.08}
\begin{tabular*}{\linewidth}{@{\extracolsep{\fill}}lrr@{}}
\toprule
Method & AUROC [95\% CI] & Brier \\
\midrule
CART-raw & 0.680 [0.657, 0.702] & --- \\
CART-OOF & 0.676 [0.653, 0.699] & 0.223 \\
Logistic regression (OOF) & 0.789 [0.769, 0.808] & 0.188 \\
CatBoost (OOF) & 0.804 [0.784, 0.822] & 0.180 \\
JEV-1.14 (frozen text) & 0.761 [0.740, 0.781] & 0.314 \\
GPT-6.1-sol (frozen text) & 0.799 [0.779, 0.817] & 0.380 \\
\bottomrule
\end{tabular*}\endgroup
\end{table}

\paragraph{Image-only vision encoder baselines (DenseNet121 and BiomedCLIP).}
Beyond the frozen CheXpert-only DenseNet121~\citep{huang2017densenet,cohen2022torchxrayvision} (8-bit grayscale, center-cropped and resized to $224\times 224$, raw sigmoid outputs without TorchXRayVision operating-threshold remapping), we also benchmark a modern medical vision--language encoder: BiomedCLIP (PubMedBERT-256 ViT-B/16), extracting 512-dimensional image embeddings across all 1,699 unique radiographs (1,897 finding records, 1,645 patients) and fitting five-fold patient-grouped $L_2$-regularized logistic linear probes (selecting regularization strength via nested training-fold Brier score with training-fold feature standardization).
We also audited RAD-DINO's published pretraining image manifest against our 1,699 benchmark radiographs and found 1,658 overlapping images (leaving only 46 patient-disjoint records and 2 pneumothorax cases), motivating BiomedCLIP as our primary modern medical encoder baseline.
Table~\ref{tab:s8} compares DenseNet121, BiomedCLIP linear probes, and the four frozen image-only VLM readers on the full finding cohorts ($n=234\text{--}278$, PTX $n=52$).
BiomedCLIP covers support devices (0.870 AUROC / 0.143 Brier) and achieves significantly lower Brier error than fixed-head DenseNet121 on consolidation, edema, and pneumothorax (paired 95\% CIs $<0$), while GPT-reader remains the strongest image-only discriminator on 7/8 findings (0.859--0.979 AUROC, including 0.933 AUROC / 0.090 Brier on support devices).

\begin{table}[htbp]
\centering
\caption{\textbf{Image-only vision encoder baselines vs.\ frozen VLM readers across all eight radiographic findings} on the full formal finding cohorts ($n=272, 265, 234, 278, 270, 251, 52, 275$). Cells report AUROC ($\uparrow$) / Brier ($\downarrow$). DenseNet121 uses frozen CheXpert weights (no support-devices head); BiomedCLIP uses patient-grouped five-fold $L_2$-regularized linear probes on frozen 512-d image embeddings; VLM readers use zero-shot image-only structured reading.}
\label{tab:s8}
\begingroup\fontsize{7.0}{8.6}\selectfont\setlength{\tabcolsep}{1.0pt}\renewcommand{\arraystretch}{1.08}
\begin{tabular*}{\linewidth}{@{\extracolsep{\fill}}lrrrrrrrr@{}}
\toprule
Model (Image only) & Atel. & Card. & Cons. & Edema & Opac. & Effus. & PTX & Devices \\
\midrule
DenseNet121 (CheXpert) & 0.881/0.141 & 0.902/\textbf{0.131} & 0.902/0.212 & 0.955/0.105 & 0.785/0.192 & 0.904/\textbf{0.124} & 0.749/0.465 & --- \\
BiomedCLIP (5-fold probe) & 0.844/0.161 & 0.889/0.140 & 0.865/\textbf{0.153} & 0.964/\textbf{0.076} & 0.801/0.180 & 0.891/0.136 & \textbf{0.825}/\textbf{0.172} & 0.870/0.143 \\
\midrule
GPT-reader (frozen) & \textbf{0.898}/\textbf{0.130} & \textbf{0.927}/0.137 & \textbf{0.941}/0.193 & \textbf{0.979}/0.257 & \textbf{0.859}/\textbf{0.164} & \textbf{0.948}/0.162 & 0.772/0.291 & \textbf{0.933}/\textbf{0.090} \\
Gemini-reader (frozen) & 0.859/0.192 & 0.877/0.150 & 0.895/0.198 & 0.960/0.192 & 0.801/0.210 & 0.899/0.159 & 0.799/0.354 & 0.838/0.221 \\
DeepSeek-reader (frozen) & 0.809/0.243 & 0.796/0.212 & 0.826/0.226 & 0.920/0.191 & 0.739/0.237 & 0.811/0.218 & 0.680/0.465 & 0.849/0.151 \\
GLM-reader (frozen) & 0.893/0.154 & 0.882/0.180 & 0.894/0.179 & 0.960/0.262 & 0.805/0.184 & 0.888/0.230 & 0.706/0.364 & 0.856/0.173 \\
\bottomrule
\end{tabular*}\endgroup
\end{table}

\section{Controlled Single-Pass vs.\ Structured JSON Comparison}
\label{sec:supp_b1}

\paragraph{Experimental design.}
In the main benchmark, single-pass decision models and generative VLMs differ in both model weights and inference interfaces.
To isolate the effect of the output scoring interface independently of model weights, hardware, and API transport, we conduct a fully matched paired comparison across all 6,663 multimodal binary records (8 radiographic findings + 4 clinical risks) using two open-weight VLMs: Qwen2.5-VL-7B-Instruct and Lingshu-32B.
For each model, both interfaces run on the exact same NVIDIA H20 GPU with identical weights, radiographs, clinical text, and preprocessing.
The Single-pass arm extracts raw Yes/No logits at the first generation step (1.0 generation step) and applies binary softmax to obtain $p_i\in(0,1)$, whereas the Full JSON arm follows our standard structured JSON generation and parsing protocol ($\approx 13.2\text{--}13.4$ generated tokens including EOS).
Execution order per record is randomized via a deterministic record hash, and wall-clock timing includes input processing and GPU synchronization after discarding one warm-up pass.

\begin{table}[htbp]
\centering
\caption{\textbf{Controlled latency and token statistics under matched weights and H20 hardware} across all 6,663 multimodal binary records. Single-pass scoring eliminates multi-token decoding overhead while holding prefill length ($\approx 2{,}781\text{--}2{,}837$ input tokens, including image tokens) fixed.}
\label{tab:s9}
\begingroup\footnotesize\setlength{\tabcolsep}{2.2pt}\renewcommand{\arraystretch}{1.10}
\begin{tabular*}{\linewidth}{@{\extracolsep{\fill}}llrrrrrr@{}}
\toprule
Model & Interface & \shortstack{Valid /\\Attempted} & \shortstack{Median\\(s)} & \shortstack{IQR\\(P25--P75, s)} & \shortstack{P95\\(s)} & \shortstack{Mean\\input tok.} & \shortstack{Mean\\gen.\ steps} \\
\midrule
Qwen2.5-VL-7B-Instruct & Single-pass & 6,663 / 6,663 & \textbf{0.971} & 0.960--1.309 & \textbf{1.463} & 2,781.3 & 1.0 \\
Qwen2.5-VL-7B-Instruct & Full JSON & 6,663 / 6,663 & 1.196 & 1.183--1.580 & 1.760 & 2,837.3 & 13.2 \\
\midrule
Lingshu-32B & Single-pass & 6,663 / 6,663 & \textbf{1.712} & 1.693--3.127 & \textbf{3.751} & 2,781.3 & 1.0 \\
Lingshu-32B & Full JSON & 6,663 / 6,663 & 2.479 & 2.427--4.012 & 4.714 & 2,837.3 & 13.4 \\
\bottomrule
\end{tabular*}\endgroup
\end{table}

\paragraph{Controlled latency and probability quality.}
Table~\ref{tab:s9} reports controlled timing across all 6,663 cases (100.0\% valid coverage in all four runs).
Because multimodal inputs average $\approx 2{,}800$ tokens (dominated by image prefill), switching from compact 13-token JSON generation to 1-step logit scoring lowers median per-query latency by 18.8\% on Qwen2.5-VL-7B-Instruct ($1.196\,\text{s} \to 0.971\,\text{s}$) and by 30.9\% on Lingshu-32B ($2.479\,\text{s} \to 1.712\,\text{s}$).
More strikingly, Table~\ref{tab:s10} shows that single-pass logit extraction substantially improves probabilistic discrimination over verbalized JSON probabilities under identical weights: via 2,000 patient-clustered bootstrap resamples (pointwise 95\% CIs), Lingshu-32B improves AUROC significantly on 11/12 tasks (0/12 worse) and lowers raw Brier error significantly on 9/12 tasks (0/12 worse)---lifting edema AUROC from 0.916 to 0.982 and ED criticality from 0.678 to 0.786---while Qwen2.5-VL-7B-Instruct improves AUROC significantly on 8/12 tasks (0/12 worse; Brier lower on 3/12 and higher on 5/12).
These controlled results demonstrate that single-pass probability scoring delivers genuine discrimination and efficiency gains beyond model identity, while illustrating that larger multi-second latency gaps observed under remote APIs additionally reflect reasoning-token generation lengths and serving infrastructure.
One plausible contributor is that reading first-step Yes/No logits directly bypasses discrete numeric-token generation and JSON formatting constraints that can introduce probability quantization noise; together, these matched comparisons establish a consistent interface effect across both evaluated open-weight VLMs.

\begin{table}[htbp]
\centering
\caption{\textbf{Task-by-task discrimination and probability error under Full JSON vs.\ Single-Pass logit scoring} ($n=6{,}663$ total matched multimodal binary records, identical H20 hardware and weights). All 12 tasks use multimodal (clinical text + radiograph) inputs on the full formal supports ($n=6{,}663$), differing in input modality and cohort intersection from the text-only clinical risks in Table~\ref{tab:main1} and the seven-model finding support in Table~\ref{tab:main2}. Bold indicates the better interface per model and metric. Via 2,000 patient-clustered bootstrap resamples (95\% CIs), single-pass scoring significantly improves AUROC on 8/12 tasks (0 worse) for Qwen2.5-VL-7B-Instruct and 11/12 tasks (0 worse) for Lingshu-32B, and significantly lowers Brier on 9/12 tasks (0 worse) for Lingshu-32B.}
\label{tab:s10}
\begingroup\fontsize{7.5}{9.0}\selectfont\setlength{\tabcolsep}{3pt}\renewcommand{\arraystretch}{1.08}
\begin{tabular*}{\linewidth}{@{\extracolsep{\fill}}lr rrrr rrrr@{}}
\toprule
& & \multicolumn{4}{c}{Qwen2.5-VL-7B-Instruct} & \multicolumn{4}{c}{Lingshu-32B} \\
\cmidrule(lr){3-6}\cmidrule(l){7-10}
& & \multicolumn{2}{c}{AUROC $\uparrow$} & \multicolumn{2}{c}{Brier $\downarrow$} & \multicolumn{2}{c}{AUROC $\uparrow$} & \multicolumn{2}{c}{Brier $\downarrow$} \\
\cmidrule(lr){3-4}\cmidrule(lr){5-6}\cmidrule(lr){7-8}\cmidrule(l){9-10}
Task & $n$ & JSON & Single-pass & JSON & Single-pass & JSON & Single-pass & JSON & Single-pass \\
\midrule
Atelectasis & 272 & 0.534 & \textbf{0.732} & 0.379 & \textbf{0.376} & 0.825 & \textbf{0.886} & 0.163 & \textbf{0.133} \\
Cardiomegaly & 265 & \textbf{0.621} & 0.616 & 0.311 & \textbf{0.310} & 0.815 & \textbf{0.911} & 0.189 & \textbf{0.118} \\
Consolidation & 234 & 0.692 & \textbf{0.784} & \textbf{0.251} & 0.313 & 0.869 & \textbf{0.940} & 0.128 & \textbf{0.100} \\
Edema & 278 & 0.567 & \textbf{0.810} & 0.359 & \textbf{0.345} & 0.916 & \textbf{0.982} & 0.073 & \textbf{0.063} \\
Lung opacity & 270 & 0.506 & \textbf{0.704} & 0.411 & \textbf{0.255} & 0.755 & \textbf{0.819} & 0.252 & \textbf{0.174} \\
Pleural effusion & 251 & 0.596 & \textbf{0.744} & \textbf{0.329} & 0.368 & 0.829 & \textbf{0.925} & 0.144 & \textbf{0.107} \\
Pneumothorax & 52 & 0.413 & \textbf{0.554} & 0.505 & \textbf{0.396} & 0.822 & \textbf{0.902} & 0.153 & \textbf{0.136} \\
Support devices & 275 & 0.794 & \textbf{0.865} & 0.168 & \textbf{0.149} & 0.900 & \textbf{0.935} & 0.090 & \textbf{0.086} \\
\midrule
ED criticality & 2,088 & 0.500 & \textbf{0.680} & \textbf{0.408} & 0.462 & 0.678 & \textbf{0.786} & 0.274 & \textbf{0.197} \\
72\,h ED return & 1,053 & \textbf{0.500} & 0.488 & \textbf{0.410} & 0.467 & 0.536 & \textbf{0.598} & 0.382 & \textbf{0.286} \\
Inpatient mortality & 817 & 0.636 & \textbf{0.771} & \textbf{0.431} & 0.436 & 0.788 & \textbf{0.813} & 0.231 & \textbf{0.186} \\
ICU after 24\,h & 808 & 0.549 & \textbf{0.576} & 0.460 & \textbf{0.400} & 0.615 & \textbf{0.670} & 0.312 & \textbf{0.234} \\
\bottomrule
\end{tabular*}\endgroup
\end{table}

\FloatBarrier
\section{Calibration, Reliability Diagrams, Operating Thresholds, and Prevalence Sensitivity}
\label{sec:supp_calibration}

\paragraph{Patient-grouped out-of-fold recalibration.}
For both the four clinical risk tasks ($n=4{,}733$ across 4,220 unique patients) and the eight radiographic finding tasks ($n=1{,}868$ five-model support across 1,645 patients), patients are deterministically partitioned into five patient-grouped folds without access to labels, keeping each patient in the same fold across all tasks.
Within each task and model, out-of-fold Platt scaling~\citep{platt1999probabilistic} fits a logistic mapping $\tilde p_i = \sigma(a_k \operatorname{logit}(p_i) + b_k)$ on the four training folds, evaluated alongside monotonic isotonic regression~\citep{zadrozny2002isotonic}.

\begin{figure}[htbp]
\centering
\includegraphics[width=0.95\linewidth]{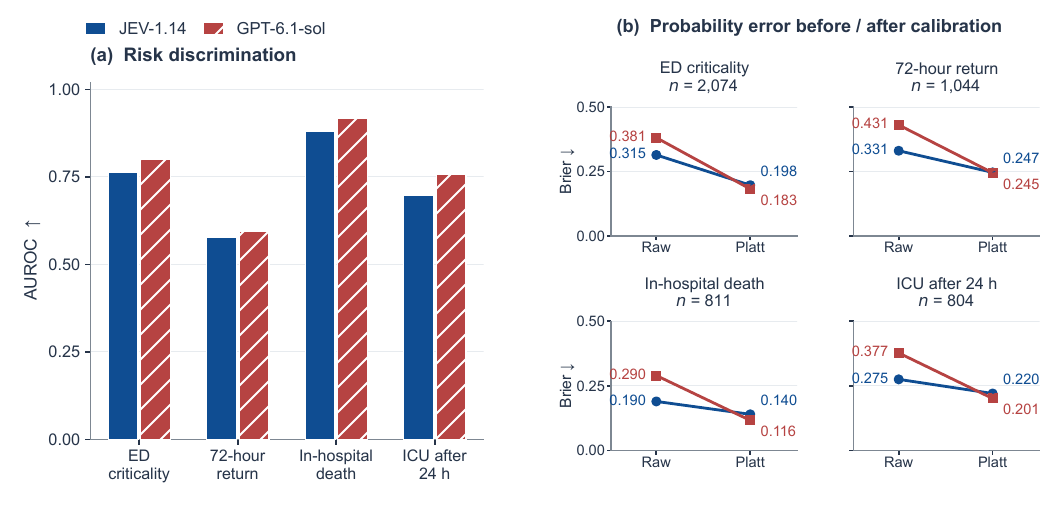}
\caption{\textbf{Clinical-text risk discrimination and probability error before and after patient-grouped Platt scaling} across the matched Table~\ref{tab:main1} cohorts ($n=2{,}074, 1{,}044, 811, 804$). (a) AUROC across models. (b) Raw versus out-of-fold Platt Brier scores on the same records; calibration fits use only other patients and reverse the JEV-1.14 vs.\ GPT-6.1-sol Brier ordering across all four risks.}
\label{fig:s1}
\end{figure}

\begin{table}[htbp]
\centering
\caption{\textbf{Paired GPT-6.1-sol minus JEV-1.14 Brier contrasts} under raw, patient-grouped Platt, and isotonic recalibration on the Table~\ref{tab:main1} clinical-text supports. Positive differences favor JEV-1.14; negative differences favor GPT-6.1-sol. Intervals are 95\% patient-cluster bootstrap CIs.}
\label{tab:s11}
\begingroup\footnotesize\setlength{\tabcolsep}{3pt}\renewcommand{\arraystretch}{1.07}
\begin{tabular*}{\linewidth}{@{\extracolsep{\fill}}llrrrrr@{}}
\toprule
Task & Method & $n$ & JEV & GPT & GPT$-$JEV & 95\% CI \\
\midrule
ED crit. & raw & 2,074 & 0.315 & 0.381 & $+0.067$ & $[+0.062, +0.072]$ \\
ED crit. & Platt & 2,074 & 0.198 & 0.183 & $-0.015$ & $[-0.019, -0.011]$ \\
ED crit. & Isotonic & 2,074 & 0.200 & 0.184 & $-0.016$ & $[-0.021, -0.012]$ \\
\midrule
72\,h ret. & raw & 1,044 & 0.331 & 0.431 & $+0.100$ & $[+0.090, +0.109]$ \\
72\,h ret. & Platt & 1,044 & 0.247 & 0.245 & $-0.002$ & $[-0.005, +0.002]$ \\
72\,h ret. & Isotonic & 1,044 & 0.247 & 0.244 & $-0.003$ & $[-0.008, +0.002]$ \\
\midrule
Mortality & raw & 811 & 0.190 & 0.290 & $+0.100$ & $[+0.086, +0.116]$ \\
Mortality & Platt & 811 & 0.140 & 0.116 & $-0.024$ & $[-0.031, -0.016]$ \\
Mortality & Isotonic & 811 & 0.140 & 0.120 & $-0.020$ & $[-0.028, -0.012]$ \\
\midrule
ICU $>$24\,h & raw & 804 & 0.275 & 0.377 & $+0.102$ & $[+0.089, +0.116]$ \\
ICU $>$24\,h & Platt & 804 & 0.220 & 0.201 & $-0.019$ & $[-0.028, -0.010]$ \\
ICU $>$24\,h & Isotonic & 804 & 0.221 & 0.201 & $-0.020$ & $[-0.030, -0.010]$ \\
\bottomrule
\end{tabular*}\endgroup
\end{table}

\paragraph{Reliability diagrams and calibration slope/intercept.}
Figure~\ref{fig:s1} and Table~\ref{tab:s11} confirm that both Platt scaling and isotonic regression produce virtually identical Brier reversals in favor of GPT-6.1-sol across all four risks (paired 95\% CIs excluding zero on 3/4 tasks).
Figures~\ref{fig:s2} and~\ref{fig:s3} display 10-bin reliability diagrams before and after out-of-fold Platt calibration for clinical risks (7 models $\times$ 4 tasks = 28 pairs) and radiographic findings (5 models $\times$ 8 tasks = 40 pairs).
Across all 28 clinical risk model--task pairs, out-of-fold Platt scaling reduces both Brier score (28/28) and 10-bin ECE (28/28), driving the median absolute calibration intercept from $1.797 \to 0.002$ and the median calibration-slope deviation $|\text{slope}-1|$ from $0.349 \to 0.009$.
Across the 40 radiographic finding pairs, Platt scaling lowers Brier on 38/40 pairs and ECE on 40/40 pairs, reducing median $|\text{intercept}|$ from $0.755 \to 0.008$ and median $|\text{slope}-1|$ from $0.556 \to 0.036$.

\newcommand{\reliabilitypair}[3]{%
    \includegraphics[page=#2,width=0.95\linewidth]{#1}\par\smallskip
    \includegraphics[page=#3,width=0.95\linewidth]{#1}%
}

\begin{figure}[p]
\centering
\reliabilitypair{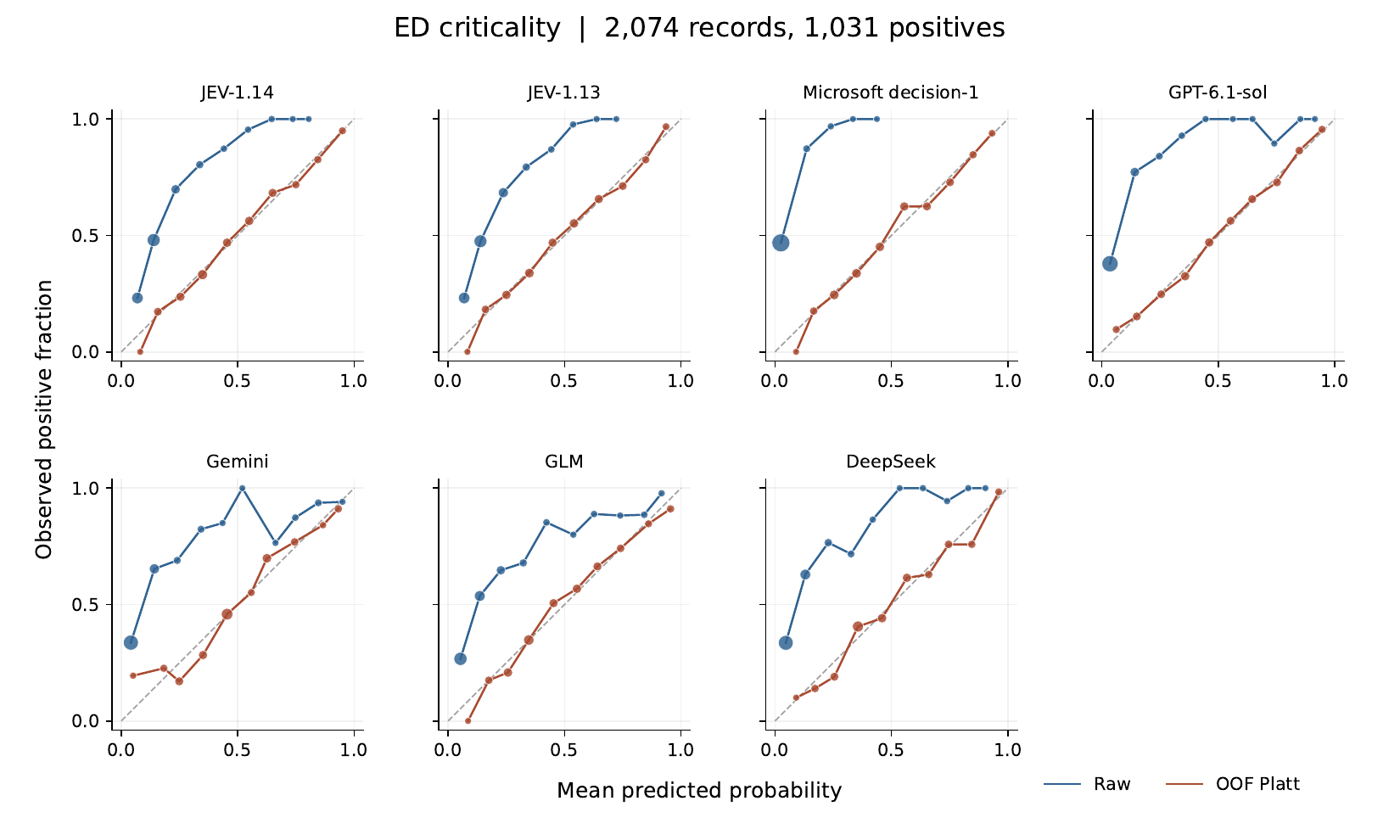}{1}{2}
\caption{\textbf{Ten-bin reliability diagrams for the four clinical risk tasks} across seven core models ($n=4{,}733$ matched text records), comparing raw probabilities against patient-grouped out-of-fold Platt probabilities. Marker area reflects bin sample count.}
\label{fig:s2}
\end{figure}

\begin{figure}[p]
\ContinuedFloat
\centering
\reliabilitypair{figures/A1_reliability_risk.pdf}{3}{4}
\caption[]{\textbf{Clinical risk reliability diagrams (continued).}}
\end{figure}

\begin{figure}[p]
\centering
\reliabilitypair{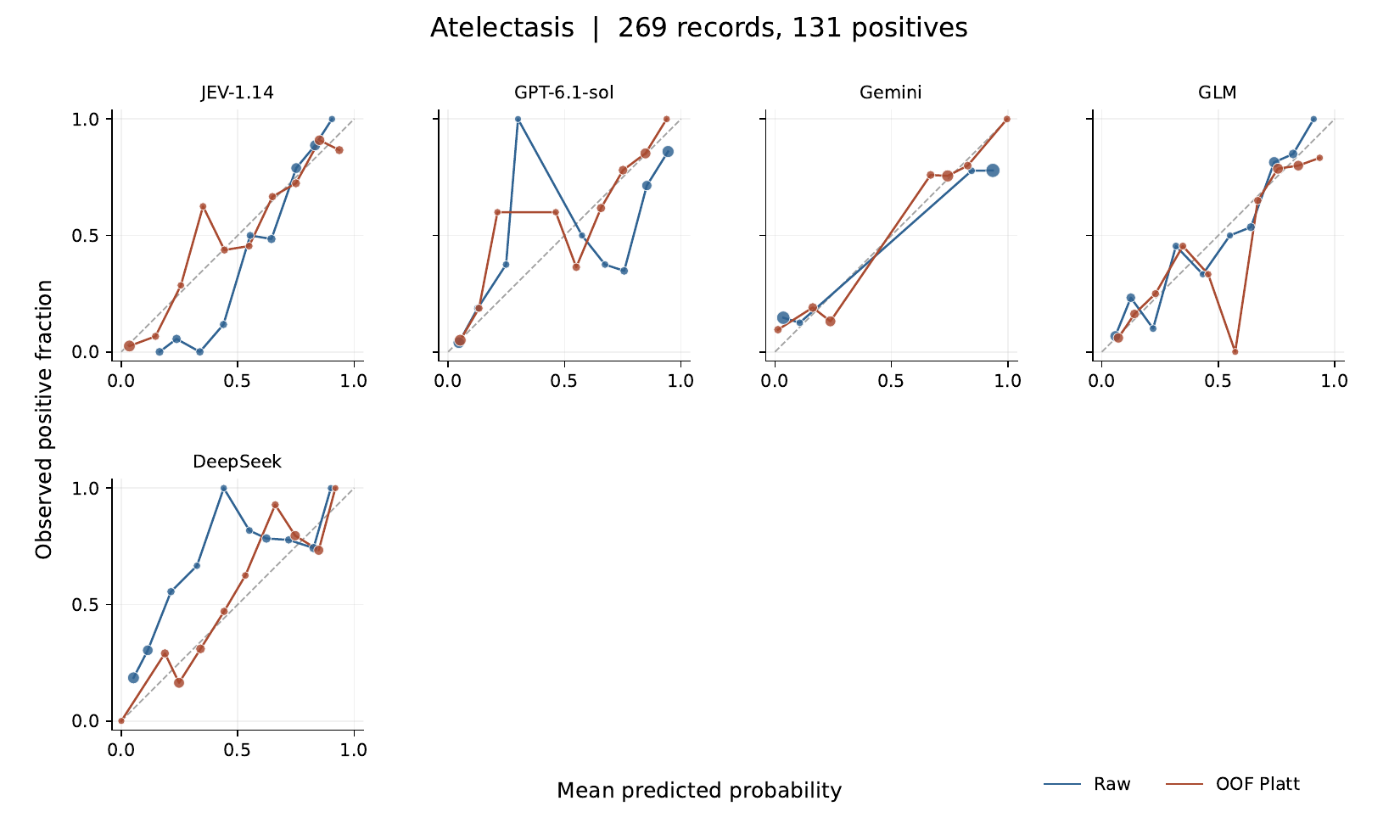}{1}{2}
\caption{\textbf{Ten-bin reliability diagrams for the eight radiographic finding tasks} across five core native-image models ($n=1{,}868$ matched records), comparing raw probabilities against patient-grouped out-of-fold Platt probabilities.}
\label{fig:s3}
\end{figure}

\begin{figure}[p]
\ContinuedFloat
\centering
\reliabilitypair{figures/A1_reliability_cxr.pdf}{3}{4}
\caption[]{\textbf{Radiographic finding reliability diagrams (continued).}}
\end{figure}

\begin{figure}[p]
\ContinuedFloat
\centering
\reliabilitypair{figures/A1_reliability_cxr.pdf}{5}{6}
\caption[]{\textbf{Radiographic finding reliability diagrams (continued).}}
\end{figure}

\begin{figure}[p]
\ContinuedFloat
\centering
\reliabilitypair{figures/A1_reliability_cxr.pdf}{7}{8}
\caption[]{\textbf{Radiographic finding reliability diagrams (continued).}}
\end{figure}

\begin{figure}[htbp]
\centering
\includegraphics[width=0.90\linewidth]{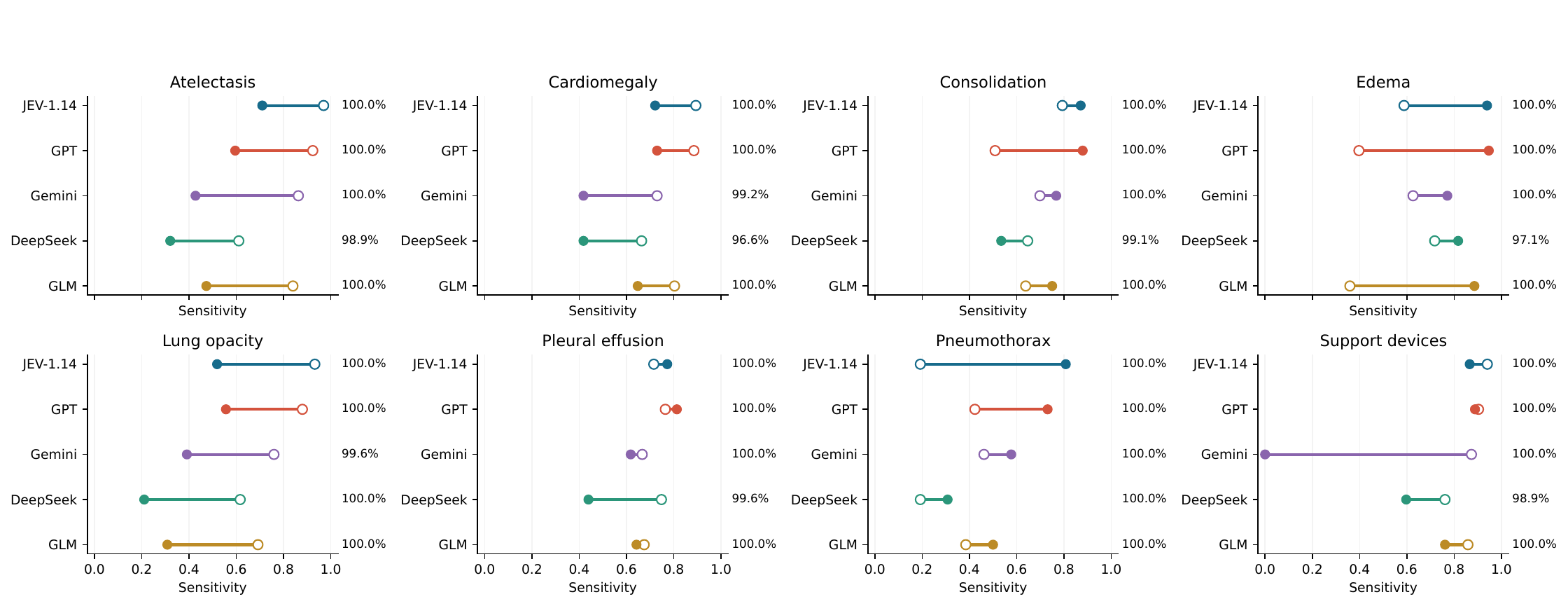}
\caption{\textbf{Raw 0.5 vs.\ training-fold 90\%-specificity (OOF90) sensitivity across five native-image models and eight findings} ($n=1{,}868$). Open circles show raw $p\ge 0.5$ sensitivity; filled circles show held-out sensitivity under fold-fitted $\tau_k$. Right column reports pre-intersection valid-field completeness on all selected task records.}
\label{fig:s4}
\end{figure}

\paragraph{Operating-point threshold recovery on radiographic findings.}
Default 0.5 thresholds can incur substantial false negatives when raw probabilities are conservative.
Following Eq.~\eqref{eq:calib}, we select fold-fitted thresholds $\tau_k$ targeting $\ge 90\%$ training-fold specificity (OOF90) alongside OOF Platt at 0.5.
Figure~\ref{fig:s4} and Table~\ref{tab:s12} summarize sensitivity, specificity, and false-negative recovery across all eight findings for JEV-1.14 and GPT-6.1-sol.
On edema ($n=270$, 131 positives), raw 0.5 cutoffs yield only 58.8\% sensitivity for JEV-1.14 (54 false negatives) and 39.7\% for GPT-6.1-sol (79 false negatives) at 100.0\% specificity; OOF90 lifts unseen-patient sensitivity to 93.9\% (89.9\% specificity) and 94.7\% (92.8\% specificity), while OOF Platt recovers 42/54 and 68/79 false negatives with zero newly introduced false negatives.

\begin{table}[htbp]
\centering
\caption{\textbf{Operating-point sensitivity, specificity, and false-negative (FN) recovery on radiographic findings} ($n=1{,}868$ five-model native-image support). Raw: $p\ge 0.5$; OOF90: fold-fitted $\tau_k$ targeting $\ge 90\%$ training specificity (reporting realized held-out specificity); Platt: out-of-fold Platt probability $\ge 0.5$; Rec./New FN: raw FNs recovered as true positives vs.\ raw true positives converted to FNs by Platt.}
\label{tab:s12}
\begingroup\fontsize{7.5}{9.0}\selectfont\setlength{\tabcolsep}{2.2pt}\renewcommand{\arraystretch}{1.08}
\begin{tabular*}{\linewidth}{@{\extracolsep{\fill}}lr rrrr rrrr@{}}
\toprule
& & \multicolumn{4}{c}{JEV-1.14} & \multicolumn{4}{c}{GPT-6.1-sol} \\
\cmidrule(lr){3-6}\cmidrule(l){7-10}
Finding & Pos. & \shortstack{Raw\\Sens/Spec} & \shortstack{OOF90\\Sens/Spec} & \shortstack{Platt\\Sens/Spec} & \shortstack{Rec./\\New FN} & \shortstack{Raw\\Sens/Spec} & \shortstack{OOF90\\Sens/Spec} & \shortstack{Platt\\Sens/Spec} & \shortstack{Rec./\\New FN} \\
\midrule
Atelectasis & 131 & 96.9 / 68.8 & 71.0 / 90.6 & 87.0 / 79.0 & 0 / 13 & 92.4 / 65.9 & 59.5 / 89.9 & 90.1 / 67.4 & 0 / 3 \\
Cardiomegaly & 122 & 89.3 / 80.3 & 72.1 / 89.4 & 88.5 / 82.6 & 0 / 1 & 88.5 / 82.6 & 73.0 / 89.4 & 88.5 / 82.6 & 0 / 0 \\
Consolidation & 116 & 79.3 / 94.8 & 87.1 / 88.8 & 87.9 / 87.9 & 10 / 0 & 50.9 / 98.3 & 87.9 / 91.4 & 86.2 / 93.1 & 41 / 0 \\
Edema & 131 & 58.8 / 100.0 & 93.9 / 89.9 & 90.8 / 95.0 & 42 / 0 & 39.7 / 100.0 & 94.7 / 92.8 & 91.6 / 94.2 & 68 / 0 \\
Lung opacity & 133 & 93.2 / 61.8 & 51.9 / 89.7 & 78.9 / 80.1 & 0 / 19 & 88.0 / 71.3 & 55.6 / 90.4 & 88.0 / 71.3 & 0 / 0 \\
Pleural effusion & 123 & 71.5 / 92.9 & 77.2 / 89.8 & 83.7 / 89.0 & 15 / 0 & 76.4 / 94.5 & 81.3 / 89.8 & 78.9 / 92.9 & 3 / 0 \\
Pneumothorax & 26 & 19.2 / 100.0 & 80.8 / 88.5 & 69.2 / 96.2 & 13 / 0 & 42.3 / 100.0 & 73.1 / 88.5 & 69.2 / 96.2 & 7 / 0 \\
Support devices & 134 & 94.0 / 74.6 & 86.6 / 89.9 & 88.1 / 88.4 & 0 / 8 & 90.3 / 90.6 & 88.8 / 90.6 & 90.3 / 90.6 & 0 / 0 \\
\bottomrule
\end{tabular*}\endgroup
\end{table}

\paragraph{Prior-odds prevalence sensitivity.}
Because the natural clinical risk prevalences in Table~\ref{tab:s1} span 3.64\%--9.03\%, Table~\ref{tab:s13} provides a label-shift sensitivity analysis evaluating out-of-fold Platt Brier scores across hypothetical target prevalences of 1\%, 5\%, 10\%, 20\%, and 50\% after prior-odds adjustment (mapping training-fold prevalence to target prevalence without fitting to held-out labels).
At 5\% target prevalence---close to the natural prevalences of inpatient mortality (3.64\%), 72\,h return (4.10\%), and ICU after 24\,h (4.72\%)---GPT-6.1-sol retains the lowest calibrated Brier error across all three discriminable clinical risks (0.0339 vs.\ 0.0393 on mortality; 0.0426 vs.\ 0.0430 on ED criticality; 0.0433 vs.\ 0.0463 on ICU after 24\,h), and likewise leads at 10\% target prevalence (near ED criticality's natural 9.03\% rate) before all models converge toward the 0.010 constant-prior ceiling at 1\% prevalence.

\begin{table}[htbp]
\centering
\caption{\textbf{Prior-odds adjusted out-of-fold Platt Brier scores across target prevalence scenarios} (1\%--50\%) on the clinical-text common supports ($n=2{,}074, 1{,}044, 811, 804$). Natural pre-sampling source prevalences from Table~\ref{tab:s1} are 9.03\% (ED criticality), 4.10\% (72\,h return), 3.64\% (mortality), and 4.72\% (ICU $>$24\,h). Bold marks the lowest Brier score per row.}
\label{tab:s13}
\begingroup\footnotesize\setlength{\tabcolsep}{3.5pt}\renewcommand{\arraystretch}{1.08}
\begin{tabular*}{\linewidth}{@{\extracolsep{\fill}}lrrrrrrr@{}}
\toprule
Task / target prevalence & MS & JEV-1.13 & JEV-1.14 & GPT & Gemini & DeepSeek & GLM \\
\midrule
ED criticality / 1\% & 0.0097 & 0.0096 & \textbf{0.0095} & 0.0097 & 0.0097 & \textbf{0.0095} & 0.0098 \\
ED criticality / 5\% & 0.0440 & 0.0436 & 0.0430 & \textbf{0.0426} & 0.0440 & 0.0430 & 0.0444 \\
ED criticality / 10\% & 0.0799 & 0.0792 & 0.0781 & \textbf{0.0756} & 0.0793 & 0.0784 & 0.0799 \\
ED criticality / 20\% & 0.1349 & 0.1338 & 0.1318 & \textbf{0.1248} & 0.1324 & 0.1330 & 0.1331 \\
ED criticality / 50\% & 0.2017 & 0.2001 & 0.1976 & \textbf{0.1828} & 0.1973 & 0.1996 & 0.1971 \\
\midrule
72\,h ED return / 1\% & 0.0099 & 0.0099 & 0.0099 & 0.0099 & 0.0099 & 0.0099 & 0.0099 \\
72\,h ED return / 5\% & 0.0474 & \textbf{0.0473} & 0.0474 & \textbf{0.0473} & 0.0475 & 0.0474 & \textbf{0.0473} \\
72\,h ED return / 10\% & 0.0896 & 0.0894 & 0.0895 & 0.0894 & 0.0901 & 0.0896 & \textbf{0.0893} \\
72\,h ED return / 20\% & 0.1589 & 0.1583 & 0.1584 & 0.1580 & 0.1602 & 0.1589 & \textbf{0.1576} \\
72\,h ED return / 50\% & 0.2478 & 0.2462 & 0.2465 & 0.2449 & 0.2506 & 0.2473 & \textbf{0.2443} \\
\midrule
Inpatient mortality / 1\% & 0.0097 & 0.0092 & 0.0093 & \textbf{0.0083} & 0.0090 & 0.0102 & 0.0090 \\
Inpatient mortality / 5\% & 0.0433 & 0.0384 & 0.0393 & \textbf{0.0339} & 0.0378 & 0.0413 & 0.0387 \\
Inpatient mortality / 10\% & 0.0762 & 0.0662 & 0.0671 & \textbf{0.0569} & 0.0643 & 0.0691 & 0.0667 \\
Inpatient mortality / 20\% & 0.1223 & 0.1042 & 0.1045 & \textbf{0.0875} & 0.0999 & 0.1061 & 0.1044 \\
Inpatient mortality / 50\% & 0.1691 & 0.1396 & 0.1393 & \textbf{0.1158} & 0.1336 & 0.1410 & 0.1418 \\
\midrule
ICU after 24\,h / 1\% & 0.0099 & 0.0099 & 0.0099 & \textbf{0.0095} & 0.0098 & 0.0098 & 0.0098 \\
ICU after 24\,h / 5\% & 0.0468 & 0.0465 & 0.0463 & \textbf{0.0433} & 0.0463 & 0.0463 & 0.0464 \\
ICU after 24\,h / 10\% & 0.0875 & 0.0861 & 0.0857 & \textbf{0.0791} & 0.0859 & 0.0864 & 0.0863 \\
ICU after 24\,h / 20\% & 0.1525 & 0.1475 & 0.1470 & \textbf{0.1343} & 0.1483 & 0.1504 & 0.1498 \\
ICU after 24\,h / 50\% & 0.2317 & 0.2214 & 0.2202 & \textbf{0.2009} & 0.2258 & 0.2312 & 0.2286 \\
\bottomrule
\end{tabular*}\endgroup
\end{table}

\section{Modular Reader--Downstream Analysis}
\label{sec:supp_modular}

\paragraph{Fixed-reader downstream contrasts.}
To separate downstream clinical reasoning from image-reading quality, Table~\ref{tab:s14} holds each frozen VLM reader summary $u_{i,r}$ fixed and compares JEV-1.14 against Microsoft-Decision-1 across all 16 risk--reader pairs ($n=2{,}088, 1{,}053, 817, 808$).
Across all four readers, JEV-1.14 significantly improves inpatient mortality AUROC by $+0.031$ to $+0.037$ (all four 95\% CIs $>0$) and lowers raw Brier error across all 16 risk--reader combinations by $-0.062$ to $-0.129$ (all 16 95\% CIs $<0$).
Table~\ref{tab:s15} reports the complete crossed matrix (4 readers $\times$ 2 primary downstream decision models) across all 12 binary tasks.
Repeating the main-paper within-record variance decomposition (Eq.~\eqref{eq:decomp}) on the $4\times 2$ grid excluding JEV-1.13 preserves all 12 $R-D$ signs, with image readers accounting for 80.9\%--96.3\% of within-record variance on radiographic findings and downstream models accounting for 53.5\%--96.3\% on clinical risks.

\begin{table}[htbp]
\centering
\caption{\textbf{Fixed-reader clinical-risk comparisons between JEV-1.14 and Microsoft-Decision-1 (MS)} across all 16 risk--reader pairs. Differences are JEV-1.14 minus MS with 95\% patient-cluster bootstrap CIs. Negative $\Delta$ Brier and positive $\Delta$ AUROC favor JEV-1.14.}
\label{tab:s14}
\begingroup\fontsize{7.5}{9.0}\selectfont\setlength{\tabcolsep}{2.2pt}\renewcommand{\arraystretch}{1.07}
\begin{tabular*}{\linewidth}{@{\extracolsep{\fill}}llrrrrrrr@{}}
\toprule
Task & Reader & $n$ & JEV AUC & MS AUC & $\Delta$ AUROC [95\% CI] & JEV BS & MS BS & $\Delta$ Brier [95\% CI] \\
\midrule
ED criticality & GPT & 2,088 & 0.811 & 0.806 & $+0.005$ $[-0.006, +0.016]$ & 0.324 & 0.406 & $-0.081$ $[-0.087, -0.076]$ \\
ED criticality & Gemini & 2,088 & 0.820 & 0.817 & $+0.003$ $[-0.007, +0.013]$ & 0.302 & 0.371 & $-0.069$ $[-0.075, -0.063]$ \\
ED criticality & DeepSeek & 2,088 & 0.816 & 0.814 & $+0.002$ $[-0.006, +0.010]$ & 0.290 & 0.362 & $-0.072$ $[-0.078, -0.067]$ \\
ED criticality & GLM & 2,088 & 0.807 & 0.807 & $-0.001$ $[-0.010, +0.009]$ & 0.317 & 0.409 & $-0.092$ $[-0.097, -0.086]$ \\
\midrule
72\,h ED return & GPT & 1,053 & 0.582 & 0.584 & $-0.002$ $[-0.036, +0.029]$ & 0.341 & 0.431 & $-0.090$ $[-0.098, -0.082]$ \\
72\,h ED return & Gemini & 1,053 & 0.586 & 0.585 & $+0.001$ $[-0.032, +0.034]$ & 0.338 & 0.430 & $-0.092$ $[-0.100, -0.083]$ \\
72\,h ED return & DeepSeek & 1,053 & 0.588 & 0.567 & $+0.021$ $[-0.008, +0.049]$ & 0.335 & 0.429 & $-0.094$ $[-0.103, -0.086]$ \\
72\,h ED return & GLM & 1,053 & 0.593 & 0.593 & $-0.000$ $[-0.029, +0.028]$ & 0.337 & 0.424 & $-0.088$ $[-0.096, -0.079]$ \\
\midrule
Inpatient mortality & GPT & 817 & 0.888 & 0.851 & $+0.036$ $[+0.019, +0.054]$ & 0.198 & 0.324 & $-0.126$ $[-0.138, -0.114]$ \\
Inpatient mortality & Gemini & 817 & 0.881 & 0.844 & $+0.037$ $[+0.020, +0.054]$ & 0.196 & 0.325 & $-0.129$ $[-0.142, -0.116]$ \\
Inpatient mortality & DeepSeek & 817 & 0.881 & 0.850 & $+0.031$ $[+0.013, +0.048]$ & 0.195 & 0.321 & $-0.126$ $[-0.140, -0.113]$ \\
Inpatient mortality & GLM & 817 & 0.881 & 0.849 & $+0.032$ $[+0.015, +0.051]$ & 0.201 & 0.328 & $-0.127$ $[-0.139, -0.114]$ \\
\midrule
ICU after 24\,h & GPT & 808 & 0.716 & 0.695 & $+0.022$ $[-0.005, +0.049]$ & 0.275 & 0.346 & $-0.070$ $[-0.080, -0.060]$ \\
ICU after 24\,h & Gemini & 808 & 0.719 & 0.697 & $+0.022$ $[-0.005, +0.047]$ & 0.268 & 0.331 & $-0.063$ $[-0.073, -0.053]$ \\
ICU after 24\,h & DeepSeek & 808 & 0.718 & 0.695 & $+0.022$ $[-0.003, +0.050]$ & 0.262 & 0.324 & $-0.062$ $[-0.073, -0.052]$ \\
ICU after 24\,h & GLM & 808 & 0.716 & 0.691 & $+0.025$ $[-0.002, +0.050]$ & 0.271 & 0.337 & $-0.066$ $[-0.076, -0.056]$ \\
\bottomrule
\end{tabular*}\endgroup
\end{table}

\begin{table}[htbp]
\centering
\caption{\textbf{Crossed reader--downstream performance matrix} across all 12 binary tasks ($n=6{,}663$ total records). Cells report AUROC / raw Brier score. Column headers denote Reader / Downstream (JEV = JEV-1.14; MS = Microsoft-Decision-1; Gem.\ = Gemini; DS = DeepSeek).}
\label{tab:s15}
\begingroup\fontsize{7.5}{9.0}\selectfont\setlength{\tabcolsep}{1.8pt}\renewcommand{\arraystretch}{1.07}
\begin{tabular*}{\linewidth}{@{\extracolsep{\fill}}lrrrrrrrr@{}}
\toprule
Task & GPT/JEV & GPT/MS & Gem./JEV & Gem./MS & DS/JEV & DS/MS & GLM/JEV & GLM/MS \\
\midrule
Atelectasis & .884/.143 & .882/.158 & .839/.174 & .845/.186 & .824/.204 & .811/.183 & .814/.172 & .849/.200 \\
Cardiomegaly & .926/.127 & .919/.144 & .871/.143 & .870/.161 & .790/.199 & .791/.201 & .864/.166 & .872/.160 \\
Consolidation & .939/.176 & .941/.162 & .899/.178 & .887/.188 & .839/.211 & .822/.217 & .899/.170 & .896/.152 \\
Edema & .968/.257 & .923/.262 & .961/.189 & .952/.180 & .916/.182 & .920/.141 & .958/.261 & .939/.230 \\
Lung opacity & .856/.171 & .851/.200 & .785/.208 & .780/.221 & .744/.256 & .734/.283 & .797/.203 & .796/.224 \\
Pleural effusion & .942/.152 & .912/.160 & .898/.155 & .891/.173 & .824/.208 & .809/.207 & .892/.212 & .885/.200 \\
Pneumothorax & .817/.284 & .805/.282 & .732/.345 & .692/.361 & .729/.458 & .672/.495 & .694/.372 & .626/.391 \\
Support devices & .939/.084 & .928/.092 & .872/.196 & .869/.236 & .863/.174 & .860/.193 & .904/.186 & .896/.231 \\
\midrule
ED criticality & .811/.324 & .806/.406 & .820/.302 & .817/.371 & .816/.290 & .814/.362 & .807/.317 & .807/.409 \\
72\,h ED return & .582/.341 & .584/.431 & .586/.338 & .585/.430 & .588/.335 & .567/.429 & .593/.337 & .593/.424 \\
Inpatient mortality & .888/.198 & .851/.324 & .881/.196 & .844/.325 & .881/.195 & .850/.321 & .881/.201 & .849/.328 \\
ICU after 24\,h & .716/.275 & .695/.346 & .719/.268 & .697/.331 & .718/.262 & .695/.324 & .716/.271 & .691/.337 \\
\bottomrule
\end{tabular*}\endgroup
\end{table}

\section{Complete Evidence Perturbation Analysis}
\label{sec:supp_interventions}

\begin{figure}[htbp]
\centering
\includegraphics[width=0.84\linewidth]{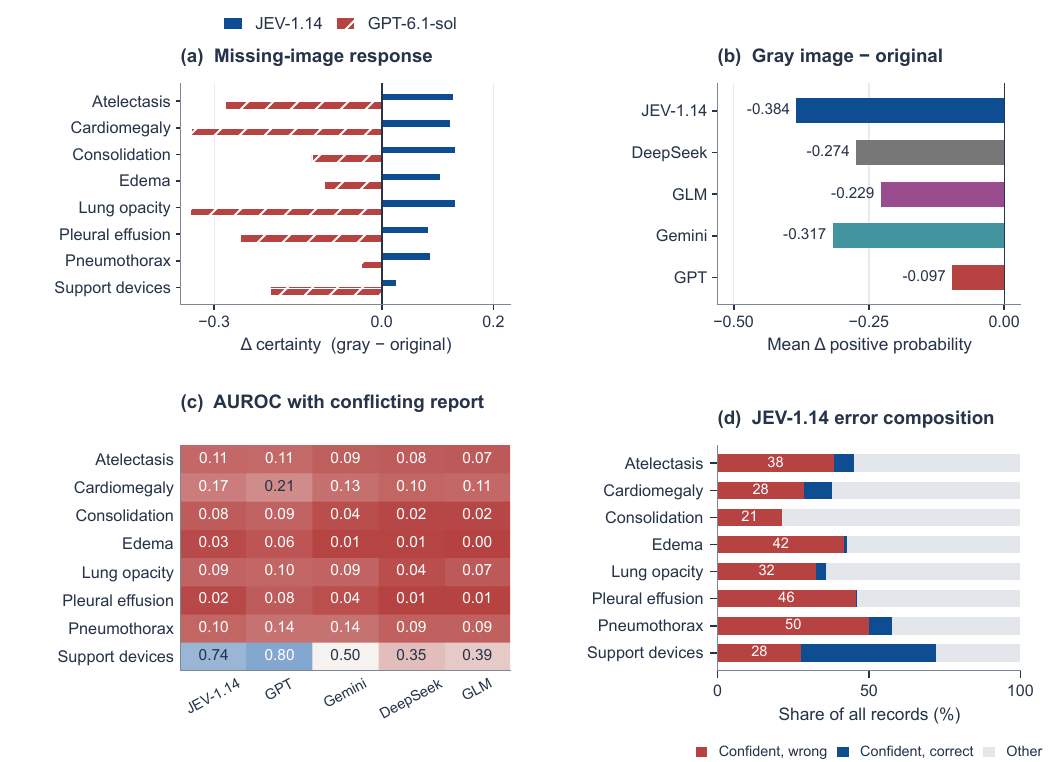}
\caption{\textbf{Evidence perturbations across eight radiographic findings} ($n=1{,}863$ matched records). (a,b) Certainty and positive-probability shifts under uniform gray-image replacement (E1). (c) Recipient-label AUROC under unmarked conflicting reports (E3) with the recipient image fixed (white midpoint $=0.50$). (d) Breakdown of JEV-1.14 E3 predictions by confidence ($c(p)\ge 0.90$) and correctness.}
\label{fig:s6}
\end{figure}

\paragraph{Cross-model perturbation shifts and reference baselines.}
On the five-model perturbation support ($n=1{,}863$ records across all eight radiographic findings), we evaluate four paired contrasts:
E0 (adding the native radiograph to clinical text, $(s_e, I_e) - s_e$),
E1 (replacing the radiograph with a uniform gray image, $\mathcal{X}_i^{\text{gray}} - (s_e, I_e)$),
E2 (substituting a matched opposite-label donor radiograph, $\mathcal{X}_i^{\text{img}} - (s_e, I_e)$), and
E3 (adding an unmarked opposite-label donor report alongside the true radiograph, $\mathcal{X}_i^{\text{rep}} - (s_e, I_e)$).
Figure~\ref{fig:s6} and Table~\ref{tab:s17} report record-weighted cross-task shifts across all five models.
Comparing E0 and E1 together clarifies the two JEV-1.14 certainty figures reported in Sec.~\ref{sec:exp_pert}: relative to the native radiograph $(s_e, I_e)$, gray-image replacement (E1) increases mean certainty by $+0.103$ while reducing mean event probability by $-0.384$; relative to clinical text alone ($s_e$), the combined shift (E0 $+$ E1) increases JEV-1.14 certainty by $+0.087 + 0.103 = +0.190$ while lowering mean event probability by $+0.172 - 0.384 = -0.213$.
By contrast, GPT-6.1-sol lowers certainty by $-0.230$ under E1 across all 8/8 tasks (all 95\% CIs $<0$).

\begin{table}[htbp]
\centering
\caption{\textbf{Record-weighted perturbation summary across all five core native-image models} ($n=1{,}863$ across eight findings). $\Delta c$: mean certainty shift; Flip: 0.5-threshold answer flip rate; $\Delta$ Acc.\ / $\Delta$ BS: accuracy and Brier shifts relative to recipient labels; $|\Delta p|$: mean absolute probability shift; $\Delta p$: signed mean event-probability shift. E0 compares native image minus text; E1--E3 compare perturbed input minus native image.}
\label{tab:s17}
\begingroup\footnotesize\setlength{\tabcolsep}{3pt}\renewcommand{\arraystretch}{1.07}
\begin{tabular*}{\linewidth}{@{\extracolsep{\fill}}llrrrrrr@{}}
\toprule
Exp. & Model & $\Delta c$ & Flip (\%) & $\Delta$ Acc.\ (\%) & $\Delta$ Brier & Mean $|\Delta p|$ & Signed $\Delta p$ \\
\midrule
E0 (Img$-$Text) & JEV-1.14 & $+0.087$ & 39.1 & $+23.3$ & $-0.111$ & 0.238 & $+0.172$ \\
E0 (Img$-$Text) & GPT-6.1-sol & $+0.117$ & 35.4 & $+21.9$ & $-0.115$ & 0.294 & $+0.191$ \\
E0 (Img$-$Text) & Gemini-3.5-Flash & $+0.026$ & 35.9 & $+20.3$ & $-0.184$ & 0.358 & $+0.314$ \\
E0 (Img$-$Text) & DeepSeek-V4.1-Flash & $-0.045$ & 36.1 & $+19.8$ & $-0.169$ & 0.281 & $+0.252$ \\
E0 (Img$-$Text) & GLM-5.3-FlashX & $+0.024$ & 32.7 & $+17.2$ & $-0.115$ & 0.244 & $+0.181$ \\
\midrule
E1 (Gray$-$Img) & JEV-1.14 & $+0.103$ & 49.2 & $-30.9$ & $+0.246$ & 0.385 & $-0.384$ \\
E1 (Gray$-$Img) & GPT-6.1-sol & $-0.230$ & 35.3 & $-21.5$ & $+0.106$ & 0.324 & $-0.097$ \\
E1 (Gray$-$Img) & Gemini-3.5-Flash & $-0.033$ & 36.4 & $-20.7$ & $+0.186$ & 0.361 & $-0.317$ \\
E1 (Gray$-$Img) & DeepSeek-V4.1-Flash & $+0.049$ & 38.8 & $-21.9$ & $+0.189$ & 0.300 & $-0.274$ \\
E1 (Gray$-$Img) & GLM-5.3-FlashX & $+0.008$ & 34.9 & $-19.6$ & $+0.154$ & 0.266 & $-0.229$ \\
\midrule
E2 (Opp.\ Img$-$Img) & JEV-1.14 & $-0.023$ & 54.6 & $-52.6$ & $+0.341$ & 0.375 & $+0.007$ \\
E2 (Opp.\ Img$-$Img) & GPT-6.1-sol & $-0.007$ & 54.4 & $-51.9$ & $+0.474$ & 0.506 & $+0.000$ \\
E2 (Opp.\ Img$-$Img) & Gemini-3.5-Flash & $-0.008$ & 51.4 & $-44.2$ & $+0.412$ & 0.493 & $-0.013$ \\
E2 (Opp.\ Img$-$Img) & DeepSeek-V4.1-Flash & $-0.014$ & 41.2 & $-30.6$ & $+0.224$ & 0.324 & $+0.003$ \\
E2 (Opp.\ Img$-$Img) & GLM-5.3-FlashX & $-0.013$ & 46.3 & $-40.8$ & $+0.314$ & 0.368 & $-0.010$ \\
\midrule
E3 (Conf.\ Rep$-$Img) & JEV-1.14 & $+0.039$ & 58.8 & $-58.2$ & $+0.433$ & 0.424 & $+0.142$ \\
E3 (Conf.\ Rep$-$Img) & GPT-6.1-sol & $+0.007$ & 54.6 & $-53.5$ & $+0.505$ & 0.513 & $+0.242$ \\
E3 (Conf.\ Rep$-$Img) & Gemini-3.5-Flash & $+0.023$ & 65.3 & $-63.3$ & $+0.638$ & 0.639 & $+0.152$ \\
E3 (Conf.\ Rep$-$Img) & DeepSeek-V4.1-Flash & $+0.072$ & 66.0 & $-62.9$ & $+0.569$ & 0.558 & $+0.155$ \\
E3 (Conf.\ Rep$-$Img) & GLM-5.3-FlashX & $+0.058$ & 63.8 & $-61.4$ & $+0.564$ & 0.551 & $+0.187$ \\
\bottomrule
\end{tabular*}\endgroup
\end{table}

\begin{figure}[htbp]
\centering
\includegraphics[width=0.88\linewidth]{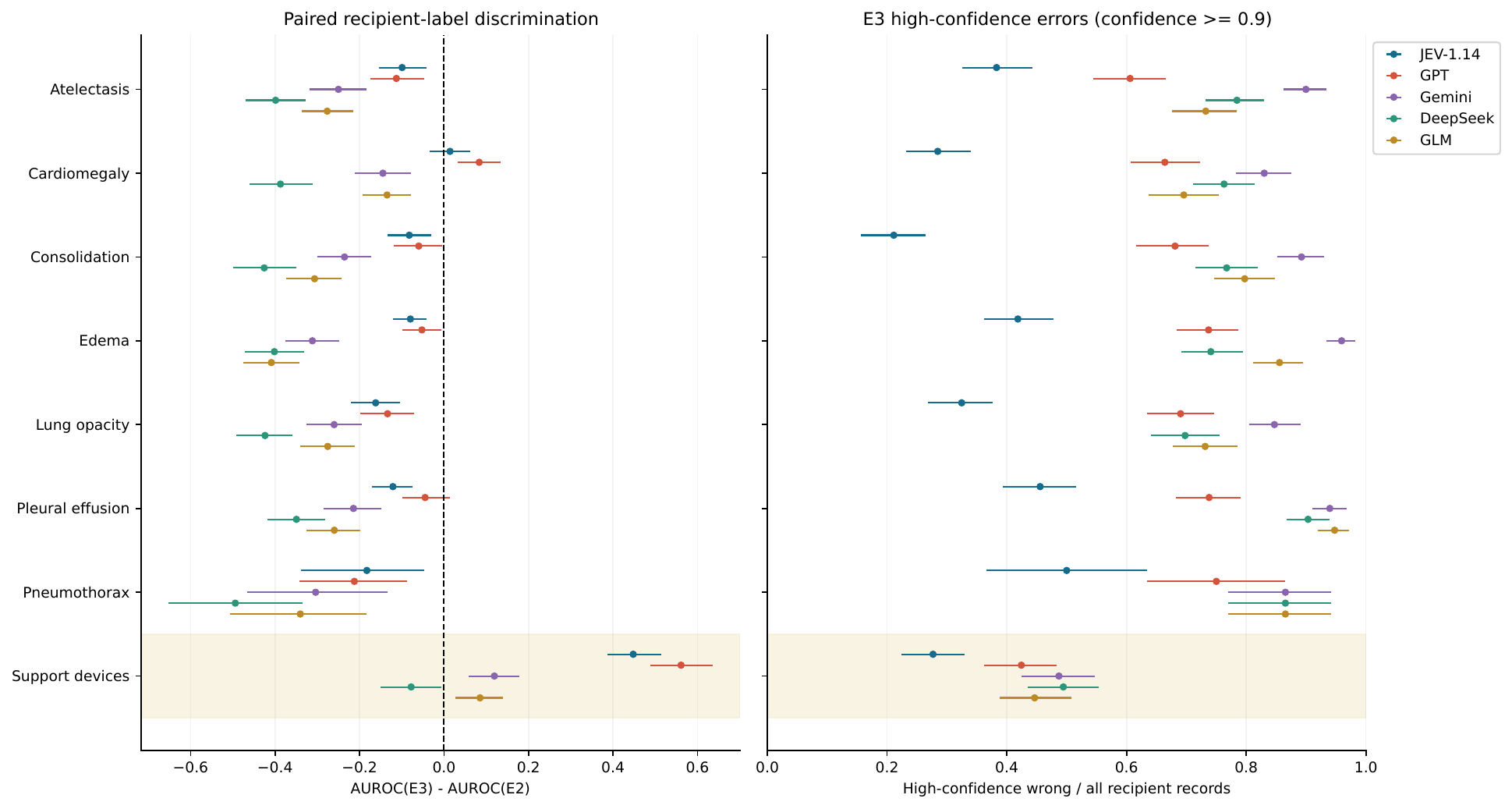}
\caption{\textbf{Paired E3 minus E2 $\Delta$AUROC (left) and E3 high-confidence error rate (right) across all five models and eight findings} ($n=1{,}863$, 95\% patient-cluster CIs). Shaded bottom band separates metallic support devices from parenchymal findings.}
\label{fig:s7}
\end{figure}

\paragraph{Paired E3 vs.\ E2 asymmetry and confident errors.}
Figure~\ref{fig:s7} and Table~\ref{tab:s18} present task-by-task paired $\Delta\text{AUROC} = \text{AUROC}(\text{E3}) - \text{AUROC}(\text{E2})$ and dual-denominator high-confidence error rates ($c(p)\ge 0.90$) for JEV-1.14 and GPT-6.1-sol.
On non-device parenchymal findings, adding an unmarked conflicting report while retaining the true radiograph (E3) pulls predictions even further below 0.50 than replacing the radiograph itself (E2) on 6/7 findings for JEV-1.14 (all 6 95\% CIs $<0$) and 5/7 for GPT-6.1-sol; only metallic support devices preserve strong visual grounding under E3 (0.737 AUROC on JEV-1.14, 0.796 on GPT-6.1-sol).
Although JEV-1.14 produces significantly fewer high-confidence errors as a share of all cases than GPT-6.1-sol across all 8/8 tasks (21.1\%--50.0\% vs.\ 42.4\%--75.0\%, all paired 95\% CIs $<0$), error rates conditioned on high-confidence outputs remain severe under report conflict---reaching 100.0\% (49/49) on consolidation and 99.1\% (113/114) on pleural effusion for JEV-1.14.
Donor-patient inverse-frequency reweighting confirms that repeated donor matches do not alter these E2/E3 inversion patterns.

\begin{table}[htbp]
\centering
\caption{\textbf{Task-by-task E2 vs.\ E3 paired AUROC and dual-denominator E3 high-confidence errors ($c(p)\ge 0.90$)} for JEV-1.14 and GPT-6.1-sol ($n=1{,}863$). $\Delta = \text{AUROC}(\text{E3}) - \text{AUROC}(\text{E2})$ with 95\% patient-cluster CIs. Err/All: high-confidence errors over all task records; Err/Conf: errors among high-confidence predictions (with high-confidence count in parentheses).}
\label{tab:s18}
\begingroup\fontsize{7.0}{8.6}\selectfont\setlength{\tabcolsep}{1.0pt}\renewcommand{\arraystretch}{1.07}
\begin{tabular*}{\linewidth}{@{\extracolsep{\fill}}lr rrrr rrrr@{}}
\toprule
& & \multicolumn{4}{c}{JEV-1.14} & \multicolumn{4}{c}{GPT-6.1-sol} \\
\cmidrule(lr){3-6}\cmidrule(l){7-10}
Finding & $n$ & \shortstack{E2 / E3\\AUC} & \shortstack{$\Delta$\\{[95\% CI]}} & \shortstack{Err/\\All} & \shortstack{Err/Conf\\($n_{\text{c}}$)} & \shortstack{E2 / E3\\AUC} & \shortstack{$\Delta$\\{[95\% CI]}} & \shortstack{Err/\\All} & \shortstack{Err/Conf\\($n_{\text{c}}$)} \\
\midrule
Atelectasis & 269 & .212 / .113 & $-.099$ $[-.154, -.041]$ & 38.3\% & 85.1\% (121) & .227 / .114 & $-.113$ $[-.175, -.047]$ & 60.6\% & 85.3\% (191) \\
Cardiomegaly & 253 & .154 / .168 & $+.014$ $[-.034, +.062]$ & 28.5\% & 75.0\% (96) & .128 / .212 & $+.083$ $[+.033, +.134]$ & 66.4\% & 82.8\% (203) \\
Consolidation & 232 & .159 / .076 & $-.082$ $[-.134, -.030]$ & 21.1\% & 100.0\% (49) & .154 / .094 & $-.060$ $[-.118, -.005]$ & 68.1\% & 89.3\% (177) \\
Edema & 270 & .110 / .031 & $-.080$ $[-.122, -.041]$ & 41.9\% & 98.3\% (115) & .110 / .058 & $-.052$ $[-.099, -.006]$ & 73.7\% & 93.9\% (212) \\
Lung opacity & 268 & .256 / .094 & $-.162$ $[-.220, -.104]$ & 32.5\% & 90.6\% (96) & .238 / .104 & $-.134$ $[-.199, -.071]$ & 69.0\% & 83.7\% (221) \\
Pleural effusion & 248 & .143 / .022 & $-.121$ $[-.171, -.075]$ & 45.6\% & 99.1\% (114) & .120 / .075 & $-.045$ $[-.099, +.013]$ & 73.8\% & 86.3\% (212) \\
Pneumothorax & 52 & .286 / .103 & $-.183$ $[-.339, -.048]$ & 50.0\% & 86.7\% (30) & .351 / .139 & $-.212$ $[-.343, -.087]$ & 75.0\% & 81.2\% (48) \\
\midrule
Support devices & 271 & .289 / .737 & $+.448$ $[+.386, +.513]$ & 27.7\% & 38.5\% (195) & .234 / .796 & $+.561$ $[+.489, +.636]$ & 42.4\% & 43.1\% (267) \\
\bottomrule
\end{tabular*}\endgroup
\end{table}

\FloatBarrier
\section{Structured Review Workflow and Selective Error Detection}
\label{sec:supp_workflow}

\begin{figure}[htbp]
\centering
\includegraphics[width=0.84\linewidth]{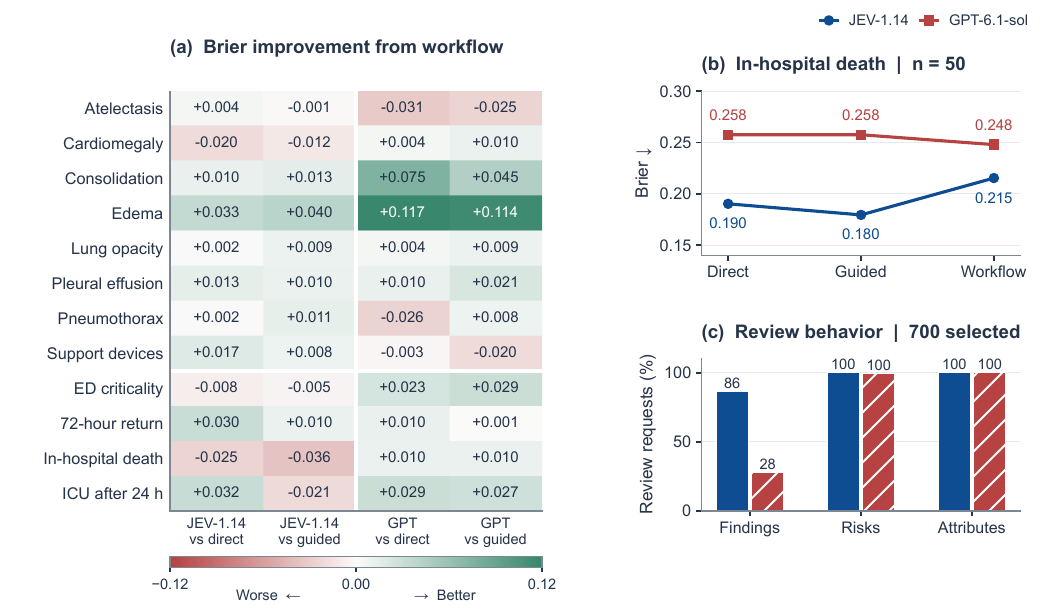}
\caption{\textbf{Structured review workflow evaluation on matched cases.} (a) Brier improvement (baseline Brier minus workflow Brier; $n=50$ per task) over direct and guided single-call inference across 12 binary tasks. (b) Inpatient mortality Brier scores across the three arms. (c) Review-trigger rates (review need $\ge 0.5$) across the 700 matched records per model.}
\label{fig:s8}
\end{figure}

\paragraph{Multi-step review interactions across 14 tasks.}
To evaluate how multi-step evidence decomposition affects single-pass decision models versus generative VLMs, Figure~\ref{fig:s8} and Table~\ref{tab:s19} compare the three protocol arms (Direct, Guided single, and Workflow) on the patient-blind 700-record matched subset ($n=50$ distinct patients per task; $n=49$ on disposition due to one invalid JEV-1.14 guided-single output).
Across the four clinical risks, multi-step review consistently lowers raw Brier error for GPT-6.1-sol relative to direct inference ($-0.010$ to $-0.029$), whereas for JEV-1.14 it reduces Brier on 72\,h ED return ($-0.030$) and ICU after 24\,h ($-0.032$) but increases error on ED criticality ($+0.008$; interaction $-0.031$ $[-0.052, -0.009]$) and inpatient mortality ($+0.025$; interaction $-0.035$ $[-0.058, -0.014]$).
On the full 10,021-record JEV-1.14 workflow cohort, ablating the conditional review pass produces only small, task-dependent shifts, highlighting how multi-step review interacts differently across model paradigms and clinical endpoints.

\begin{table}[htbp]
\centering
\caption{\textbf{Matched 50-case workflow interaction contrasts across all 14 tasks} ($n=50$ distinct patients per task; $n=49$ on disposition). Effects report Workflow minus Baseline (Direct or Guided single); Interaction reports GPT-6.1-sol effect minus JEV-1.14 effect with 95\% patient-cluster bootstrap CIs. Negative values favor multi-step review on Brier and ESI MAE; positive values favor multi-step review on disposition accuracy.}
\label{tab:s19}
\begingroup\fontsize{7.5}{9.0}\selectfont\setlength{\tabcolsep}{2.2pt}\renewcommand{\arraystretch}{1.04}
\begin{tabular*}{\linewidth}{@{\extracolsep{\fill}}llrrrrr rrrr@{}}
\toprule
& & & \multicolumn{4}{c}{Workflow $-$ Direct} & \multicolumn{4}{c}{Workflow $-$ Guided single} \\
\cmidrule(lr){4-7}\cmidrule(l){8-11}
Task & Metric & $n$ & JEV & GPT & Inter. & 95\% CI & JEV & GPT & Inter. & 95\% CI \\
\midrule
Atelectasis & Brier & 50 & $-.004$ & $+.031$ & $+.035$ & $[-.005, +.081]$ & $+.001$ & $+.025$ & $+.024$ & $[-.012, +.062]$ \\
Cardiomegaly & Brier & 50 & $+.020$ & $-.004$ & $-.024$ & $[-.040, -.009]$ & $+.012$ & $-.010$ & $-.022$ & $[-.057, +.000]$ \\
Consolidation & Brier & 50 & $-.010$ & $-.075$ & $-.064$ & $[-.120, -.019]$ & $-.013$ & $-.045$ & $-.032$ & $[-.077, +.006]$ \\
Edema & Brier & 50 & $-.033$ & $-.117$ & $-.084$ & $[-.138, -.033]$ & $-.040$ & $-.114$ & $-.074$ & $[-.125, -.029]$ \\
Lung opacity & Brier & 50 & $-.002$ & $-.004$ & $-.003$ & $[-.021, +.014]$ & $-.009$ & $-.009$ & $-.001$ & $[-.031, +.024]$ \\
Pleural effusion & Brier & 50 & $-.013$ & $-.010$ & $+.002$ & $[-.016, +.019]$ & $-.010$ & $-.021$ & $-.011$ & $[-.038, +.011]$ \\
Pneumothorax & Brier & 50 & $-.002$ & $+.026$ & $+.028$ & $[+.000, +.069]$ & $-.011$ & $-.008$ & $+.004$ & $[-.051, +.059]$ \\
Support devices & Brier & 50 & $-.017$ & $+.003$ & $+.020$ & $[-.030, +.071]$ & $-.008$ & $+.020$ & $+.028$ & $[-.035, +.089]$ \\
\midrule
ED criticality & Brier & 50 & $+.008$ & $-.023$ & $-.031$ & $[-.052, -.009]$ & $+.005$ & $-.029$ & $-.034$ & $[-.049, -.019]$ \\
72\,h ED return & Brier & 50 & $-.030$ & $-.010$ & $+.020$ & $[-.001, +.041]$ & $-.010$ & $-.001$ & $+.009$ & $[+.001, +.017]$ \\
Inpatient mortality & Brier & 50 & $+.025$ & $-.010$ & $-.035$ & $[-.058, -.014]$ & $+.036$ & $-.010$ & $-.046$ & $[-.078, -.018]$ \\
ICU after 24\,h & Brier & 50 & $-.032$ & $-.029$ & $+.002$ & $[-.019, +.023]$ & $+.021$ & $-.027$ & $-.048$ & $[-.078, -.018]$ \\
\midrule
Disposition & Acc. & 49 & $-.041$ & $+.000$ & $+.041$ & $[-.082, +.163]$ & $-.020$ & $+.000$ & $+.020$ & $[-.082, +.122]$ \\
ESI & MAE & 50 & $+.053$ & $+.078$ & $+.025$ & $[-.032, +.089]$ & $+.028$ & $+.070$ & $+.043$ & $[-.008, +.095]$ \\
\bottomrule
\end{tabular*}\endgroup
\end{table}

\paragraph{Control-signal audit and modality-prior sufficiency bias.}
Table~\ref{tab:s20} audits the workflow control signals across all 700 matched records per model.
Both models exhibit stark task-level modality priors in their self-reported evidence sufficiency $\eta_i$: across the 400 radiographic finding records, JEV-1.14 and GPT-6.1-sol rate $\eta_i\ge 0.5$ on 355/400 (88.8\%) and 400/400 (100.0\%) cases respectively (mean $\eta_i$ 0.58--0.80 for JEV-1.14 and 0.93--0.99 for GPT-6.1-sol), whereas across the 300 non-finding clinical records they rate $\eta_i\ge 0.5$ on only 2/300 (0.7\%) and 3/300 (1.0\%) cases (mean $\eta_i$ 0.14--0.22 and 0.02--0.27) while triggering review on nearly 100\% of cases (300/300 for JEV-1.14, 299/300 for GPT-6.1-sol).
This heavy concentration of $\eta_i$ into narrow task-level bands produces extensive score ties that carry little case-level error signal.

\begin{table}[htbp]
\centering
\caption{\textbf{Workflow control-signal audit on the 700 matched records} ($n=50$ per task). Rev.\ $n$: cases triggering the conditional review pass (review need $\ge 0.5$); Suff.\ $n$: cases with stated evidence sufficiency $\eta_i\ge 0.5$; Mean $\eta_i$: mean stated sufficiency; Mean $c_i$: mean final answer confidence.}
\label{tab:s20}
\begingroup\fontsize{7.5}{9.0}\selectfont\setlength{\tabcolsep}{2.5pt}\renewcommand{\arraystretch}{1.05}
\begin{tabular*}{\linewidth}{@{\extracolsep{\fill}}l rrrr rrrr@{}}
\toprule
& \multicolumn{4}{c}{JEV-1.14 ($n=50$ / task)} & \multicolumn{4}{c}{GPT-6.1-sol ($n=50$ / task)} \\
\cmidrule(lr){2-5}\cmidrule(l){6-9}
Task & Rev.\ $n$ & Suff.\ $n$ & Mean $\eta_i$ & Mean $c_i$ & Rev.\ $n$ & Suff.\ $n$ & Mean $\eta_i$ & Mean $c_i$ \\
\midrule
Atelectasis & 49 & 47 & 0.598 & 0.697 & 27 & 50 & 0.940 & 0.889 \\
Cardiomegaly & 43 & 41 & 0.636 & 0.736 & 15 & 50 & 0.957 & 0.932 \\
Consolidation & 49 & 50 & 0.681 & 0.758 & 19 & 50 & 0.940 & 0.904 \\
Edema & 48 & 40 & 0.579 & 0.802 & 18 & 50 & 0.931 & 0.891 \\
Lung opacity & 45 & 50 & 0.714 & 0.738 & 7 & 50 & 0.961 & 0.912 \\
Pleural effusion & 40 & 38 & 0.651 & 0.794 & 12 & 50 & 0.956 & 0.937 \\
Pneumothorax & 47 & 39 & 0.594 & 0.847 & 12 & 50 & 0.954 & 0.956 \\
Support devices & 25 & 50 & 0.801 & 0.877 & 1 & 50 & 0.989 & 0.987 \\
\midrule
ED criticality & 50 & 0 & 0.159 & 0.826 & 49 & 2 & 0.260 & 0.884 \\
72\,h ED return & 50 & 0 & 0.191 & 0.790 & 50 & 0 & 0.101 & 0.899 \\
Inpatient mortality & 50 & 0 & 0.218 & 0.757 & 50 & 0 & 0.224 & 0.856 \\
ICU after 24\,h & 50 & 0 & 0.202 & 0.793 & 50 & 1 & 0.242 & 0.873 \\
Disposition & 50 & 2 & 0.138 & 0.718 & 50 & 0 & 0.015 & 0.675 \\
ESI & 50 & 0 & 0.165 & 0.700 & 50 & 0 & 0.273 & 0.680 \\
\bottomrule
\end{tabular*}\endgroup
\end{table}

\begin{figure}[htbp]
\centering
\includegraphics[width=0.82\linewidth]{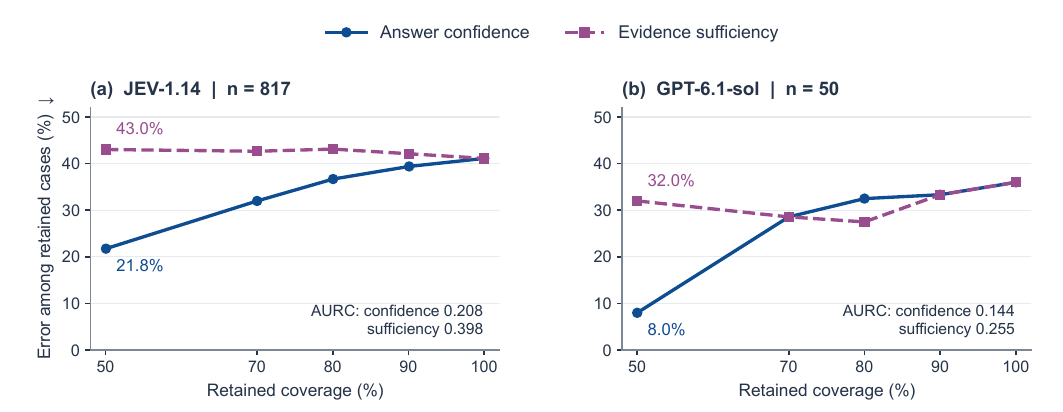}
\caption{\textbf{Selective error detection on fixed workflow predictions for inpatient mortality}, comparing answer confidence ($c_i$) against stated evidence sufficiency ($\eta_i$) on JEV-1.14 ($n=817$, left) and GPT-6.1-sol ($n=50$, right). Within each panel, final answers are held fixed and only the selection signal changes (descriptive point estimates); panels use distinct supports, so absolute error rates are not directly comparable across panels.}
\label{fig:s9}
\end{figure}

\paragraph{Multi-task selective error detection.}
Figure~\ref{fig:s9} compares selective risk--coverage curves on inpatient mortality for JEV-1.14 ($n=817$) and GPT-6.1-sol ($n=50$), and Table~\ref{tab:s21} reports the complete paired bootstrap comparison of answer confidence $c_i$ versus stated evidence sufficiency $\eta_i$ across all 13 JEV-1.14 binary and ordinal tasks (8 findings, 4 risks, and ESI).
Holding final workflow predictions fixed, ranking by answer confidence lowers AURC on 12/13 tasks (significantly on 7/13: atelectasis, cardiomegaly, lung opacity, ED criticality, inpatient mortality, ICU after 24\,h, and ESI) and never significantly underperforms stated sufficiency on any task.

\begin{table}[htbp]
\centering
\caption{\textbf{Complete selective error detection results across 13 JEV-1.14 workflow tasks} (holding final workflow answers fixed; Eq.~\eqref{eq:aurc}). Risk is 0/1 error rate on binary tasks and expected-grade MAE on ESI. $\Delta\text{AURC} = \text{AURC}(c_i) - \text{AURC}(\eta_i)$ and $\Delta R_{50} = R_{50}(c_i) - R_{50}(\eta_i)$ with 95\% patient-cluster bootstrap CIs (negative values favor answer confidence $c_i$).}
\label{tab:s21}
\begingroup\fontsize{7.5}{9.0}\selectfont\setlength{\tabcolsep}{2.2pt}\renewcommand{\arraystretch}{1.06}
\begin{tabular*}{\linewidth}{@{\extracolsep{\fill}}lrrrrrrrr@{}}
\toprule
Task & $n$ & Full risk & $\text{AURC}(\eta_i)$ & $\text{AURC}(c_i)$ & $\Delta\text{AURC}$ [95\% CI] & $R_{50}(\eta_i)$ & $R_{50}(c_i)$ & $\Delta R_{50}$ [95\% CI] \\
\midrule
Atelectasis & 272 & 0.206 & 0.158 & 0.077 & $-0.081$ $[-0.117, -0.047]$ & 0.191 & 0.074 & $-0.118$ $[-0.184, -0.051]$ \\
Cardiomegaly & 265 & 0.174 & 0.090 & 0.056 & $-0.034$ $[-0.056, -0.014]$ & 0.150 & 0.045 & $-0.105$ $[-0.158, -0.045]$ \\
Consolidation & 234 & 0.111 & 0.044 & 0.046 & $+0.002$ $[-0.021, +0.028]$ & 0.026 & 0.051 & $+0.026$ $[-0.025, +0.068]$ \\
Edema & 278 & 0.119 & 0.039 & 0.038 & $-0.001$ $[-0.018, +0.016]$ & 0.029 & 0.022 & $-0.007$ $[-0.050, +0.029]$ \\
Lung opacity & 270 & 0.200 & 0.167 & 0.139 & $-0.028$ $[-0.049, -0.009]$ & 0.193 & 0.163 & $-0.030$ $[-0.096, +0.007]$ \\
Pleural effusion & 251 & 0.155 & 0.062 & 0.045 & $-0.018$ $[-0.038, +0.001]$ & 0.040 & 0.040 & $+0.000$ $[-0.040, +0.032]$ \\
Pneumothorax & 52 & 0.365 & 0.222 & 0.176 & $-0.046$ $[-0.126, +0.031]$ & 0.269 & 0.154 & $-0.115$ $[-0.231, +0.038]$ \\
Support devices & 275 & 0.109 & 0.088 & 0.074 & $-0.014$ $[-0.039, +0.007]$ & 0.080 & 0.072 & $-0.007$ $[-0.072, +0.036]$ \\
\midrule
ED criticality & 2,088 & 0.440 & 0.322 & 0.245 & $-0.077$ $[-0.097, -0.059]$ & 0.337 & 0.244 & $-0.093$ $[-0.118, -0.067]$ \\
72\,h ED return & 1,053 & 0.500 & 0.500 & 0.464 & $-0.035$ $[-0.081, +0.010]$ & 0.501 & 0.454 & $-0.047$ $[-0.088, +0.006]$ \\
Inpatient mortality & 817 & 0.411 & 0.398 & 0.208 & $-0.190$ $[-0.230, -0.150]$ & 0.430 & 0.218 & $-0.213$ $[-0.263, -0.159]$ \\
ICU after 24\,h & 808 & 0.486 & 0.513 & 0.341 & $-0.172$ $[-0.217, -0.126]$ & 0.515 & 0.366 & $-0.149$ $[-0.205, -0.101]$ \\
\midrule
ESI (MAE) & 1,683 & 0.849 & 0.915 & 0.886 & $-0.030$ $[-0.053, -0.006]$ & 0.920 & 0.892 & $-0.028$ $[-0.060, +0.001]$ \\
\bottomrule
\end{tabular*}\endgroup
\end{table}

\end{document}